\pdfoutput=1
\documentclass[10pt,twocolumn,letterpaper]{article}

\usepackage{cvpr}

\definecolor{cvprblue}{rgb}{0.21,0.49,0.74}
\definecolor{citecolor}{RGB}{0, 113, 188} 
\usepackage[pagebackref,breaklinks,colorlinks,allcolors=cvprblue]{hyperref}
\hypersetup{pdftitle={Sphere Encoders for One-Step Text-to-Image Generation}, pdfauthor={Ruchit Rawal, Menglin Jia, Kaiyu Yue, Tom Goldstein}}

\usepackage{xcolor}

\definecolor{gray1}{HTML}{f1f3f5}
\definecolor{gray4}{HTML}{ced4da}
\definecolor{purple0}{HTML}{e8eaf6}
\definecolor{teal0}{HTML}{e0f2f1}
\definecolor{teal1}{HTML}{b2dfdb}
\definecolor{teal2}{HTML}{80cbc4}
\usepackage{tabularx}
\colorlet{rankonebg}{teal2}
\colorlet{ranktwobg}{teal1}
\colorlet{rankthreebg}{teal0}

\colorlet{defaultbg}{black!7}
\newcommand{\defrow}{\rowcolor{gray1}}

\usepackage{xcolor}
\newcommand{\myparagraph}[1]{\par\vspace{.5em}\noindent\textbf{#1}}

\usepackage{longtable}

\newcommand{\eqcomma}[0]{\,,}
\newcommand{\eqdot}[0]{\,.}
\usepackage[capitalize]{cleveref}
\crefname{section}{Sec.}{Secs.}
\Crefname{section}{Section}{Sections}
\Crefname{table}{Table}{Tables}
\crefname{table}{Tab.}{Tabs.}
\crefname{appendix}{App.}{Apps.}
\Crefname{appendix}{Appendix}{Appendices}

\makeatletter
\@ifpackageloaded{amsmath}{}{\usepackage{amsmath}}
\@ifpackageloaded{amssymb}{}{\usepackage{amssymb}}
\@ifpackageloaded{xcolor}{}{\usepackage[dvipsnames]{xcolor}}
\@ifpackageloaded{graphicx}{}{\usepackage{graphicx}}
\@ifpackageloaded{booktabs}{}{\usepackage{booktabs}}
\@ifpackageloaded{xspace}{}{\usepackage{xspace}}
\makeatother

\AtBeginDocument{%
  \providecommand{\cref}[1]{\ref{#1}}%
  \providecommand{\Cref}[1]{\ref{#1}}%
}

\providecommand{\sg}{\operatorname{sg}}

\newcommand{\Sph}{\mathcal{S}}
\newcommand{\vhi}{v_{\mathrm{hi}}}
\newcommand{\vlo}{v_{\mathrm{lo}}}
\newcommand{\zhi}{\hat z_{\mathrm{hi}}}
\newcommand{\zlo}{\hat z_{\mathrm{lo}}}
\newcommand{\zk}{\hat z^{(k)}}
\newcommand{\zhik}{\hat z_{\mathrm{hi}}^{(k)}}
\newcommand{\xhik}{\hat x_{\mathrm{hi}}^{(k)}}
\newcommand{\vhik}{\hat v_{\mathrm{hi}}^{(k)}}
\newcommand{\xhi}{\hat x_{\mathrm{hi}}}
\newcommand{\xlo}{\hat x_{\mathrm{lo}}}
\newcommand{\method}{S3}
\newcommand{\numpairs}{50M}
\definecolor{creal}{HTML}{0000FF}\definecolor{cown}{HTML}{D84315}
\newcommand{\tgtdata}[1]{#1}
\newcommand{\tgtown}[1]{#1}
\newcommand{\tlat}[1]{#1}
\newcommand{\tpix}[1]{#1}\newcommand{\tpixrec}[1]{#1}\newcommand{\tpixcon}[1]{#1}
\newcommand{\tself}[1]{#1}
\newcommand{\Lrec}{\mathcal{L}_{\mathrm{lat}}^{\mathrm{rec}}}
\newcommand{\Lcon}{\mathcal{L}_{\mathrm{lat}}^{\mathrm{con}}}
\newcommand{\Llat}{\mathcal{L}_{\mathrm{lat}}}
\newcommand{\Lpixrec}{\mathcal{L}_{\mathrm{pix}}^{\mathrm{rec}}}
\newcommand{\Lpixcon}{\mathcal{L}_{\mathrm{pix}}^{\mathrm{con}}}

\newcommand{\Lself}{\mathcal{L}_{\mathrm{self}}}
\newcommand{\Lselflat}{\mathcal{L}_{\mathrm{lat}}^{\mathrm{self}}}
\newcommand{\Lselfpix}{\mathcal{L}_{\mathrm{pix}}^{\mathrm{self}}}

\newcommand{\hup}[1]{\hphantom{$\uparrow$\ }#1\ $\uparrow$}

\usepackage{caption}

\usepackage{colortbl}
\usepackage{multirow}
\providecommand{\Lself}{\mathcal{L}_{\mathrm{self}}}

\title{
\vspace{-1.5em}
Sphere Encoders for One-Step Text-to-Image Generation
}

\author{%
Ruchit Rawal$^{1*\dagger}$\qquad
Menglin Jia$^{2*}$\qquad
Kaiyu Yue$^1$\qquad
Tom Goldstein$^1$
\\[5pt]
{\normalsize$^1$University of Maryland\qquad$^2$Meta}
\\[5pt]
{\normalsize\hypersetup{urlcolor=citecolor}\url{https://sphere-encoder.github.io/t2i}}}

\renewcommand{\dblfloatpagefraction}{0.8}


\begin{document}
\twocolumn[{
\renewcommand\twocolumn[1][]{#1}%
\maketitle
\begin{abstract}
One-step text-to-image generators are typically distilled or fine-tuned from pretrained multi-step diffusion models, as training them from scratch remains challenging. Sphere encoders are an emerging alternative to diffusion that natively support fast, single-step generation. We extend the sphere approach to text-to-image generation while leveraging the latent space of a standard frozen visual encoder. To achieve strong single-pass performance, we introduce a new self-compression loss that trains the one-step prediction to match the model's current few-step generation from the same starting point, resulting in single-pass images that match the quality of a more expensive multi-step pipeline. Trained from scratch, our model achieves 0.82 on GenEval in a single forward pass without guidance. Operating on dense visual latents, the model also performs zero-shot edits on images by deleting, moving, rescaling a subject's tokens, remapping tokens to follow a painted layout, or shifting their latents along attribute directions—each in one forward pass without inversion. Interpolating captions or latents on the sphere produces coherent intermediate images. With brief fine-tuning, the same model handles one-step inpainting, outpainting, spatial control, and instruction-based editing in a single forward pass.
\end{abstract}

\centering
\includegraphics[width=\linewidth]{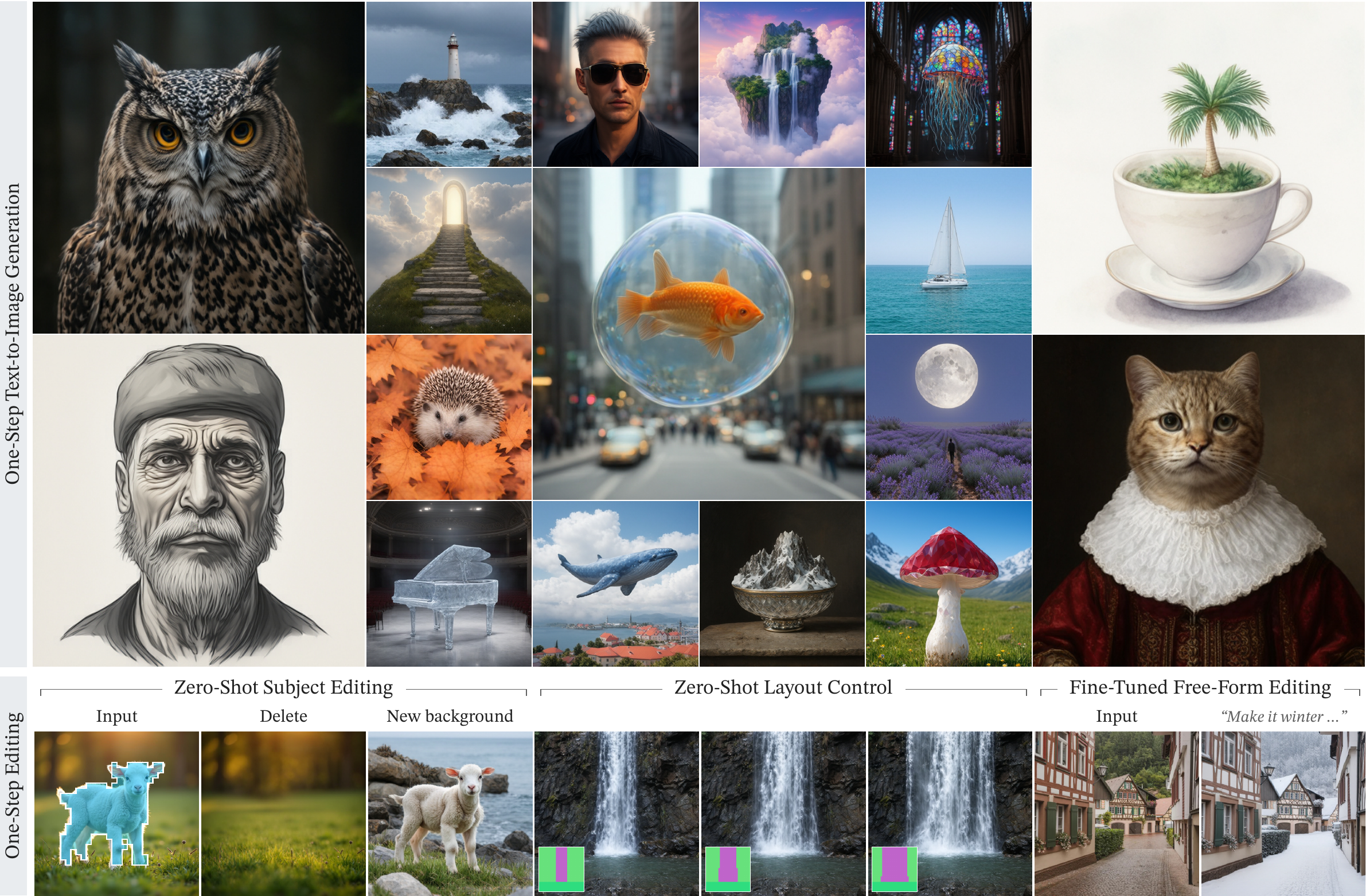}
\captionsetup{hypcap=false}
\captionof{figure}{\textbf{Curated one-step generation and editing at $512{\times}512$, without guidance.} Top: text-to-image samples. Bottom: zero-shot subject editing and layout control (insets: painted maps), and free-form instruction-based editing after fine-tuning (\cref{sec:zsedit}). \mbox{Prompts in \cref{sec:prompts}.}}
\label{fig:teaser}
\vspace{4pt}
{\raggedright\footnotesize\noindent\rule{0.2\linewidth}{0.4pt}\\[1pt]
\hspace*{1.8em}$^*$Equal contribution. $^\dagger$Work done at Meta.\par}
}]

\section{Introduction}
\label{sec:intro}

Diffusion and flow text-to-image models~\cite{ho2020ddpm,song2021sde,rombach2022ldm,lipman2023flow,liu2023rectified,esser2024scaling,mukhopadhyay2026scalespace} generate an image by first producing a blurry representation and then refining it over many forward passes~\cite{song2021ddim,lu2022dpmsolver,rawal2026flashbon}. 
This process can be accelerated by adapting a pretrained multi-step model into a few-step generator. 
These ``train-slow, adapt-fast'' approaches typically distill the model's trajectory or distribution~\cite{luo2023lcm,chen2025sanasprint,yin2024dmd,yin2024dmd2,sauer2024add,sauer2024ladd} or fine-tune it with few-step flow objectives~\cite{cheng2026twinflow,zhao2026emf}.

The cost and complexity of these approaches motivate training one-step text-to-image generators natively, without a pretrained multi-step diffusion pipeline that requires distillation. Several methods have done so on class-conditional benchmarks~\cite{song2023consistency,song2024ict,lu2025scm,frans2025shortcut,zhou2025imm,geng2025meanflow}, but achieving text-to-image generation remains challenging.
For instance, TiM~\cite{wang2025tim} trains an any-step text-to-image generator natively, yet its one-step samples still trail similarly sized distilled models, such as SANA-Sprint-0.6B~\cite{chen2025sanasprint}.

Sphere encoders~\cite{yue2026sphere,yue2026sphere2,do2026sphere,zhang2026textsphere} offer a different route to efficient image generation. During training, an encoder maps images onto a latent hypersphere, and a decoder reconstructs noisy latents into images. At inference, a point is randomly sampled from the sphere, and the decoder converts it to an image.
In this work, we introduce \textbf{\method{}}, a native \textbf{s}ingle-\textbf{s}tep \textbf{s}phere encoder for text-to-image generation.

\begin{figure*}
    \centering
    \includegraphics[width=\linewidth]{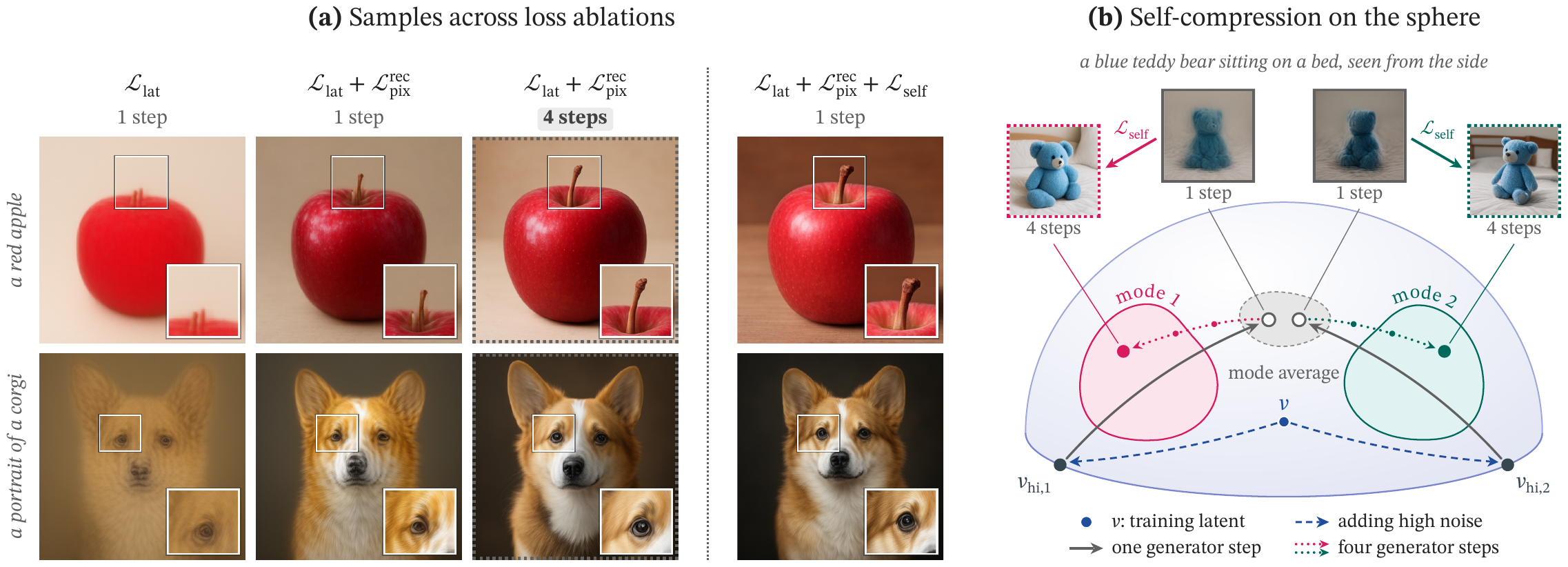}
    \caption{\textbf{Training objective.} (a)~Pixel supervision adds detail, and self-compression ($\Lself$) brings the one-step sample close to the four-step one. (b)~For illustration, two noise draws turn one training latent $v$ (bottom) into two high-noise views. One-step predictions lie between plausible modes, while four-step refinements commit to individual modes. $\Lself$ trains each prediction toward its own refinement.}
    \label{fig:method}
\end{figure*}

The original sphere encoder~\cite{yue2026sphere} achieved one-step generation on simple distributions but required multiple passes for benchmarks like ImageNet~\cite{russakovsky2015imagenet}.
Scaling sphere encoders to one-step text-to-image generation requires resolving an ambiguity inherent to reconstructing training images from noisy latents.
At the highest noise levels, the perturbed latent retains little information about its source image, leaving the caption as the main cue.
Because a caption and a noisy latent could result from many different images, regression onto a fixed target image induces the model to output an over-smoothed average of possible images. We therefore separate supervision by noise level: low-noise latents are anchored to the real images that produced them, while high-noise latents are trained using a target generated by the model.
Our \emph{self-compression loss} trains each high-noise prediction toward the model's few-step generation from the same starting latent, providing a high-quality deterministic target and compressing its sampler into one step during training. The target uses the current weights and a fixed number of steps, 
with no moving-average copy or step-size curriculum, so training directly optimizes one-step generation to match the model's own multi-step output. 
As shown in \cref{fig:method}a, low-noise pixel supervision adds fine detail, and self-compression brings the one-step output closer to the model's four-step generation.

In a single forward pass without classifier-free guidance, \method{}-L reaches 0.82 on GenEval~\cite{ghosh2023geneval}, competitive with multi-step and adapted generators (\cref{tab:main}). Among one-step models trained from scratch, it matches the concurrent Priming Models~\cite{park2026priming}, outperforms TiM~\cite{wang2025tim}, and receives the highest HPSv3 score~\cite{ma2025hpsv3}.
Operating on the tokens of a dense visual encoder also enables zero-shot editing. Our model deletes, moves, or rescales subjects and remaps tokens to follow a painted layout without inversion or guidance, edits that are harder in the pixel-reconstruction latents of other generators (bottom of \cref{fig:teaser}, \cref{sec:zsedit}, and \cref{sec:zs_baselines}).
Interpolating between captions or starting latents produces coherent intermediate images rather than cross-fades, suggesting a smoothly organized latent space. 
The frozen encoder also maps real images onto the sphere without inversion. For example, a walk along an \textit{impressionist} direction gradually turns a photo of a room into an impressionist-style painting (\cref{fig:interp}a).
Finally, brief fine-tuning extends \method{} to inpainting, outpainting, spatial control, and continuously adjustable instruction-based editing (\cref{sec:omni,sec:interp}). Together, these results establish sphere encoders as a promising framework for native one-step generation and editing.

\section{Related Work}
\label{sec:rel_works}

\myparagraph{One-step generation from pretrained models.}
Many one-step text-to-image generators are distilled from pretrained multi-step diffusion or flow models through progressive distillation~\cite{salimans2022progressive,meng2023distillation}, consistency distillation~\cite{song2023consistency,luo2023lcm,chen2025sanasprint}, reflow and distillation~\cite{liu2024instaflow}, distribution matching~\cite{yin2024dmd,yin2024dmd2}, or adversarial distillation~\cite{sauer2024add,sauer2024ladd,chen2025sanasprint}.
Others fine-tune pretrained models with self-cooperative diffusion GANs~\cite{luo2025yoso}, self-adversarial flows~\cite{cheng2026twinflow}, text-conditioned MeanFlow~\cite{zhao2026emf}, or feature-distribution matching~\cite{feng2026rdm}. In contrast to \method{}, these methods rely on a strong pretrained generator for distillation or initialization.

\myparagraph{Native one-step generation.}
Text-to-image GANs~\cite{sauer2023stylegant,kang2023gigagan} learn one-step generation adversarially from scratch. Drifting Models~\cite{deng2026drifting} evolve the sample distribution during training, pulling generated samples toward real ones and away from each other in a pretrained feature space.
Consistency models~\cite{song2023consistency,song2024ict} map every point of a trajectory to its data endpoint by matching stop-gradient predictions at adjacent noise levels. MeanFlow~\cite{geng2025meanflow} learns the average velocity over an interval with a Jacobian-vector-product target, flow maps~\cite{boffi2025flowmaps} learn the jump between two times, and inductive moment matching~\cite{zhou2025imm} matches, in maximum mean discrepancy, the distributions of samples carried to a common time from two starting times. Shortcut models~\cite{frans2025shortcut} supervise a long step with two shorter steps of an exponential moving average (EMA) of the model, RCGM~\cite{sun2026rcgm} with $N$ recursive steps of an EMA copy, and progressive self-distillation~\cite{boffi2025flowmaps} with two shorter jumps of the model.
These consistency- and transition-based approaches condition on noise levels or time intervals and train from scratch primarily on unconditional or class-conditional benchmarks.
TiM~\cite{wang2025tim} trains a text-to-image generator from scratch by learning transitions along the probability-flow ODE, conditioned on the current and target times.
Concurrently, Priming Models~\cite{park2026priming} pretrain a pixel-space generator to reconstruct images from noisy inputs and then post-train it with a distributional loss in pretrained feature spaces.
\method{} instead supervises each high-noise prediction with its own deterministic few-step generation in a dense visual latent space. Our generator takes no time or step-size input, and self-compression constructs targets using the current weights and a fixed number of refinement steps.

\myparagraph{Spherical latents and dense representations.}
The original sphere encoder~\cite{yue2026sphere} spreads image latents approximately uniformly over a hypersphere and decodes random points back to images, enabling generation in one or a few decoding steps.
The sphere latent encoder~\cite{do2026sphere} moves generation into the feature space of a frozen DINOv2 encoder~\cite{oquab2024dinov2}, refining spherical latents with a separate generator and decoding only the final prediction. Sphere Encoder 2~\cite{yue2026sphere2} uses a frozen DINOv3 encoder~\cite{simeoni2025dinov3} and trains its decoder with rotations up to $90^\circ$ and a feature-space score-matching loss to improve one-step generation. Their generation experiments focus on unconditional or class-conditional settings.
Beyond generation, SP$^3$~\cite{man2026sp} uses a sphere encoder as the prior for plug-and-play restoration, alternating a round trip through the sphere with a data-consistency step.
Dense visual representations have also been used for text-to-image generation~\cite{tong2026scaling,shi2025svgt2i,chen2025vugen,zhang2025psvae} and instruction-based image editing~\cite{zhang2025psvae}, though these approaches rely on multi-step sampling. To the best of our knowledge, \method{} is the first one-step text-to-image generator trained directly in the latent space of a frozen dense visual encoder.

\section{Background}
\label{sec:sphere}

\myparagraph{Sphere encoder.}
The original sphere encoder~\cite{yue2026sphere} uses an autoencoder with an encoder $E$ and a decoder $D$ to represent natural images as latents distributed approximately uniformly on a hypersphere. Given an image $x$, the encoder produces ${E(x) \in \mathbb{R}^{N \times C}}$, comprising $N$ tokens with $C$ channels each. A spherify function $f$ then flattens and rescales this representation to unit root-mean-square norm:
\begin{equation}
\tgtdata{v} = f(E(\tgtdata{x})) \in \Sph = \{u \in \mathbb{R}^{NC} : \lVert u \rVert = \sqrt{NC}\} \eqcomma
\label{eq:sphere}
\end{equation}
where $v$ denotes the spherified clean latent of $x$. Since $f(\epsilon)$ is uniformly distributed on $\Sph$ for ${\epsilon \sim \mathcal{N}(0, I)}$, the decoder can generate a new image from a random point on the sphere, ${\hat x = D(f(\epsilon))}$. 
In high dimensions, $\epsilon$ is nearly orthogonal to $v$ and has approximately the same norm~\cite{vershynin2018hdp,goldstein2018phasemax}, so adding noise $\sigma\epsilon$ with ${\sigma > 0}$ rotates $v$ toward $f(\epsilon)$ by an angle ${\alpha \approx \arctan\sigma}$. Undoing this rotation ranges from reconstruction at small angles to generation as $\alpha$ approaches $90^\circ$ and the contribution of $v$ vanishes.

To train the model across a continuous range of angles, each latent is perturbed twice along the same direction:
\begin{equation}
\vhi = f(\tgtdata{v} + \sigma\epsilon)
\eqcomma\quad 
\vlo = f(\tgtdata{v} + \sigma'\epsilon)
\eqcomma\quad 
\sigma' \le \sigma
\eqcomma
\label{eq:views}
\end{equation}
so that the low-noise view $\vlo$ lies on the spherical arc between $v$ and the high-noise view $\vhi$. 
The sphere encoder optimizes a \tpixrec{pixel reconstruction loss} on $\vlo$ and a \tpixcon{pixel consistency loss} that aligns the two decodings:
\begin{align}
\Lpixrec &= d\big(D(\vlo), \tgtdata{x}\big)\eqcomma \label{eq:pix_rec}\\
\Lpixcon &= d\big(D(\vhi), \tgtown{\sg(D(\vlo))}\big)\eqcomma\label{eq:pix_con}
\end{align}
where $\sg(\cdot)$ denotes the stop-gradient operator. The image distance $d$ sums a smooth $\ell_1$ loss and a perceptual loss. The original sphere encoder also adds a cosine latent-consistency loss between $E(x)$ and $E(D(\vhi))$ to improve its multi-step sampling quality.

\myparagraph{Sphere latent encoder.}
Instead of training an encoder and a decoder, the sphere latent encoder~\cite{do2026sphere} trains only a generator $G$ in the latent space of a frozen DINOv2 encoder $E$~\cite{oquab2024dinov2} and a pretrained pixel decoder $D$~\cite{zheng2025rae}. $G$ predicts the clean latent ${z = E(x)}$ from each noisy view and a class label $y$, giving predictions $\zlo$ and $\zhi$, and $D$ decodes only the final prediction. The noise levels of the two views are
\begin{equation}
\sigma = r_{\mathrm{hi}} \tan\alpha_{\max}\eqcomma \qquad \sigma' = r_{\mathrm{lo}} \tan\alpha_{\max} \eqcomma
\label{eq:sigmas}
\end{equation}
where ${r_{\mathrm{hi}} \ge r_{\mathrm{lo}}}$ are drawn from a logit-normal distribution, so that both angles stay below a cap $\alpha_{\max}$. 
For a fraction of samples, $\sigma$ is instead drawn from ${[\tan\alpha_{\max}, \tan\alpha_{\mathrm{top}}]}$ to cover angles close to $90^\circ$.
The reconstruction and consistency losses move to latent space with the distance ${d_{\mathrm{lat}}(p,q) = \tfrac{\lambda}{NC}\lVert p - q \rVert_1 + 1 - \cos(p, q)}$, where the weight $\lambda$ of each loss is listed in \cref{tab:hparams}. $G$ minimizes the \tlat{latent loss} ${\Llat = \Lrec + \Lcon}$, with
\begin{equation}
\Lrec = d_{\mathrm{lat}}(\zlo, z) \eqcomma \qquad \Lcon = d_{\mathrm{lat}}\big(\zhi, \sg(\zlo)\big) \eqdot \label{eq:rec}
\end{equation}

\myparagraph{Adapting to one-step text-to-image generation.}
Applied directly to text-to-image generation, the latent losses of the sphere latent encoder yield one-step samples that lack fine detail and follow the prompt poorly (\cref{fig:method}a, left), and they need several steps to improve (\cref{sec:app_objective_steps}). \Cref{sec:method} extends sphere encoders to one-step text-to-image generation.

\section{One-Step Text-to-Image Generation}
\label{sec:method}
\looseness-1

Our goal is to generate sharp, prompt-faithful images from free-form captions in a single step without classifier-free guidance. We first describe caption-conditioned sampling from a random point on the sphere (\cref{sec:model}). We then turn to the training losses and what each contributes (\cref{sec:objective} and \cref{fig:method}a). 
Besides the latent losses of the sphere latent encoder, a pixel loss supervises the low-noise view, and our self-compression loss supervises the high-noise view (\cref{fig:method}b). 
Together they form the full objective (\cref{sec:total}).

\subsection{Sampling on the Sphere}
\label{sec:model}
Given a caption $c$, the generator $G$ maps any point on the sphere to a prediction of the clean latent, which the frozen caption-conditioned decoder $D$ renders into pixels. Since $D$ only decodes points on the sphere, we write $D(z)$ for $D(f(z), c)$ for brevity. One-step generation applies $G$ to a random point $u^{(0)}$ and decodes the prediction:
\begin{equation}
\hat x = D\big(G(u^{(0)}, c)\big), \quad u^{(0)} = f(\epsilon), \ \epsilon \sim \mathcal{N}(0, I) \eqdot
\label{eq:onestep}
\end{equation}
The prediction can also be refined over several steps. Each step places the previous prediction on the sphere, re-noises it along the starting point $u^{(0)}$ with a fixed magnitude $s$, and returns the result to the sphere as the next input of $G$:
\begin{equation}
\hat z^{(j)} = G(u^{(j-1)}, c)\eqcomma \quad u^{(j)} = f\big(f(\hat z^{(j)}) + s\,u^{(0)}\big)\eqdot
\label{eq:multistep}
\end{equation}
The first step gives the one-step prediction $\hat z^{(1)}$ of~\cref{eq:onestep}, and $k$ steps give $\zk$. The generator has no timestep or noise-level input, so every step applies the same map as one-step generation. Re-noising along $u^{(0)}$ rather than with fresh noise makes $\zk$ a deterministic function of $u^{(0)}$ and $c$.
Unless stated otherwise, all figures and results use one-step generation, and the self-compression target is the $k$-step prediction with ${k=4}$ (\cref{sec:selfcomp}).

\begin{table*}[t]
\centering
\footnotesize
\setlength{\tabcolsep}{4pt}
\renewcommand{\arraystretch}{1.08}
\newcommand{\nfe}[2][]{\makebox[1.0em][r]{#2}\makebox[1.8em][l]{#1}}%
\newcommand{\cfgd}{CFG\rlap{$^\ast$}}%
\newcommand{\z}{\phantom{0}}%
\caption{\textbf{Comparison with multi-step and one-step text-to-image models.} We evaluate all models ourselves, each baseline at its native resolution and \method{}-L at $512{\times}512$ (\cref{sec:bench_details}). Guid.\ is classifier-free guidance (CFG), guidance distilled into the model (CFG$^\ast$), or none (--). NFE counts each CFG step twice, and Params counts the generator only. HPSv3 is unbounded and can be negative.}
\begin{tabular*}{\textwidth}{@{\extracolsep{\fill}}l r c c ccccccc c c@{}}
\toprule
\multirow{2}{*}[-0.5ex]{Model} &
\multirow{2}{*}[-0.5ex]{Params} &
\multirow{2}{*}[-0.5ex]{Guid.} &
\multirow{2}{*}[-0.5ex]{NFE} &
\multicolumn{7}{c}{\hup{GenEval}} & \hup{DPG} & \hup{HPSv3} \\
\cmidrule(lr){5-11}\cmidrule(lr){12-12}\cmidrule(lr){13-13}
 & & & & Overall & Single & Two & Count & Color & Pos. & Attr. & Overall & Overall \\
\midrule
\rowcolor{gray1}[0pt][0pt]
\multicolumn{13}{@{}l@{}}{\textit{Multi-step}} \\
\addlinespace[2.5pt]
SDXL~\cite{podell2024sdxl} & 2.6B & CFG & \nfe[${}\times 2$]{50} & 0.54 & 0.99 & 0.70 & 0.39 & 0.84 & 0.11 & 0.22 & 73.9 & 10.11 \\
PixArt-$\Sigma$~\cite{chen2024pixartsigma} & 600M & CFG & \nfe[${}\times 2$]{20} & 0.56 & 0.98 & 0.64 & 0.49 & 0.83 & 0.13 & 0.29 & 81.4 & 12.01 \\
SD3-Medium~\cite{esser2024scaling} & 2B & CFG & \nfe[${}\times 2$]{28} & 0.70 & 1.00 & 0.89 & 0.60 & 0.83 & 0.26 & 0.61 & 85.2 & 11.21 \\
SANA-1.6B~\cite{xie2025sana} & 1.6B & CFG & \nfe[${}\times 2$]{20} & 0.65 & 0.99 & 0.80 & 0.55 & 0.86 & 0.24 & 0.44 & 84.4 & 11.97 \\
FLUX.1-dev~\cite{labs2024flux} & 12B & \cfgd & \nfe{50} & 0.68 & 0.98 & 0.85 & 0.73 & 0.78 & 0.22 & 0.48 & 83.8 & 13.46 \\
Qwen-Image~\cite{wu2025qwenimage} & 20B & CFG & \nfe[${}\times 2$]{50} & 0.86 & 0.99 & 0.94 & 0.90 & 0.86 & 0.74 & 0.72 & 88.5 & 12.31 \\
Z-Image~\cite{team2025zimage} & 6B & CFG & \nfe[${}\times 2$]{50} & 0.74 & 0.99 & 0.90 & 0.71 & 0.87 & 0.40 & 0.57 & 86.8 & 11.31 \\
\midrule
\rowcolor{gray1}[0pt][0pt]
\multicolumn{13}{@{}l@{}}{\textit{One-step, from pretrained generators}} \\
\addlinespace[2.5pt]
InstaFlow-0.9B~\cite{liu2024instaflow} & 900M & \cfgd & \nfe{1} & 0.33 & 0.88 & 0.19 & 0.22 & 0.62 & 0.03 & 0.04 & 59.5 & \z\llap{$-$}2.21 \\
SDXL-DMD2~\cite{yin2024dmd2} & 2.6B & \cfgd & \nfe{1} & 0.56 & 0.99 & 0.70 & 0.48 & 0.88 & 0.10 & 0.20 & 74.2 & \z9.68 \\
FLUX.1-schnell~\cite{labs2024flux} & 12B & \cfgd & \nfe{1} & 0.68 & 1.00 & 0.90 & 0.61 & 0.79 & 0.25 & 0.53 & 85.6 & 12.46 \\
SD3.5-Large-Turbo~\cite{stability2024sd35turbo} & 8.1B & \cfgd & \nfe{1} & 0.50 & 0.94 & 0.41 & 0.48 & 0.73 & 0.15 & 0.30 & 70.1 & \z0.61 \\
SANA-Sprint-0.6B~\cite{chen2025sanasprint} & 600M & \cfgd & \nfe{1} & 0.73 & 0.99 & 0.76 & 0.68 & 0.87 & 0.59 & 0.46 & 79.2 & 11.12 \\
SANA-Sprint-1.6B~\cite{chen2025sanasprint} & 1.6B & \cfgd & \nfe{1} & 0.73 & 1.00 & 0.88 & 0.58 & 0.89 & 0.55 & 0.51 & 80.2 & 11.84 \\
Qwen-Image-Lightning~\cite{fan2025qwenimagelightning} & 20B & \cfgd & \nfe{1} & 0.86 & 1.00 & 0.94 & 0.89 & 0.85 & 0.76 & 0.72 & 87.8 & 10.87 \\
TwinFlow-20B~\cite{cheng2026twinflow} & 20B & -- & \nfe{1} & 0.83 & 0.98 & 0.91 & 0.78 & 0.89 & 0.71 & 0.74 & 86.8 & 11.99 \\
\midrule
\rowcolor{purple0}[0pt][0pt]
\multicolumn{13}{@{}l@{}}{\textit{One-step, from scratch}} \\
\addlinespace[2.5pt]
TiM~\cite{wang2025tim} & 865M & -- & \nfe{1} & 0.66 & 0.98 & 0.74 & 0.48 & 0.76 & 0.57 & 0.42 & 72.9 & \z6.81 \\
Priming~\cite{park2026priming} & 258M & -- & \nfe{1} & 0.82 & 1.00 & 0.93 & 0.65 & 0.91 & 0.76 & 0.70 & 82.6 & \z8.56 \\
\arrayrulecolor{gray4}\midrule\arrayrulecolor{black}
\textbf{\method{}-L} (Ours) & 918M & -- & \nfe{1} & 0.82 & 0.99 & 0.88 & 0.65 & 0.89 & 0.83 & 0.68 & 78.8 & 10.02 \\
\bottomrule
\end{tabular*}
\label{tab:main}
\end{table*}

\subsection{Training Losses}
\label{sec:objective}
\myparagraph{Supervision from training images.}
As in the sphere latent encoder, we sample low- and high-noise views of each training latent and train ${\zlo = G(\vlo, c)}$ toward the spherified clean latent $v$ and ${\zhi = G(\vhi, c)}$ toward $\zlo$ with the \tlat{latent loss} $\Llat$. 
A small latent loss does not guarantee a small error in the decoded image, and in one-step generation no later step can correct that error. We therefore decode the low-noise prediction, ${\xlo = D(\zlo)}$, and supervise it with the \tgtdata{training image} through a \tpix{pixel loss} as in \cref{eq:pix_rec}, ${\Lpixrec = d_{\mathrm{pix}}(\xlo, \tgtdata{x})}$. Unlike the distance $d$ of the sphere encoder, $d_{\mathrm{pix}}$ is a weighted sum of LPIPS~\cite{zhang2018lpips} and the per-token cosine distance between the frozen encoder features $E(\xlo)$ and $E(\tgtdata{x})$. This improves both fine detail and prompt adherence (\cref{fig:method}a and \cref{tab:abl_objective}).

\label{sec:selfcomp}  
\myparagraph{Which target for the high-noise view?} One-step generation starts from a random point on the sphere, so the training inputs that matter most for it are high-noise views close to $90^\circ$. As the angle grows, a high-noise view approaches the random point $f(\epsilon)$, regardless of the \tgtdata{training image}. Formally, consider two images with clean latents $v$ and $v'$, noised along the same direction $\epsilon$ at an angle ${\alpha \approx \arctan\sigma}$. Since $\epsilon$ is nearly orthogonal to both latents and ${\lVert\epsilon\rVert^{2} \approx NC}$ (\cref{sec:sphere}), their high-noise views satisfy
\begin{equation}
\cos\big(\vhi, \vhi'\big) \approx \sin^{2}\!\alpha + \cos^{2}\!\alpha \, \cos(v, v') \eqcomma
\label{eq:highview_sim}
\end{equation}
where the image term vanishes as ${\alpha \to 90^\circ}$ (\cref{sec:app_geometry}).
Close to $90^\circ$, views of different images are thus nearly identical, and at $90^\circ$ the input $(\vhi, c)$ depends on the image only through its caption. The \tgtdata{training image} is then only one of many images that may fit the caption, and regressing onto it pulls the prediction toward the average of those images.

\myparagraph{Compressing the model's own sampler.}
Instead of the \tgtdata{training image}, we use the model's own $k$-step sampler to provide a target specific to each high-noise view.
In practice, multi-step refinement keeps the layout of the one-step prediction and adds finer detail (${k=4}$ in \cref{fig:method}a). \Cref{fig:method}b illustrates this on the sphere. The one-step prediction lies between plausible modes, while refinement moves it toward a single mode. Since $\zk$ is a deterministic function of the starting view and the caption (\cref{sec:model}), it provides a single target for that view. We call this \tself{self-compression}, as it trains a single step to reproduce the model's own $k$-step sampler. 
We initialize the sampler of~\cref{eq:multistep} at ${u^{(0)} = \vhi}$, run $k$ steps with the current weights and without gradients to obtain $\zhik$, and match the one-step prediction $\zhi$ to the spherified target ${\vhik = f(\zhik)}$ in latent and pixel space:
\begin{gather}
\Lselflat = d_{\mathrm{lat}}\big(\zhi, \tgtown{\sg(\vhik)}\big), \quad
\Lselfpix = d_{\mathrm{pix}}\big(\xhi, \tgtown{\sg(\xhik)}\big) \eqcomma \nonumber\\
\Lself = \Lselflat + \Lselfpix \eqcomma \label{eq:self}
\end{gather}
where ${\xhi = D(\zhi)}$ and ${\xhik = D(\zhik)}$. Fresh noise at each step would instead give varying targets for the same view and again encourage averaging (\cref{sec:abl_selfcomp}). Since the first sampler step reuses $\zhi$, constructing the target requires $k{-}1$ additional forward passes of $G$ per training step.

\subsection{Full Training Objective}
\label{sec:total}
The full objective for the generator $G$ is
\begin{equation}
\mathcal{L} = \Llat + \Lpixrec + \Lself \eqcomma
\label{eq:total}
\end{equation}
where ${\Llat = \Lrec + \Lcon}$ is the latent loss of the sphere latent encoder. \tgtdata{Training images} directly supervise only the low-noise prediction through $\Lrec$ and $\Lpixrec$, while the high-noise prediction learns from \tgtown{the model's own predictions} through $\Lcon$ and $\Lself$. 
On its own, self-compression could collapse to a constant prediction. We prevent this with $\Lcon$, which ties the high- and low-noise predictions. Alternatively, targets from a separate EMA copy allow the high-noise prediction to learn from $\Lself$ alone (\cref{sec:abl_selfcomp}).

\begin{figure*}[t]
\centering
\includegraphics[width=\linewidth]{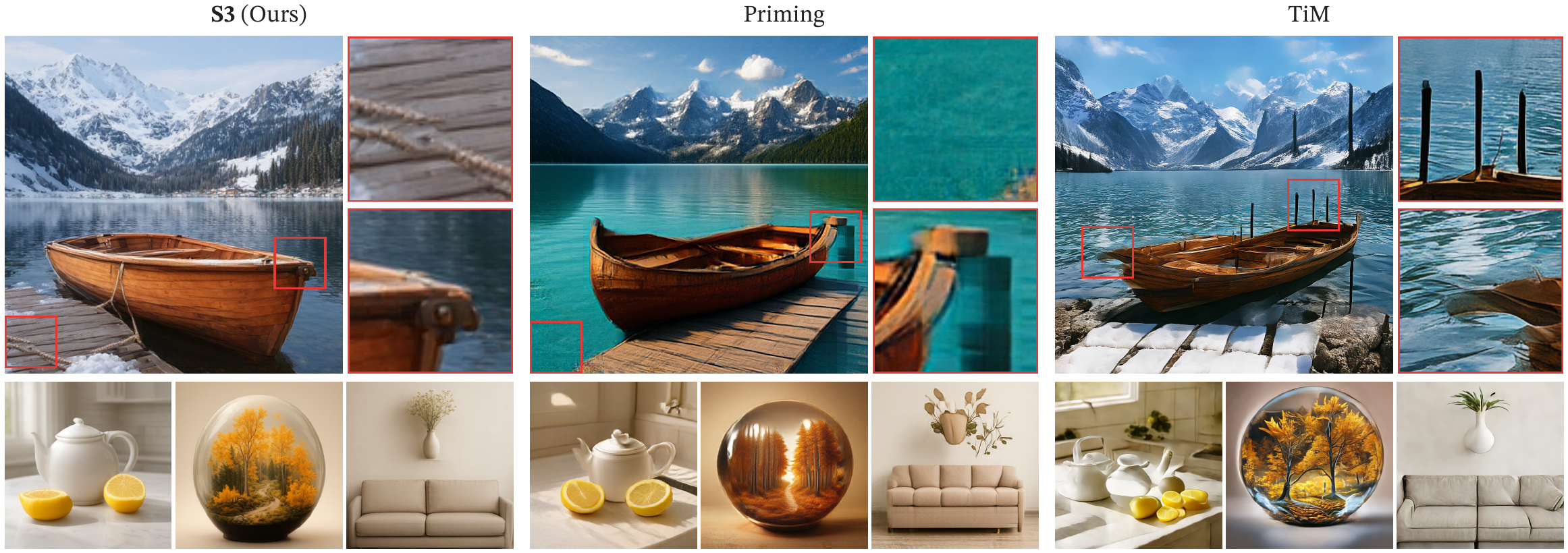}
\caption{\textbf{Curated one-step samples from models trained from scratch} at native resolution: $512$ for \method{}-L and Priming~\cite{park2026priming}, and $1024$ for TiM~\cite{wang2025tim}. Crops enlarge the marked regions to compare local detail. Prompts are in \cref{sec:prompts}.}
\label{fig:qual_onestep}
\vspace{-8pt}
\end{figure*}

\section{Benchmarking One-Step Generation}
\label{sec:experiments}

\myparagraph{Setup.}
We train on approximately \numpairs{} image--caption pairs from Scale-RAE~\cite{tong2026scaling}, FLUX-Reason-6M~\cite{fang2025fluxreason}, Fine-T2I~\cite{ma2026finet2i}, Echo-4o~\cite{ye2025echo4o}, and i1~\cite{zeng2026i1}. Our main model, \method{}-L, uses a frozen DINOv2-B~\cite{oquab2024dinov2} dense visual encoder, a frozen Qwen3-VL-2B~\cite{bai2025qwen3vl} text encoder, a 24-block MMDiT~\cite{esser2024scaling} generator of width 1024 (918M parameters), and a frozen caption-conditioned decoder (\cref{sec:addn_training_details}).
We train the generator from scratch for 120k steps at resolutions up to $512{\times}512$ and report results at $512{\times}512$ without guidance. \Cref{sec:addn_training_details} details the training, and \cref{tab:hparams} lists all loss weights, optimizer settings, noise views and self-compression settings.
We measure prompt alignment with GenEval~\cite{ghosh2023geneval} (553 prompts) and DPG-Bench~\cite{hu2024ella} (1,065 prompts), and predicted human preference with HPSv3~\cite{ma2025hpsv3} on the 3,200 evaluation prompts of HPD~v2~\cite{wu2023hpsv2}. We evaluate each baseline's released checkpoint at its native resolution, with the sampling settings in \cref{sec:bench_details}.

\myparagraph{Comparison with prior work.}
\Cref{tab:main} compares \method{}-L with multi-step generators, one-step generators built on pretrained models, and the two one-step models trained from scratch, TiM~\cite{wang2025tim} and the concurrent Priming Models~\cite{park2026priming}. \method{}-L outperforms TiM across all benchmarks, raising GenEval from 0.66 to 0.82 and HPSv3 from 6.81 to 10.02. Within GenEval, the largest gains are in position (0.57 to 0.83) and attribute binding (0.42 to 0.68). \method{}-L matches Priming's GenEval score of 0.82, trails it on DPG-Bench (78.8 vs.\ 82.6), and scores higher on HPSv3 (10.02 vs.\ 8.56).
\Cref{sec:full_results} provides category-wise scores. On DPG-Bench, the largest gap to the strongest models is in the \textit{Other} category, which covers counting and rendered text and remains challenging for all three models trained from scratch. On HPSv3, the gaps are largest on \textit{animation} and \textit{painting} prompts and smallest on \textit{photo} prompts.

\looseness=-1
\Crefrange{fig:app_more_samples_a}{fig:app_more_samples_f} compare uncurated one-step samples of the three models trained from scratch for a wide variety of prompts, with the same seeds 0 to 3 for each model.
We observe that TiM tends to accentuate high-frequency detail. 
We measure sharpness using the variance of the Laplacian~\cite{pechpacheco2000diatom} over 1{,}000 samples per model and the real photos whose captions we use for generation. 
The average is 1{,}468 for TiM, 341 for \method{}-L, and 331 for Priming, compared with 612 for the photos. 
In \cref{fig:qual_onestep}, the accentuated detail shows on the posts and the rowboat's bow (right).
We also observe that Priming sometimes shows patch-aligned discontinuities. Following Wang et al.~\cite{wang2002noreference}, we compare the luminance difference between neighboring pixels across patch boundaries with that within patches, where a larger difference indicates visible seams. These differences are 36\% larger at the boundaries for Priming, 13\% for \method{}-L, and 4\% for the photos, and no larger for TiM. In \cref{fig:qual_onestep}, 
such seams are visible in the water beside the rowboat (middle). We provide additional details in \cref{sec:image_stats}.

\begin{table}[t]
\centering
\small
\setlength{\tabcolsep}{3pt}
\renewcommand{\arraystretch}{1.05}
\caption{\textbf{Ablation of the training objective.} One-step results at $512{\times}512$. All variants use the same architecture, data, and training budget of 30k steps. The full objective is shaded gray.}
\begin{tabularx}{\linewidth}{@{}X ccc@{}}
\toprule
Objective & \hup{GenEval} & \hup{DPG} & \hup{HPSv3} \\
\midrule
$\Llat$ & 0.19 & 23.0 & \llap{$-$}9.90 \\
${\Llat + \Lpixrec}$ & 0.67 & 42.4 & \llap{$-$}8.17 \\
${\Llat + \Lselflat}$ & 0.62 & 59.4 & \llap{$-$}2.94 \\
${\Llat + \Lselflat + \Lselfpix}$ & 0.62 & 74.1 & 7.50 \\
\defrow \multicolumn{1}{@{}>{\columncolor{gray1}[0pt][\tabcolsep]}l}{${\Llat + \Lpixrec + \Lselflat + \Lselfpix}$} & 0.80 & 78.1 & \multicolumn{1}{>{\columncolor{gray1}[\tabcolsep][0pt]}c@{}}{8.60} \\
\bottomrule
\end{tabularx}
\vspace{-6pt}
\label{tab:abl_objective}
\end{table}

\myparagraph{Training objective ablation.}
We ablate each loss with a shared training budget of 30k steps (\cref{tab:abl_objective,fig:app_ablation_samples}). Adding low-noise pixel supervision, $\Lpixrec$, to the latent loss raises GenEval from 0.19 to 0.67 and DPG-Bench from 23.0 to 42.4, but HPSv3 remains low at $-8.17$. Replacing $\Lpixrec$ with self-compression raises HPSv3 to 7.50 and DPG-Bench to 74.1, with GenEval at 0.62. The full objective performs best on all three benchmarks, indicating that low-noise real-image supervision and high-noise self-compression are complementary.
\Cref{sec:abl_results} further examines target construction, model size, and encoder choice. A rollout with ${k=2}$, which needs one additional generator pass per training step instead of three, reaches 75.2 on DPG-Bench and 7.41 on HPSv3, against 78.1 and 8.60 for ${k=4}$. An EMA target lowers GenEval by 0.02 and raises HPSv3 by 0.69. With roughly half the parameters, \method{}-B remains close to \method{}-L, and a 1.38B generator using PE-Spatial-L, a dense visual encoder from a different family, reaches 0.81 on GenEval, 77.0 on DPG-Bench, and 7.55 on HPSv3.

\section{Beyond Text-to-Image Generation}
\label{sec:beyond}

\looseness=-1
Two properties of \method{} enable it to go beyond text-to-image generation. First, the frozen encoder maps real images onto the sphere, ${v = f(E(x))}$, and the generator recovers a clean latent from any noise angle in one evaluation. To edit a real image, diffusion and flow models instead usually recover its noise by running the sampler backward~\cite{song2021ddim,kwon2023asyrp,dalva2025fluxspace} or re-run many sampling steps from a noised copy~\cite{meng2022sdedit}. Second, the encoder’s dense visual representation makes subjects easy to identify and manipulate through their tokens.

\begin{figure*}[p]
\centering
\includegraphics[width=0.99\linewidth]{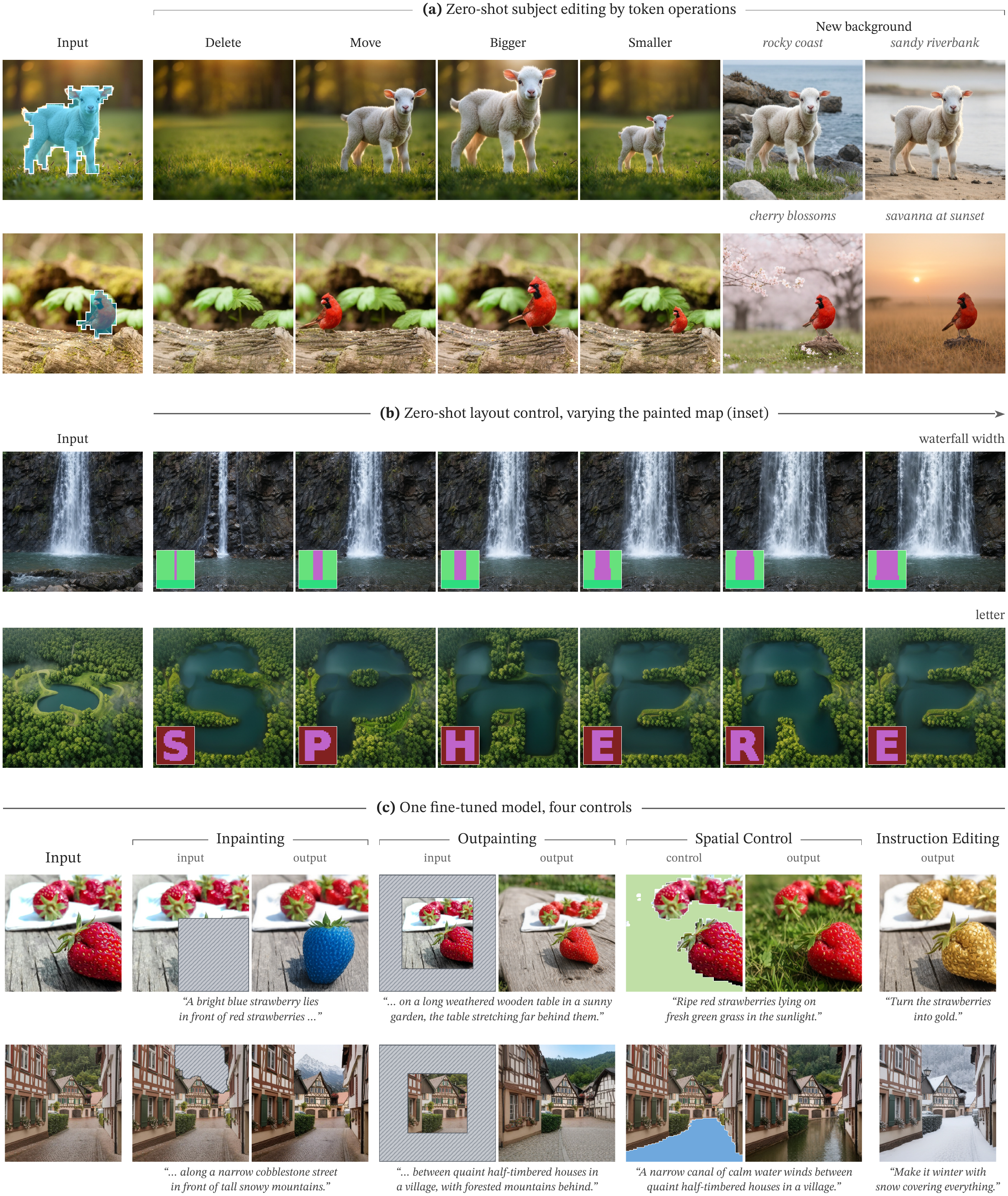}
\caption{\textbf{Curated editing and control examples beyond text-to-image generation.} (a)~Zero-shot editing of the subject. Italics name the new background. (b)~Zero-shot layout control, where each output follows the painted map in its inset. (c)~One fine-tuned model for inpainting, outpainting, spatial control from a segmentation map, and instruction-based editing of a source photo. Hatched regions mark the content to generate, and the quotes are excerpts of the full prompts (\cref{sec:prompts}). Every output takes one forward pass without guidance.}
\label{fig:zeroshot}
\end{figure*}

\myparagraph{Zero-shot editing.}
\label{sec:zsedit}
Our generator edits images in one step without editing-specific training. For each edit, we assemble a canvas from an input image's tokens, re-noise it to a high angle, and pass it through the generator. For subject edits, we copy selected tokens back to preserve them exactly (\cref{sec:zsedit_details} describes each operation). We identify the subject's tokens with a lightweight segmentation head trained on frozen tokens using pseudo-labels, without paired edits. With the null caption, we can \emph{delete} or \emph{move} the lamb or make it \emph{bigger} or \emph{smaller}, while the generator fills in the surrounding grass (\cref{fig:zeroshot}a). To change the \emph{background}, we keep only the subject and supply a caption describing the new scene. This places the lamb on a rocky coast and the cardinal among cherry blossoms, preserving the cardinal's crest and black mask. We also use the canvas to control layout, filling each region of a painted class map with the image's own tokens of that class. This widens the waterfall and reshapes the lake into each letter of SPHERE (\cref{fig:zeroshot}b). These operations rely on reading objects from their tokens. The segmentation head achieves an mIoU of 0.55 on our latents but at most 0.05 on the pixel-reconstruction latents of other one-step generators (\cref{tab:readability}). Even with our subject mask, those models need lower noise angles and can leave artifacts, such as blocks of the latent grid where TiM deletes the lamb (\cref{sec:zs_baselines}). Token operations also have a natural limit: the same tokens encode a subject’s shape and pose, so the two cannot be edited separately.

\myparagraph{Versatile editing with fine-tuning.}
\label{sec:omni}
A short fine-tuning stage of 20k steps turns \method{}-L into one model for inpainting, outpainting, spatial control, and instruction-based editing (\cref{fig:zeroshot}c).
Prior work uses separate multi-step models or adapters~\cite{lugmayr2022repaint,brooks2023instructpix2pix,zhang2023controlnet}, or concatenates source and target tokens in one multi-step generator~\cite{xiao2025omnigen,labs2025kontext}. We follow the latter in the latent space of our frozen encoder. The source image enters as its own encoder tokens, with learned tokens marking the regions to fill and class embeddings for a segmentation map (\cref{sec:omni_details}). With this one model, we can mask a region and caption what should fill it, redraw a scene from an edited segmentation or depth map, or give a free-form instruction without any mask (\cref{fig:omni_all}). Each task takes one forward pass without guidance.

\begin{figure*}[p]
\centering
\includegraphics[width=\linewidth]{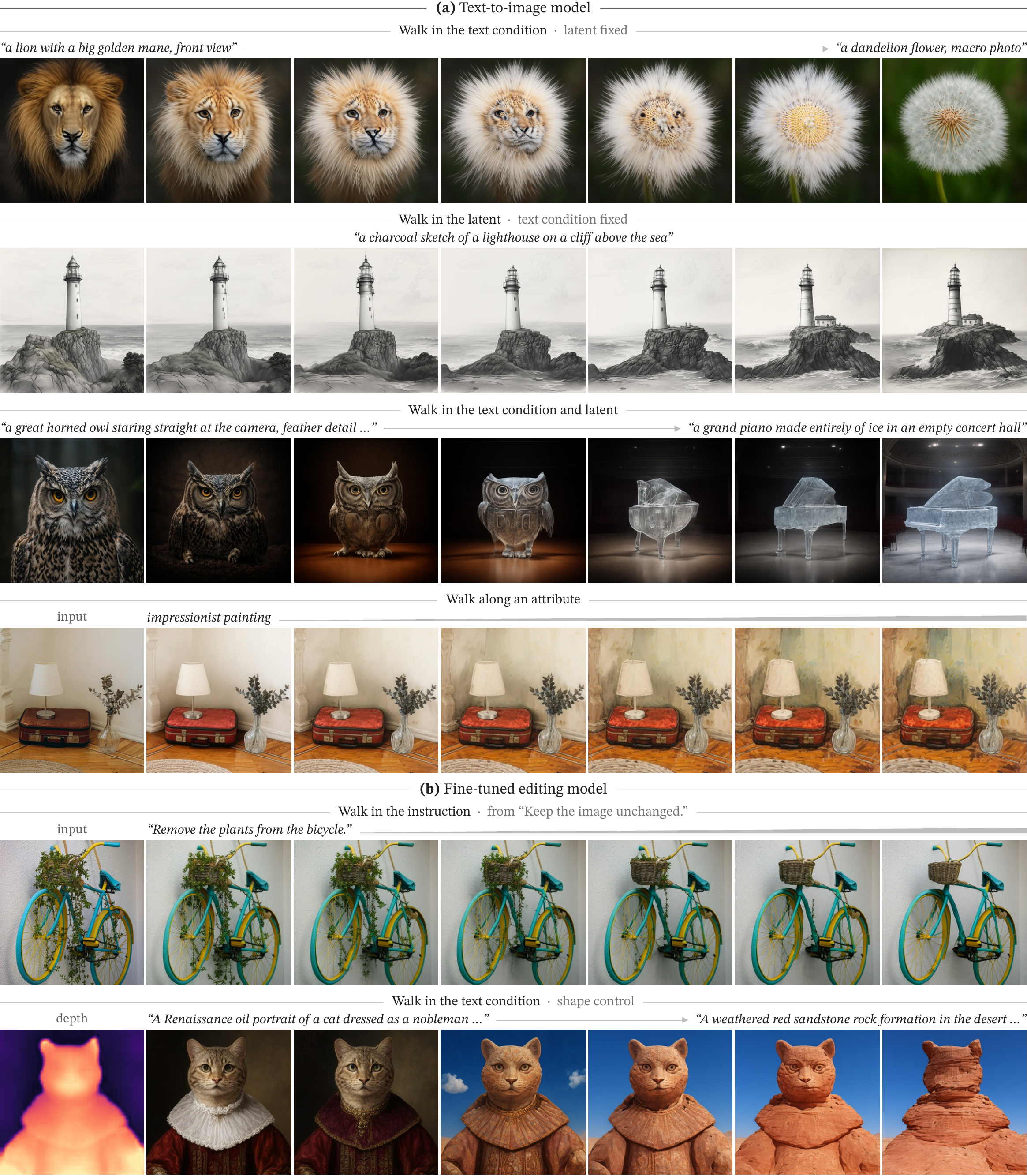}
\caption{\textbf{Walks on the sphere.} (a)~\method{}-L. The first three rows move the text condition, the starting latent, or both (with an arrow marking an interpolation between two prompts). The last row moves the latent of a photo toward an attribute, with strengths (growing left to right as the gray wedge shows) from 0.2 to 1.2. (b)~The fine-tuned model moves the instruction from ``Keep the image unchanged.'' to the quoted edit, and in the last row moves the caption under a fixed depth map. Every output takes one forward pass without guidance. Quotes are excerpts of the full prompts in \cref{sec:prompts}, which also lists the photo sources.}
\label{fig:interp}
\end{figure*}

\myparagraph{Walks on the sphere.}
\label{sec:interp}
A one-step generator maps a starting latent $u^{(0)}$ and a caption $c$ to an image without a sampling trajectory (\cref{eq:onestep}). Interpolating starting latents spherically or caption embeddings linearly traces a continuous \emph{walk} of images (\cref{fig:interp}). Such walks have long probed what a generator has learned~\cite{radford2016dcgan,kang2023gigagan,sauer2023stylegant}. Varying only the text condition preserves the composition, so the lion’s mane becomes a dandelion’s seed head at the same location and scale. Varying only the starting latent moves the charcoal lighthouse from a grassy cliff to a rocky islet with a cottage, and every frame in between is a finished image. Varying both produces coherent intermediate scenes rather than cross-fades, including subjects neither caption names, such as a glass owl on the way to the ice piano.
A walk can also start from a real image by shifting its latent along an attribute direction. Prior diffusion and flow methods apply such directions to internal activations during sampling~\cite{haas2024discovering,dalva2025fluxspace} and invert real images to edit them~\cite{kwon2023asyrp,dalva2025fluxspace}. We instead shift the image latent directly, with an affine map that adjusts each token by its content rather than uniformly. We fit this map in closed form on 100 pairs that our model generates from shared noise, with captions that differ only in the attribute (\cref{sec:latent_dirs} compares it with a mean-difference direction and fewer pairs). One generator pass refines the shifted latent, turning a cow into a soft plushie while preserving the meadow and mountains (\cref{fig:app_walk_forms}), or giving a room the brushwork of an impressionist painting (\cref{fig:interp}a).
With the fine-tuned model, interpolating between ``Keep the image unchanged.’’ and an edit instruction continuously adjusts the edit strength without further training. A fixed depth map also lets us interpolate between captions while preserving the scene’s structure, transforming a cat’s portrait into a sandstone rock formation that retains its outline.

\section{Conclusion}
\label{sec:conclusion}

In this work, we presented a sphere encoder trained from scratch to generate images from text in a single forward pass.
Its central idea is self-compression: the model learns from its own few-step predictions, using a deterministic target for each high-noise input. As the sampler improves, so do the targets, allowing one-step generation to develop during training without a separate distillation stage or pretrained generator.
In one forward pass, \method{}-L reaches 0.82 on GenEval, matching the concurrent Priming Models and outperforming TiM, with the highest HPSv3 score of the three.
Generating in a frozen dense visual encoder's latent space also lets us edit real images through their tokens and explore gradual changes along latent directions. Brief fine-tuning extends the same model to inpainting, spatial control, and instruction-based editing. Together, these results show how native one-step training can support both generation and editing in a shared representation space.
Finally, to the best of our knowledge, this is the first native one-step generative latent autoencoder trained on tens of millions of images. Beyond these applications, it could serve as a fast prior for other imaging tasks, such as inverse problems, video generation, world models, or novel view synthesis.

\clearpage
\section*{Acknowledgments}
This material is based upon work supported by the U.S. Department of Energy, Office of Science, Office of Advanced Scientific Computing Research under the Advancements in AI for Science program. This research used resources from the Argonne Leadership Computing Facility, a U.S. DOE Office of Science user facility at Argonne National Laboratory, which is supported by the Office of Science of the U.S. DOE under Contract No. DE-AC02-06CH11357. Financial and institutional support was provided by the NSF TRAILS Institute (2229885), and Coefficient Giving. Additional financial support was provided by the Science of Trustworthy AI program at Schmidt Sciences. 

{
    \small
    \bibliographystyle{ieeenat_fullname}
    \bibliography{main}
}

\clearpage
\onecolumn
\appendix
\renewcommand{\floatpagefraction}{0.5}%
\renewcommand{\dblfloatpagefraction}{0.5}
\crefalias{section}{appendix}
\crefalias{subsection}{appendix}
\crefalias{subsubsection}{appendix}
\newcommand{\narrowtab}{0.7\linewidth}%

\section{Geometry of the Noisy Views}
\label{sec:app_geometry}

This section derives the angle of a noisy view (\cref{sec:sphere}) and the similarity of two high-noise views (\cref{eq:highview_sim}). Let ${n = NC}$ be the dimension of the flattened latent. The spherify function $f$ rescales a vector to unit root-mean-square norm, so every point of the sphere has norm $\sqrt{n}$. For ${\epsilon \sim \mathcal{N}(0, I)}$ and a fixed point $v$ of the sphere, the norm of $\epsilon$ and its cosine with $v$ concentrate as $n$ grows~\cite{vershynin2018hdp},
\begin{equation}
\lVert \epsilon \rVert^{2} = n\,\big(1 + O(n^{-1/2})\big) \eqcomma \quad \cos(v, \epsilon) = O(n^{-1/2}) \eqcomma
\label{eq:concentration}
\end{equation}
with high probability. Below we keep only the leading terms, which leaves an error of order $n^{-1/2}$ in each cosine, about $10^{-3}$ for our latents of $32 \times 32$ tokens with $768$ channels.

\paragraph{Angle of a noisy view.}
Since $f$ only rescales, the angle between $v$ and its noisy view ${f(v + \sigma\epsilon)}$ is the angle between $v$ and ${v + \sigma\epsilon}$. With \cref{eq:concentration},
\begin{equation}
\cos\big(v, f(v + \sigma\epsilon)\big) = \frac{\lVert v \rVert^{2} + \sigma \langle v, \epsilon \rangle}{\lVert v \rVert \, \lVert v + \sigma\epsilon \rVert} \approx \frac{1}{\sqrt{1 + \sigma^{2}}} \eqcomma
\end{equation}
so the noisy view lies at an angle ${\alpha \approx \arctan\sigma}$ from $v$, as in the sphere encoder~\cite{yue2026sphere}.

\paragraph{Similarity of two high-noise views.}
Let $v$ and $v'$ be the clean latents of two images, noised with the same $\epsilon$ and $\sigma$. With \cref{eq:concentration}, the inner product and the norms of the noisy latents are
\begin{align}
\langle v + \sigma\epsilon, \, v' + \sigma\epsilon \rangle
&= \langle v, v' \rangle + \sigma \langle v + v', \epsilon \rangle + \sigma^{2} \lVert \epsilon \rVert^{2}
\approx n \, \big( \cos(v, v') + \sigma^{2} \big) \eqcomma \\
\lVert v + \sigma\epsilon \rVert^{2}
&\approx \lVert v' + \sigma\epsilon \rVert^{2} \approx n\,(1 + \sigma^{2}) \eqdot
\end{align}
Dividing by the product of the norms and writing ${\sigma = \tan\alpha}$ gives
\begin{equation}
\cos\big(\vhi, \vhi'\big) \approx \frac{\sigma^{2} + \cos(v, v')}{1 + \sigma^{2}} = \sin^{2}\!\alpha + \cos^{2}\!\alpha \, \cos(v, v') \eqcomma
\end{equation}
which is \cref{eq:highview_sim}. The image term vanishes at $90^\circ$, where both views equal the spherified noise $f(\epsilon)$, whatever the two images. With independent draws $\epsilon$ and $\epsilon'$, the term ${\sigma^{2}\lVert\epsilon\rVert^{2}}$ becomes ${\sigma^{2}\langle\epsilon,\epsilon'\rangle = O(\sigma^{2}\sqrt{n})}$, which is negligible next to the squared norms ${n\,(1 + \sigma^{2})}$. The similarity is then ${\cos^{2}\!\alpha\,\cos(v, v')}$ instead, so two views with different noise are nearly orthogonal at $90^\circ$, even for the same image. The same approximations give ${\vhi \approx \cos\alpha \, v + \sin\alpha \, \epsilon}$, so the image enters a high-noise view only with weight $\cos\alpha$. This weight vanishes at $90^\circ$, where the view is determined by its noise alone.

\paragraph{Consequences for one-step generation.}
One-step generation starts at $90^\circ$, where the view no longer depends on the image. For a given noise, the input of the generator, the view and the caption, is then the same for all training images with the same caption, and nearly so for images whose captions are close enough that the model cannot tell them apart. A regression onto the training image thus has one input and as many targets as such images. A squared loss is minimized by their mean, an $\ell_1$ loss by their coordinate-wise median, and a cosine loss by the mean of their directions, each a blend of the targets rather than one of them (\cref{sec:selfcomp}). For the same reason, the rollout of \cref{eq:multistep} re-noises along its starting point. Its inputs, and with them the $k$-step prediction, are then determined by the starting point and the caption. Fresh noise would instead place each step at a nearly orthogonal point, so the target would vary between draws and be averaged again (\cref{tab:abl_self}).

\section{Additional Ablations and Analysis}
\label{sec:ablations}\label{sec:abl_results}

\begin{figure*}[t]
\centering
\includegraphics[width=1.0\linewidth]{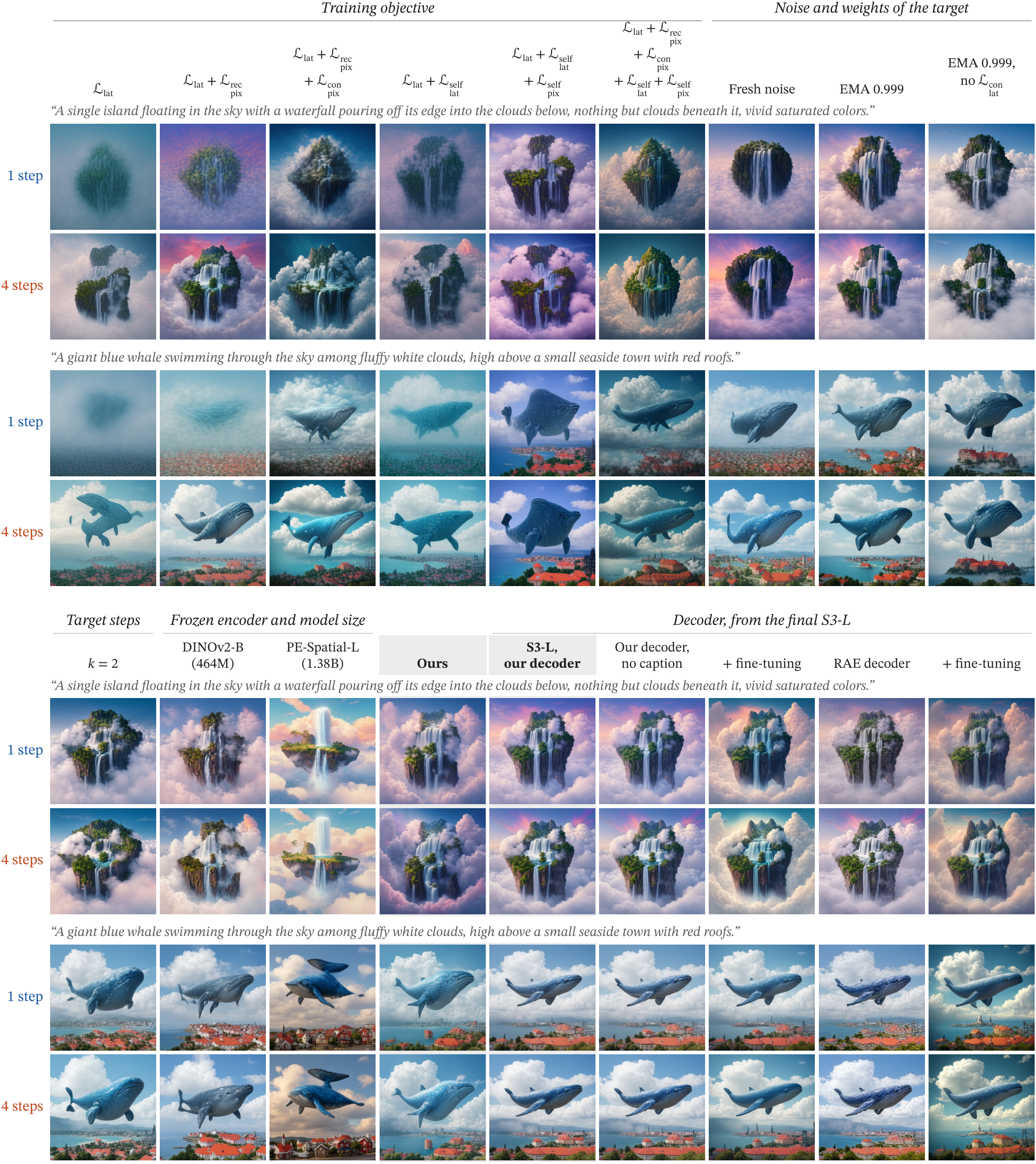}
\caption{
\textbf{One-step and four-step samples of the ablation models} of \cref{tab:abl_all}, in its order, for two prompts. We omit the model trained with the current weights and without $\Lcon$, which collapses to the same output for every prompt. Ours, shaded gray, uses our objective at the ablation budget. The last five columns start from the final \method{}-L, shown first and shaded gray, and change only its decoder, with or without fine-tuning the generator.}
\label{fig:app_ablation_samples}
\end{figure*}

This section ablates the design choices behind our training. \Cref{sec:abl_objective_app} varies the losses of our objective, and \cref{sec:abl_selfcomp} varies how \tself{self-compression} builds its target, from the noise and weights of its rollout to its number of steps. \Cref{sec:other_encoders} changes the frozen encoder and the size of the model, \cref{sec:abl_decoder} tests how much the generator depends on its decoder, and \cref{sec:app_training_progress} follows the self-compression target over the training of \method{}-L. We train the ablation models in \cref{tab:abl_all} from scratch for 30k steps, compared with 120k for \method{}-L. We train at $256{\times}256$ for the first 15k steps, warming up the self-compression loss weights over the first 2.5k steps, then train at mixed resolutions for the remaining 15k steps (\cref{sec:addn_training_details}). The decoder study instead starts from the final \method{}-L of \cref{tab:main}, and \cref{fig:app_ablation_samples} shows one-step and four-step samples of these different models.

\begin{table}[!ht]
\centering
\small
\setlength{\tabcolsep}{6pt}
\newcommand{\z}{\phantom{0}}%
\begin{tabular*}{\narrowtab}{@{\extracolsep{\fill}}l ccc@{}}
\toprule
Model & \hup{GenEval} & \hup{DPG} & \hup{HPSv3} \\
\midrule
\rowcolor{gray1}[0pt][0pt]
\multicolumn{4}{@{}l@{}}{\textit{Training objective}} \\
$\Llat$ & 0.19 & 23.0 & \llap{$-$}9.90 \\
${\Llat + \Lpixrec}$ & 0.67 & 42.4 & \llap{$-$}8.17 \\
${\Llat + \Lpixrec + \Lpixcon}$ & 0.77 & 73.3 & 4.36 \\
${\Llat + \Lselflat}$ & 0.62 & 59.4 & \llap{$-$}2.94 \\
${\Llat + \Lselflat + \Lselfpix}$ & 0.62 & 74.1 & 7.50 \\
${\Llat + \Lpixrec + \Lpixcon + \Lselflat + \Lselfpix}$ & 0.82 & 77.7 & 7.94 \\
\midrule
\rowcolor{gray1}[0pt][0pt]
\multicolumn{4}{@{}l@{}}{\textit{Noise and weights of the self-compression target}} \\
Fresh noise & 0.78 & 67.3 & 5.24 \\
EMA 0.999 & 0.78 & 77.8 & 9.29 \\
EMA 0.999, no $\Lcon$ & 0.79 & 76.7 & \llap{1}1.13 \\
Current weights, no $\Lcon$ & 0.00 & \z4.1 & \llap{$-$1}0.22 \\
\midrule
\rowcolor{gray1}[0pt][0pt]
\multicolumn{4}{@{}l@{}}{\textit{Steps of the self-compression target}} \\
${k = 2}$ & 0.76 & 75.2 & 7.41 \\
\midrule
\rowcolor{gray1}[0pt][0pt]
\multicolumn{4}{@{}l@{}}{\textit{Frozen encoder and model size}} \\
DINOv2-B (\method{}-B, 464M) & 0.80 & 77.6 & 8.08 \\
PE-Spatial-L (1.38B) & 0.81 & 77.0 & 7.55 \\
\midrule
\rowcolor{purple0}[0pt][0pt]
\multicolumn{4}{@{}l@{}}{\textit{Ours}} \\
\begin{tabular}[c]{@{}l@{}}${\Llat + \Lpixrec + \Lselflat + \Lselfpix}$,\\ DINOv2-B, \method{}-L, current weights with ${k=4}$\end{tabular} & 0.80 & 78.1 & 8.60 \\
\midrule
\rowcolor{gray1}[0pt][0pt]
\multicolumn{4}{@{}l@{}}{\textit{Decoder, from the final \method{}-L of \cref{tab:main}}} \\
\method{}-L, our decoder & 0.82 & 78.8 & \llap{1}0.02 \\
Our decoder, no caption & 0.81 & 78.0 & 9.92 \\
\quad + fine-tuning, 5k steps & 0.81 & 78.6 & 9.96 \\
RAE decoder & 0.78 & 77.5 & 5.58 \\
\quad + fine-tuning, 5k steps & 0.79 & 78.5 & 8.25 \\
\bottomrule
\end{tabular*}
\caption{
\textbf{Ablations.} One-step results at $512{\times}512$ without guidance. Every model above the last group trains from scratch for 30k steps, 15k at $256{\times}256$ and then 15k in the mixed-resolution stage. Ours takes its \tself{self-compression} target from ${k=4}$ steps of the current weights, which re-noise along the starting point. Rows in the first group list their full objectives, and the rows of the next three groups name how they depart from ours. The frozen encoders come with generators of the given sizes, each with a decoder trained on its latent. The last group starts from the final \method{}-L and changes only the decoder, with or without fine-tuning the generator.
}
\label{tab:abl_all}\label{tab:abl_self}\label{tab:pe_spatial}
\end{table}

\subsection{Training Objective}
\label{sec:abl_objective_app}\label{sec:pixcon}\label{sec:app_objective_steps}
The latent loss of the sphere latent encoder alone reaches only 0.19 on GenEval, 23.0 on DPG, and $-9.90$ on HPSv3. Its one-step samples average over the possible images and show no clear subject, while four steps of the same model already give recognizable images. The model has thus learned a multi-step sampler, not a one-step generator. The remaining losses play distinct roles. The \tpix{pixel loss} on the low-noise view ties the prediction to real images and mainly improves prompt adherence and structure. It raises GenEval to 0.67 and DPG to 42.4, while HPSv3 remains low at $-8.17$, and its one-step samples show the subject but stay faint and lack fine detail. \tself{Self-compression} turns the multi-step sampler into a one-step generator, since it trains the one-step prediction toward the model's own four-step prediction. In place of the pixel loss, its latent term alone raises GenEval from 0.19 to 0.62, DPG to 59.4, and HPSv3 to $-2.94$, although the one-step samples stay hazy. Its pixel term then lifts DPG to 74.1 and HPSv3 to 7.50, and the one-step samples become as sharp as the four-step samples. GenEval stays at 0.62, however, and the shapes drift, as with the island that breaks into pieces and the misshapen whale. Our objective combines the two and reaches 0.80 on GenEval, 78.1 on DPG, and 8.60 on HPSv3, with sharp one-step samples that keep the attributes of each prompt.

The original sphere encoder also supervises the high-noise view with a pixel loss, the consistency loss of \cref{eq:pix_con}, which matches the decoded high-noise prediction to the decoded low-noise prediction. It improves prompt adherence but mutes colors and contrast. Added to the pixel loss on the low-noise view, it raises GenEval to 0.77 and DPG to 73.3, yet the island stays dark even though the prompt asks for vivid saturated colors. Added to our objective, it raises GenEval from 0.80 to 0.82 but lowers DPG to 77.7 and HPSv3 to 7.94, and the island and the town under the whale turn darker. We therefore leave this loss out and let the pixel term of self-compression supervise the high-noise prediction.

\subsection{Self-Compression Target}
\label{sec:abl_selfcomp}

\paragraph{Noise.}
Re-noising each step of the rollout with fresh noise, instead of along its starting point $\vhi$, makes the $k$-step prediction a random function of the input, so the target varies between draws. GenEval drops only from 0.80 to 0.78, but DPG drops from 78.1 to 67.3 and HPSv3 from 8.60 to 5.24, as expected from a target that again pulls the prediction toward an average (\cref{sec:selfcomp}). The samples stay sharp but turn plainer and drop details of the prompt, such as the sea beside the town under the whale, which becomes a field of roofs.

\paragraph{Weights.}
Targets that a model produces for itself often come from an exponential moving average (EMA) of its weights~\cite{song2023consistency,frans2025shortcut}, so we also test an EMA target with decay 0.999. It changes more slowly than the model, and its rollout cannot reuse the one-step prediction, which costs one more forward pass of $G$ per training step. With $\Lcon$, it stays close to the current weights on GenEval and DPG and raises HPSv3 from 8.60 to 9.29. The slower target also lets training run without $\Lcon$, which ties the high-noise prediction to the low-noise prediction and keeps self-compression from collapsing (\cref{sec:total}). HPSv3 then rises to 11.13, the highest score in \cref{tab:abl_all}, with 0.79 on GenEval and 76.7 on DPG. The samples turn brighter, as with the white clouds around the island, and render the small town under the whale as one large building. With the current weights, training without $\Lcon$ collapses to 0.00 on GenEval, 4.1 on DPG, and $-10.22$ on HPSv3, and the model returns the same blue streaks for every prompt. \method{}-L keeps the current weights with $\Lcon$, which gives higher GenEval and DPG and needs neither a second copy of the parameters nor the extra forward pass.

\paragraph{Number of steps.}
A target from $k$ steps adds $k{-}1$ forward passes of $G$ to each training step, since the rollout reuses the one-step prediction as its first step. With ${k=2}$, which needs one additional pass instead of three, the model reaches 0.76 on GenEval, 75.2 on DPG, and 7.41 on HPSv3. Its samples follow the prompts less closely than ours, as with the pale island under a prompt that asks for vivid saturated colors, but they remain sharp and coherent. A shorter rollout refines the one-step prediction less, so its target likely improves more slowly over training, and we expect a longer budget to narrow the gap to ${k=4}$, which \method{}-L uses.

\subsection{Frozen Encoder and Model Size}
\label{sec:abl_enc_dec}\label{sec:other_encoders}
Our formulation needs only a frozen encoder whose latent can be mapped onto the sphere and a decoder trained on that latent, so it is tied neither to DINOv2-B nor to the size of \method{}-L. We first train a generator of 16 blocks of width 1536 (1.38B parameters) in the spherical latent space of PE-Spatial-L/14~\cite{bolya2025pe}, a dense visual encoder from a different family, applied at $448{\times}448$ for $32{\times}32$ tokens with 1024 channels. Its decoder is trained on its latent as for DINOv2-B, and it uses the same objective. It reaches 0.81 on GenEval, 77.0 on DPG, and 7.55 on HPSv3, close to ours and above TiM~\cite{wang2025tim} on every benchmark of \cref{tab:main}. Its samples are sharp and differ in composition from those in the latent space of DINOv2-B, as with the flat island and its single waterfall. A generator of about half the size also comes close. In the latent space of DINOv2-B, \method{}-B, with 12 blocks of width 1024 (464M parameters), reaches 0.80 on GenEval, 77.6 on DPG, and 8.08 on HPSv3, against 0.80, 78.1, and 8.60 for \method{}-L at the same budget.

\subsection{Coupling with the Decoder}
\label{sec:abl_decoder}
Our generator learns through its decoder, since the pixel loss and the pixel term of \tself{self-compression} decode its predictions with $D$. We therefore test how much the final \method{}-L depends on this decoder. We first decode its latents with the public RAE decoder for DINOv2-B with registers at $512{\times}512$, trained on ImageNet~\cite{zheng2025rae}. This decoder reads the same latent as ours, the final tokens of DINOv2-B after its last layer normalization without the learned scale and shift, which gives every token of a real image unit RMS, so our latents enter it unchanged. Without any training, it renders the latents of \method{}-L as coherent images with the right layout and content. GenEval drops from 0.82 to 0.78 and DPG from 78.8 to 77.5, while HPSv3 falls from 10.02 to 5.58, and the images look softer and less saturated. We then fine-tune the generator for 5k steps with the objective of its mixed-resolution stage, with the frozen RAE decoder in place of ours in every loss that decodes to pixels. DPG returns to 78.5, close to the 78.8 of \method{}-L, GenEval rises to 0.79, and HPSv3 to 8.25. Within 5k steps, the generator thus adapts to a decoder it was never trained with and recovers most of the drop in DPG and HPSv3. The caption input of our decoder matters much less. Decoding with an empty caption lowers GenEval to 0.81, DPG to 78.0, and HPSv3 to 9.92, and 5k steps of fine-tuning with the empty caption bring DPG to 78.6 and HPSv3 to 9.96, with a slight shift in color. The layout, objects, and attributes of an image thus live in the latent of the generator, which a public decoder for the same latent space can read, while image quality depends on the generator being matched to its decoder.

\subsection{Training Progress}
\label{sec:app_training_progress}
\begin{figure*}[t]
\centering
\includegraphics[width=\linewidth]{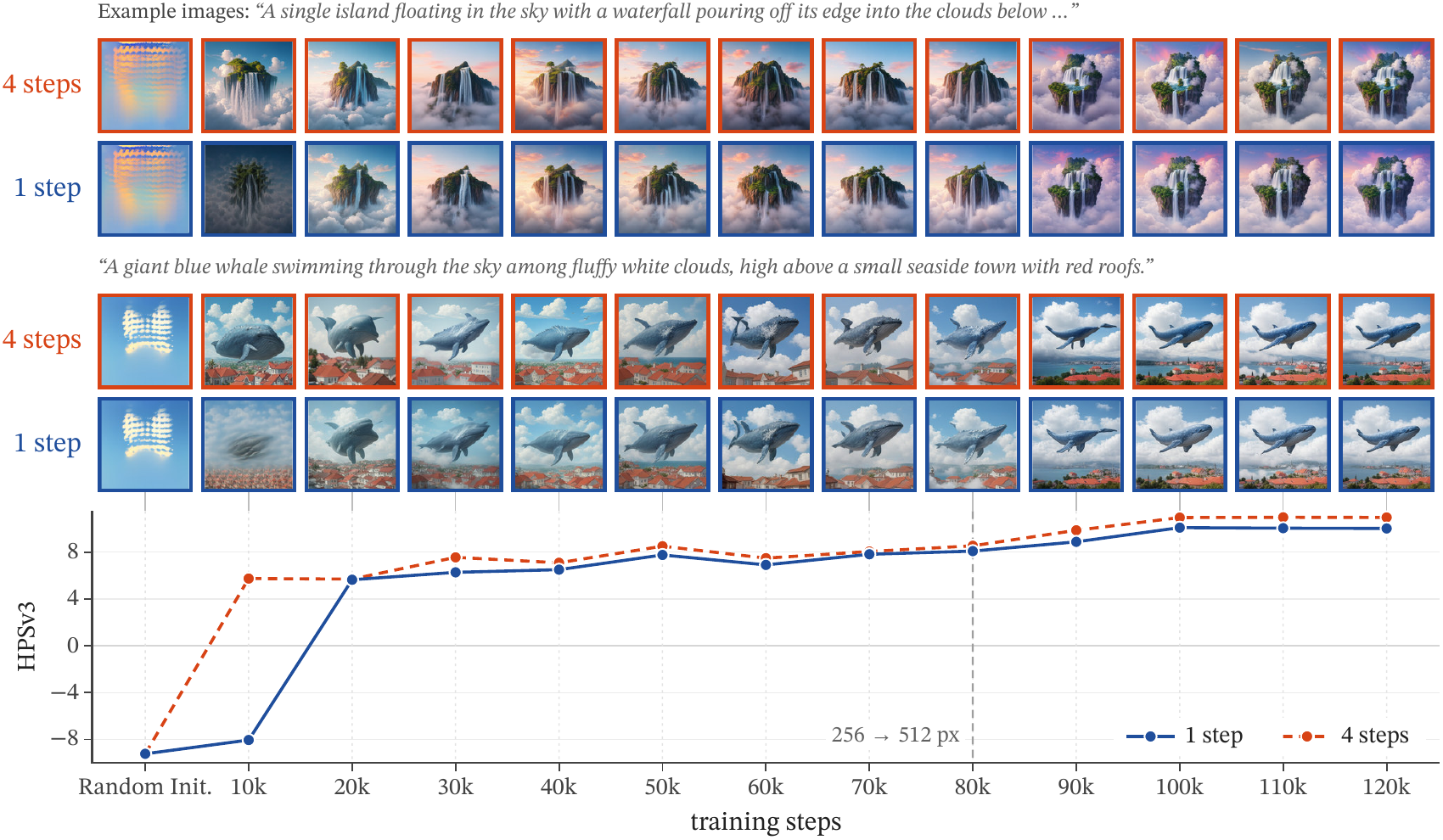}
\caption{
\textbf{One-step and four-step samples over training.} HPSv3 of \method{}-L at one and four steps, averaged over the whole benchmark of \cref{tab:main}, with example images for two prompts.}
\label{fig:app_training_progress}
\end{figure*}

Since the self-compression target comes from the current weights, the one-step and four-step samples of \method{}-L improve together over training (\cref{fig:app_training_progress}). At initialization, both score $-9.22$ on HPSv3, averaged over the whole benchmark as in \cref{tab:main}. The four-step samples improve first and reach 5.74 at 10k steps, while the one-step samples remain at $-8.04$. At this checkpoint, four steps already draw the island and the whale, which one step still renders as a blur. Once the weight of $\Lself$ rises from zero at 15k steps (\cref{tab:hparams}), the one-step samples catch up, with 5.64 against 5.70 at 20k steps. Because the rollout starts from the one-step prediction, a better one-step prediction in turn gives a better four-step target, and both scores then rise together, to 10.02 at one step and 10.96 at four steps at the end of training. The final one-step samples match the content and layout of the four-step samples, which add a deeper blue to the whale and a few more buildings to the town.

\section{Benchmarking Details}
\label{sec:bench_details}

\subsection{Evaluation Protocol}
\label{sec:eval_details}

We evaluate every model in \cref{tab:main} ourselves to apply a common protocol and to report the per-category scores in \cref{tab:main,tab:percat}. For GenEval~\cite{ghosh2023geneval}, we generate four images for each of the 553 prompts and score them with the official evaluator, which uses a Mask2Former detector~\cite{cheng2022mask2former}. For each of the 1{,}065 DPG-Bench prompts~\cite{hu2024ella}, we tile four generated images into a $2{\times}2$ grid at their native resolution. The official script splits the grid and uses the mPLUG-large VQA model to answer the questions of the prompt for each image. It scores a question as zero when a question it depends on fails, and then averages the scores of the four images. For HPSv3~\cite{ma2025hpsv3}, we generate one image for each of the 3{,}200 HPD~v2 evaluation prompts~\cite{wu2023hpsv2} and report the mean score. We use the benchmark prompts as provided, without rewriting or enhancement, and fix the seed for each prompt and image index across models.

\paragraph{Baseline settings.}
We run each baseline from its released checkpoint with the sampler and guidance that its model card or official code recommends (\cref{tab:baseline_settings}). 
Since our work targets one-step generation, we sample all one- and few-step baselines with a single step. 
Following TwinFlow~\cite{cheng2026twinflow}, we evaluate the four-step V2.0 LoRA of Qwen-Image-Lightning at one step, with an effective scheduler shift of 3 and no CFG. For SDXL-DMD2, we use the one-step U-Net with the LCM scheduler at timestep 399. Qwen-Image applies CFG only with a negative prompt, so we pass a single space as its negative prompt.
We run Qwen-Image at $1328{\times}1328$, the square resolution of its model card, and the two one-step models built on it, Qwen-Image-Lightning and TwinFlow-20B, at $1024{\times}1024$.
We disable the safety checker of InstaFlow to keep all samples, and use the authors' sampler for TiM and the online (non-EMA) weights for Priming. To check our setup, we compare our scores with those published for the released checkpoints. For SDXL, SANA-1.6B, Qwen-Image, TwinFlow-20B, TiM, and Priming, our scores agree within 0.03 on GenEval and within about two points on DPG-Bench.

\begin{table}[!ht]
\centering
\footnotesize
\setlength{\tabcolsep}{5pt}
\newcommand{\nfe}[2][]{\makebox[1.0em][r]{#2}\makebox[1.8em][l]{#1}}%
\begin{tabular*}{\linewidth}{@{\extracolsep{\fill}}l l c c l@{}}
\toprule
Model & Checkpoint & Res. & NFE & Guidance \\
\midrule
\rowcolor{gray1}[0pt][\tabcolsep]
\multicolumn{5}{@{}l}{\textit{Multi-step}} \\
SDXL & \texttt{stabilityai/stable-diffusion-xl-base-1.0} & 1024 & \nfe[${}\times 2$]{50} & CFG 5.0 \\
PixArt-$\Sigma$ & \texttt{PixArt-alpha/PixArt-Sigma-XL-2-1024-MS} & 1024 & \nfe[${}\times 2$]{20} & CFG 4.5 \\
SD3-Medium & \texttt{stabilityai/stable-diffusion-3-medium-diffusers} & 1024 & \nfe[${}\times 2$]{28} & CFG 7.0 \\
SANA-1.6B & \texttt{Efficient-Large-Model/Sana\_1600M\_1024px\_diffusers} & 1024 & \nfe[${}\times 2$]{20} & CFG 4.5 \\
FLUX.1-dev & \texttt{black-forest-labs/FLUX.1-dev} & 1024 & \nfe{50} & CFG$^\ast$ 3.5 \\
Qwen-Image & \texttt{Qwen/Qwen-Image} & 1328 & \nfe[${}\times 2$]{50} & CFG 4.0 \\
Z-Image & \texttt{Tongyi-MAI/Z-Image} & 1024 & \nfe[${}\times 2$]{50} & CFG 4.0 \\
\addlinespace[2pt]
\rowcolor{gray1}[0pt][\tabcolsep]
\multicolumn{5}{@{}l}{\textit{One-step, from pretrained generators}} \\
InstaFlow-0.9B & \texttt{XCLiu/instaflow\_0\_9B\_from\_sd\_1\_5} & 512 & \nfe{1} & CFG$^\ast$ \\
SDXL-DMD2 & \texttt{tianweiy/DMD2}, one-step U-Net on SDXL & 1024 & \nfe{1} & CFG$^\ast$ \\
FLUX.1-schnell & \texttt{black-forest-labs/FLUX.1-schnell} & 1024 & \nfe{1} & CFG$^\ast$ \\
SD3.5-Large-Turbo & \texttt{stabilityai/stable-diffusion-3.5-large-turbo} & 1024 & \nfe{1} & CFG$^\ast$ \\
SANA-Sprint-0.6B & \texttt{Efficient-Large-Model/Sana\_Sprint\_0.6B\_1024px\_diffusers} & 1024 & \nfe{1} & CFG$^\ast$ 4.5 \\
SANA-Sprint-1.6B & \texttt{Efficient-Large-Model/Sana\_Sprint\_1.6B\_1024px\_diffusers} & 1024 & \nfe{1} & CFG$^\ast$ 4.5 \\
Qwen-Image-Lightning & \texttt{lightx2v/Qwen-Image-Lightning}, 4-step V2.0 LoRA & 1024 & \nfe{1} & CFG$^\ast$ \\
TwinFlow-20B & \texttt{inclusionAI/TwinFlow}, Qwen-Image v1.0 & 1024 & \nfe{1} & -- \\
\addlinespace[2pt]
\rowcolor{purple0}[0pt][\tabcolsep]
\multicolumn{5}{@{}l}{\textit{One-step, from scratch}} \\
TiM & \texttt{GoodEnough/TiM-T2I} & 1024 & \nfe{1} & -- \\
Priming & \texttt{jaykim1102/priming}, post-OT 20k & 512 & \nfe{1} & -- \\
\bottomrule
\end{tabular*}
\caption{\textbf{Sampling settings of the baselines in our evaluation.} Checkpoints are Hugging Face repositories. NFE counts each CFG step twice. As in \cref{tab:main}, Guidance is classifier-free guidance (CFG), guidance distilled into the model (CFG$^\ast$), or none (--), followed by the scale used at sampling when the model takes one.}
\label{tab:baseline_settings}
\end{table}

\subsection{Per-Category Results}
\label{sec:full_results}

\Cref{tab:percat} breaks the DPG-Bench and HPSv3 scores of \cref{tab:main} down by category, from the same runs. Among the one-step models trained from scratch, \method{}-L has the highest HPSv3 in every style, and Priming the highest DPG-Bench score in every category except Global. On DPG-Bench, \textit{Other} is the lowest category for all three. Its 250 questions ask about counts and rendered text, and there \method{}-L scores 71.6 against 88.0 for Qwen-Image and 90.4 for Z-Image. On HPSv3, the gap of \method{}-L to FLUX.1-dev, the top-scoring model, is largest on painting and animation (3.85 and 3.83) and smallest on photo (2.51).

\begin{table}[!ht]
\centering
\footnotesize
\setlength{\tabcolsep}{4.5pt}
\newcommand{\z}{\phantom{0}}%
\begin{tabular*}{\linewidth}{@{\extracolsep{\fill}}l cccccc@{\hspace{14pt}}ccccc@{}}
\toprule
 & \multicolumn{6}{c}{\hup{DPG-Bench}} & \multicolumn{5}{c}{\hup{HPSv3}} \\
\cmidrule(lr){2-7}\cmidrule(l){8-12}
Model & Overall & Global & Entity & Attribute & Relation & Other & Overall & Animation & Concept art & Painting & Photo \\
\midrule
\rowcolor{gray1}[0pt][\tabcolsep]
\multicolumn{12}{@{}l}{\textit{Multi-step}} \\
SDXL & 73.9 & 85.1 & 81.0 & 80.4 & 86.7 & 58.8 & 10.11 & 10.04 & 11.05 & 11.22 & \z8.12 \\
PixArt-$\Sigma$ & 81.4 & 84.8 & 87.5 & 86.0 & 91.2 & 70.4 & 12.01 & 11.81 & 12.96 & 12.79 & 10.49 \\
SD3-Medium & 85.2 & 85.7 & 90.9 & 87.9 & 94.0 & 85.6 & 11.21 & 10.64 & 12.10 & 12.44 & \z9.67 \\
SANA-1.6B & 84.4 & 86.0 & 90.5 & 87.7 & 93.0 & 76.0 & 11.97 & 11.83 & 12.73 & 12.64 & 10.69 \\
FLUX.1-dev & 83.8 & 82.4 & 90.1 & 88.2 & 93.1 & 84.4 & 13.46 & 13.04 & 14.02 & 14.33 & 12.46 \\
Qwen-Image & 88.5 & 83.6 & 93.5 & 90.8 & 95.4 & 88.0 & 12.31 & 12.34 & 12.75 & 12.48 & 11.67 \\
Z-Image & 86.8 & 84.8 & 92.0 & 89.3 & 94.6 & 90.4 & 11.31 & 11.43 & 11.98 & 11.45 & 10.39 \\
\addlinespace[2pt]
\rowcolor{gray1}[0pt][\tabcolsep]
\multicolumn{12}{@{}l}{\textit{One-step, from pretrained generators}} \\
InstaFlow-0.9B & 59.5 & 78.7 & 69.9 & 71.9 & 82.3 & 48.4 & \z\llap{$-$}2.21 & \z\llap{$-$}3.50 & \z\llap{$-$}1.12 & \z\llap{$-$}0.69 & \z\llap{$-$}3.51 \\
SDXL-DMD2 & 74.2 & 83.0 & 81.1 & 81.0 & 87.8 & 66.0 & \z9.68 & \z9.62 & 10.50 & 10.44 & \z8.17 \\
FLUX.1-schnell & 85.6 & 85.4 & 91.2 & 88.6 & 94.0 & 84.4 & 12.46 & 12.06 & 13.02 & 13.18 & 11.60 \\
SD3.5-Large-Turbo & 70.1 & 75.1 & 78.9 & 77.9 & 87.7 & 73.6 & \z0.61 & \z2.93 & \z1.64 & \z2.54 & \z\llap{$-$}4.69 \\
SANA-Sprint-0.6B & 79.2 & 84.5 & 86.1 & 85.7 & 92.3 & 70.8 & 11.12 & 11.54 & 12.05 & 12.09 & \z8.80 \\
SANA-Sprint-1.6B & 80.2 & 82.7 & 86.9 & 85.9 & 92.4 & 70.8 & 11.84 & 12.28 & 12.55 & 12.29 & 10.24 \\
Qwen-Image-Lightning & 87.8 & 84.8 & 93.2 & 90.4 & 94.9 & 89.2 & 10.87 & 11.23 & 11.29 & 11.66 & \z9.31 \\
TwinFlow-20B & 86.8 & 81.8 & 92.7 & 89.9 & 94.5 & 88.0 & 11.99 & 11.99 & 12.33 & 12.58 & 11.07 \\
\addlinespace[2pt]
\rowcolor{purple0}[0pt][\tabcolsep]
\multicolumn{12}{@{}l}{\textit{One-step, from scratch}} \\
TiM & 72.9 & 80.9 & 81.9 & 83.4 & 90.1 & 68.4 & \z6.81 & \z6.01 & \z8.31 & \z7.89 & \z5.05 \\
Priming & 82.6 & 79.6 & 89.1 & 86.0 & 93.5 & 78.8 & \z8.56 & \z8.32 & \z8.53 & \z8.63 & \z8.76 \\
\textbf{\method{}-L} (Ours) & 78.8 & 80.9 & 86.7 & 84.0 & 90.9 & 71.6 & 10.02 & \z9.21 & 10.46 & 10.48 & \z9.95 \\
\bottomrule
\end{tabular*}
\caption{
\textbf{DPG-Bench and HPSv3 by category} for the models of \cref{tab:main}. \Cref{tab:main} lists the GenEval categories.
}
\label{tab:percat}
\end{table}

\subsection{Measuring Sharpness and Patch Artifacts}
\label{sec:image_stats}

\begin{figure*}[p]
\centering
\includegraphics[width=\linewidth,height=0.86\textheight,keepaspectratio]{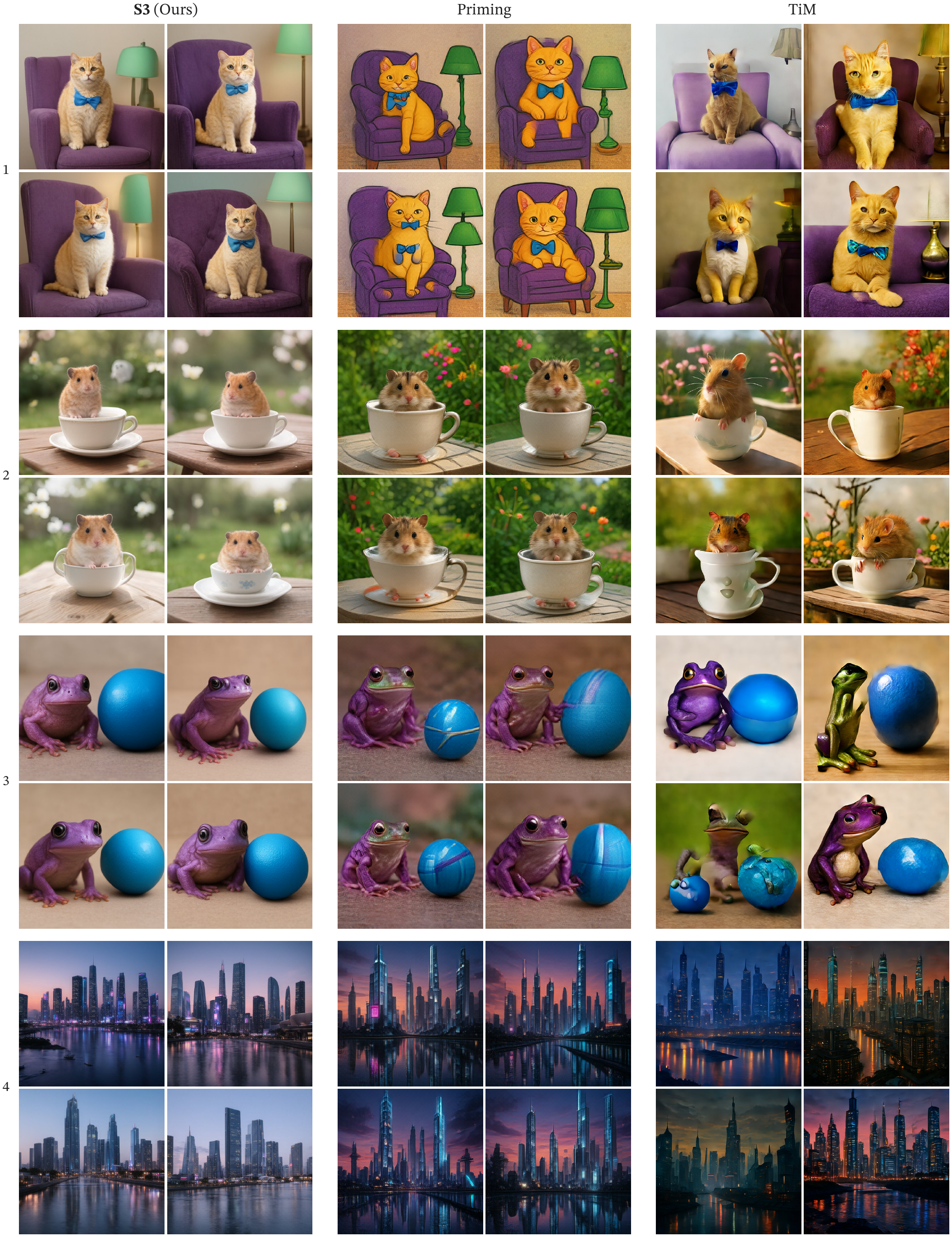}
\caption{\textbf{Uncurated one-step samples of the models trained from scratch}, \method{}-L, Priming~\cite{park2026priming} and TiM~\cite{wang2025tim}. Each block shows seeds 0 to 3. The numbers refer to the prompts in \cref{tab:prompts}.}
\label{fig:app_more_samples_a}
\end{figure*}

\begin{figure*}[p]
\centering
\includegraphics[width=\linewidth,height=0.86\textheight,keepaspectratio]{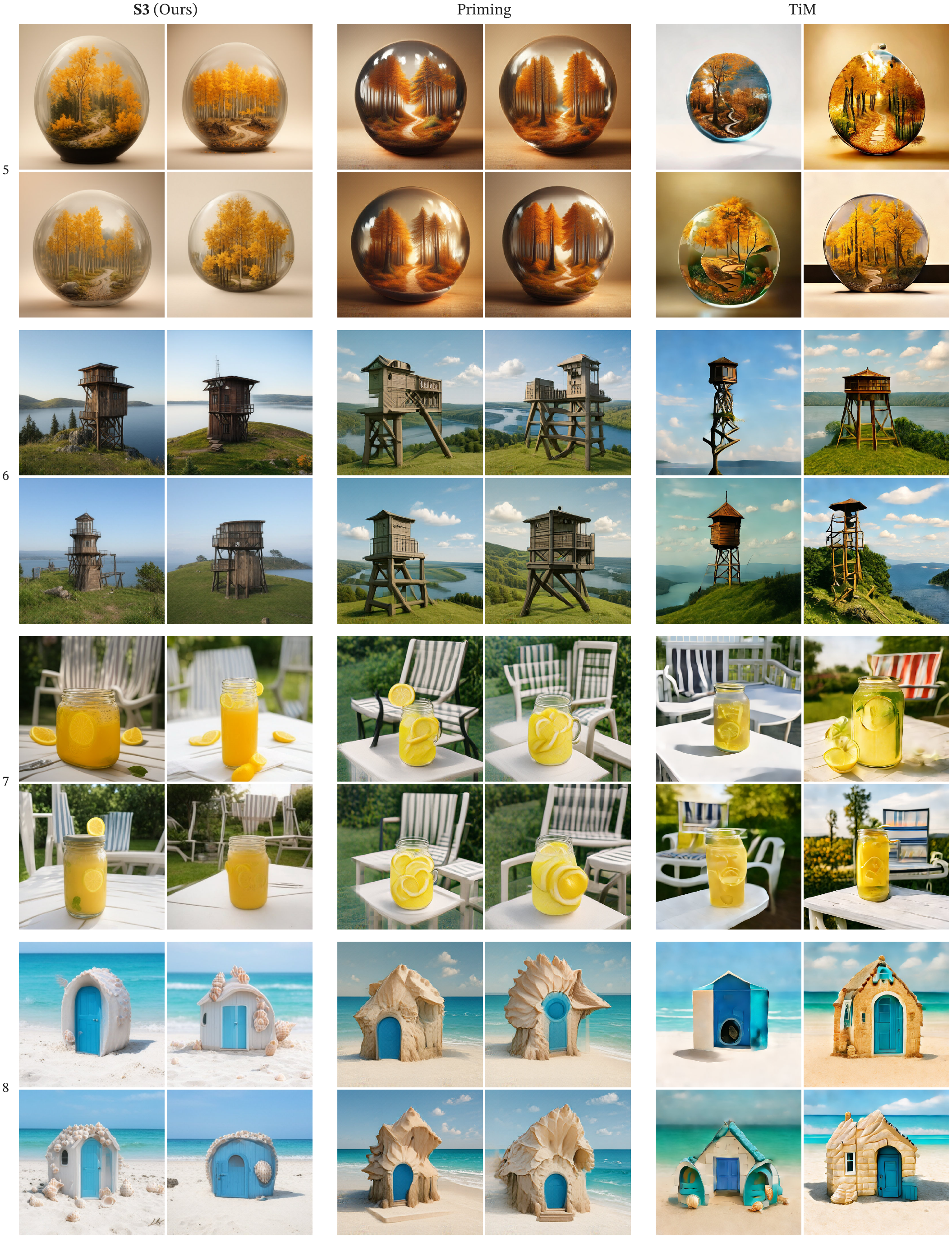}
\caption{\textbf{More uncurated one-step samples of the models trained from scratch}, continued from \cref{fig:app_more_samples_a}.}
\label{fig:app_more_samples_b}
\end{figure*}

\begin{figure*}[p]
\centering
\includegraphics[width=\linewidth,height=0.86\textheight,keepaspectratio]{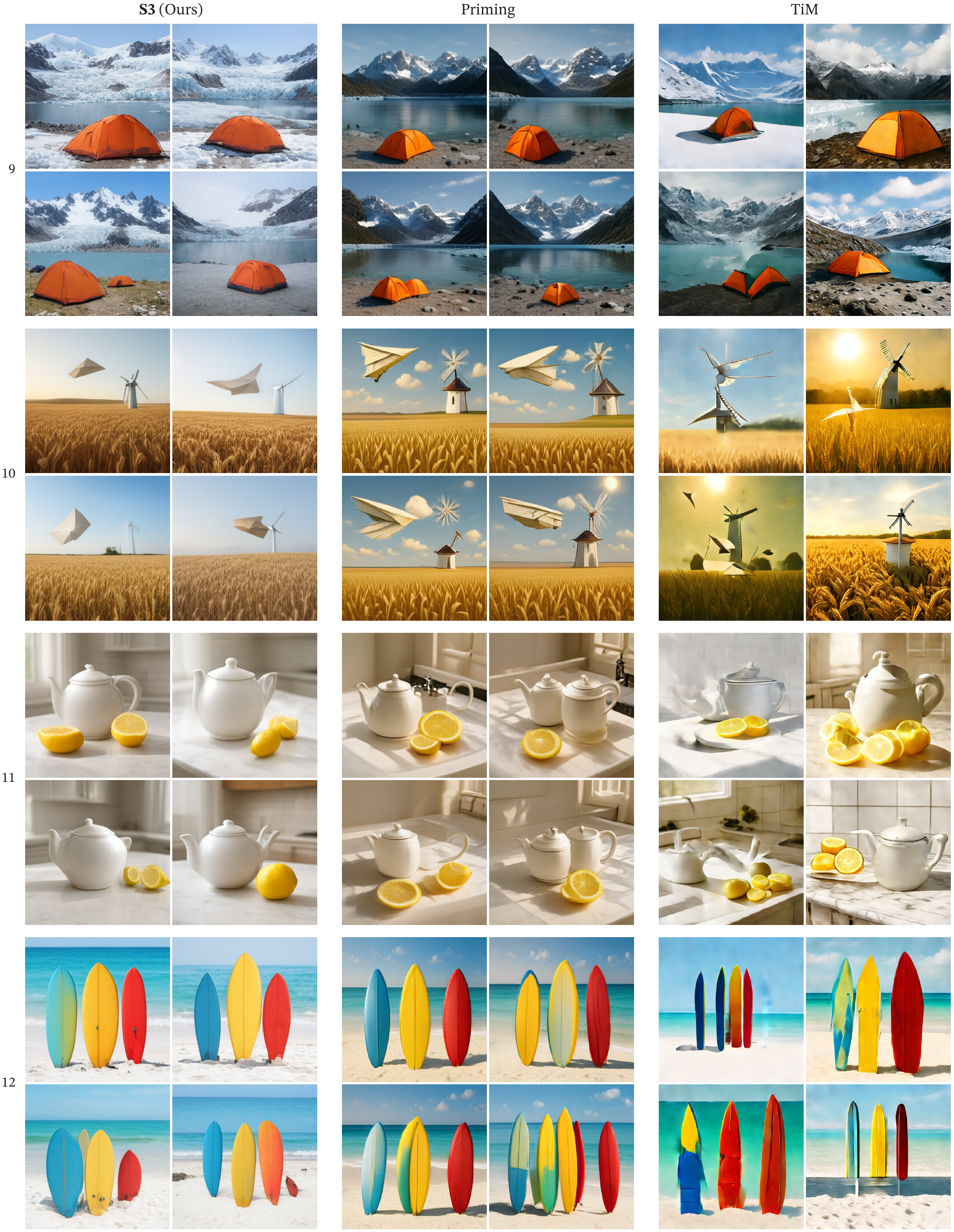}
\caption{\textbf{More uncurated one-step samples of the models trained from scratch}, continued from \cref{fig:app_more_samples_a}.}
\label{fig:app_more_samples_c}
\end{figure*}

\begin{figure*}[p]
\centering
\includegraphics[width=\linewidth,height=0.86\textheight,keepaspectratio]{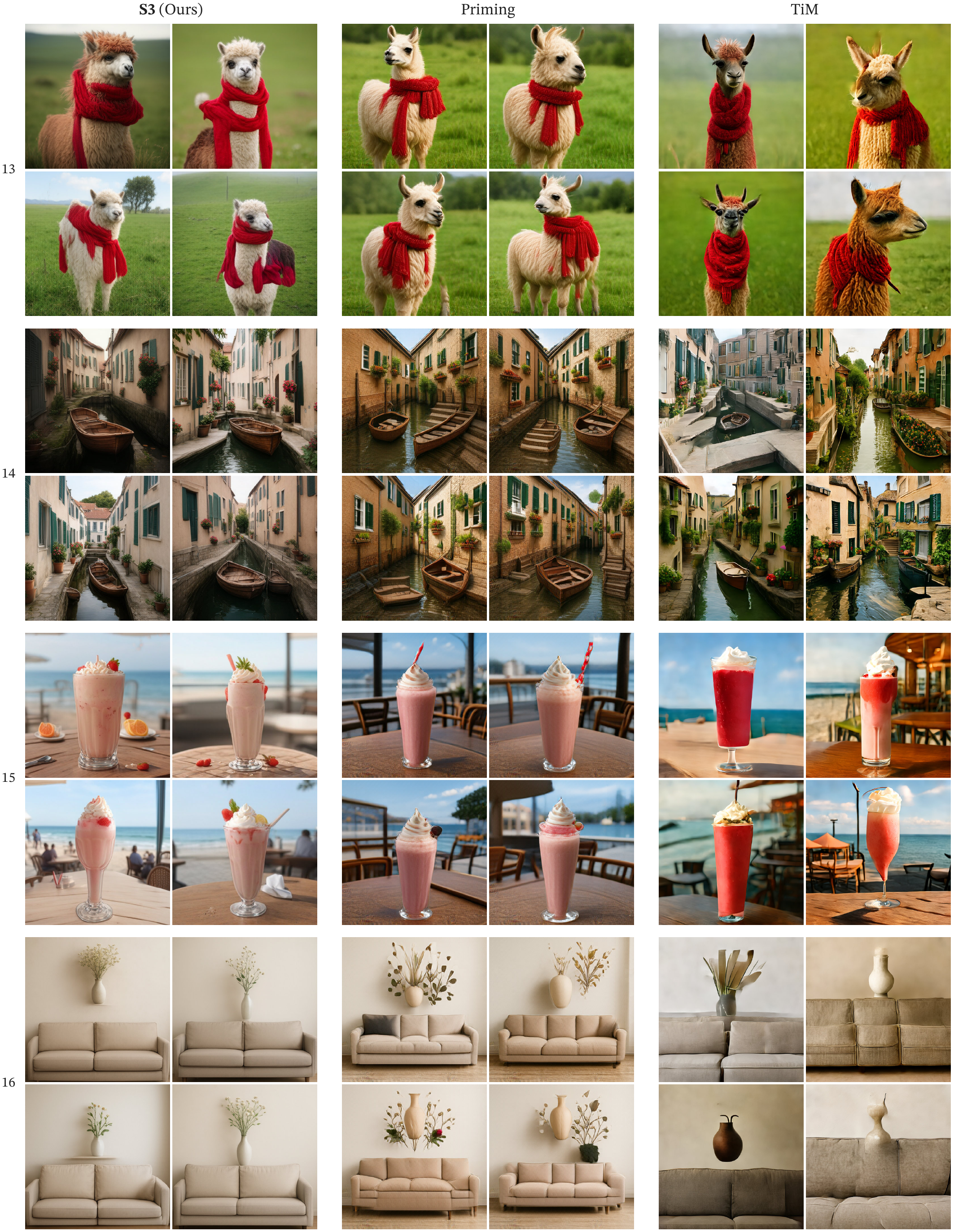}
\caption{\textbf{More uncurated one-step samples of the models trained from scratch}, continued from \cref{fig:app_more_samples_a}.}
\label{fig:app_more_samples_d}
\end{figure*}

\begin{figure*}[p]
\centering
\includegraphics[width=\linewidth,height=0.86\textheight,keepaspectratio]{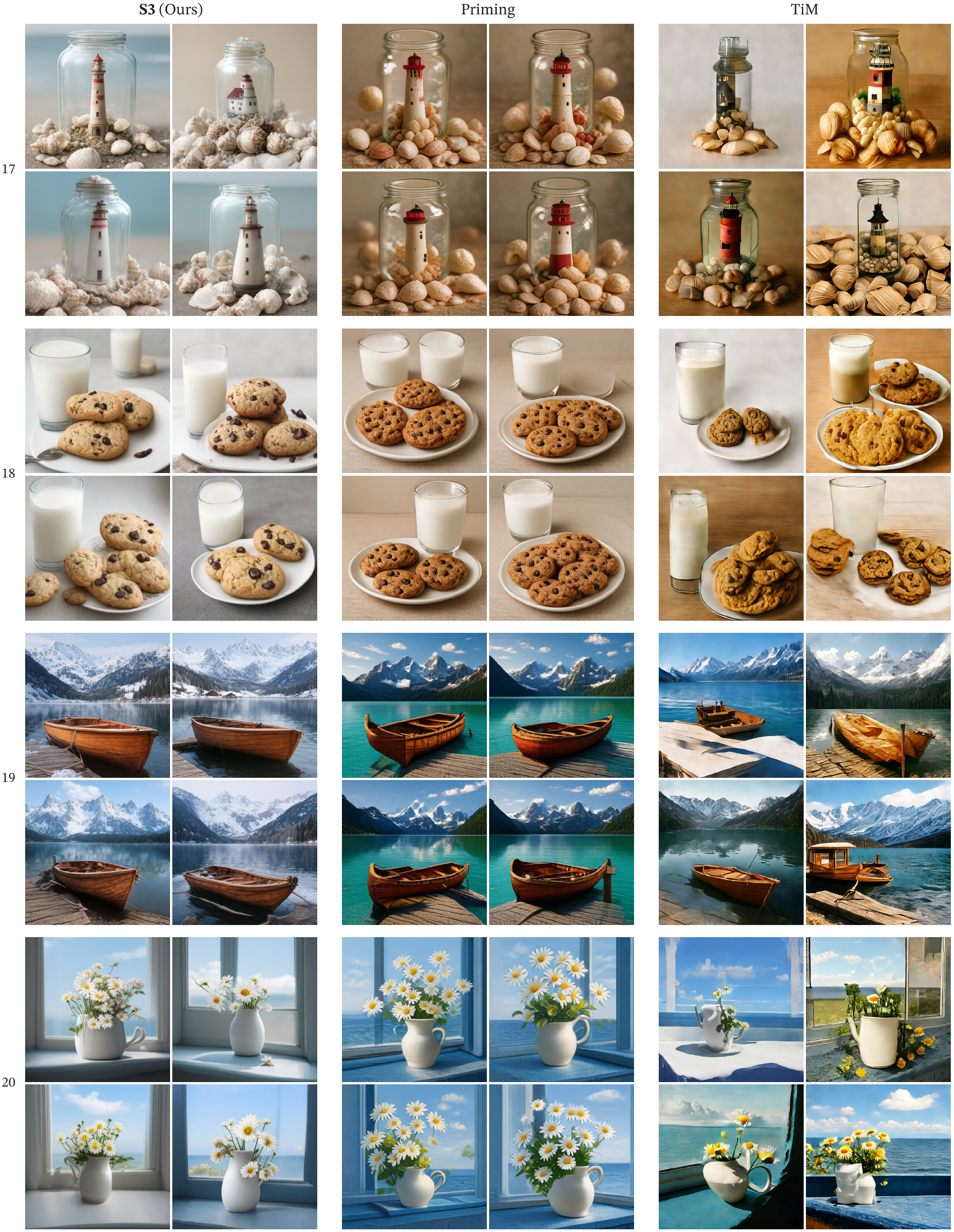}
\caption{\textbf{More uncurated one-step samples of the models trained from scratch}, continued from \cref{fig:app_more_samples_a}.}
\label{fig:app_more_samples_e}
\end{figure*}

\begin{figure*}[p]
\centering
\includegraphics[width=\linewidth,height=0.86\textheight,keepaspectratio]{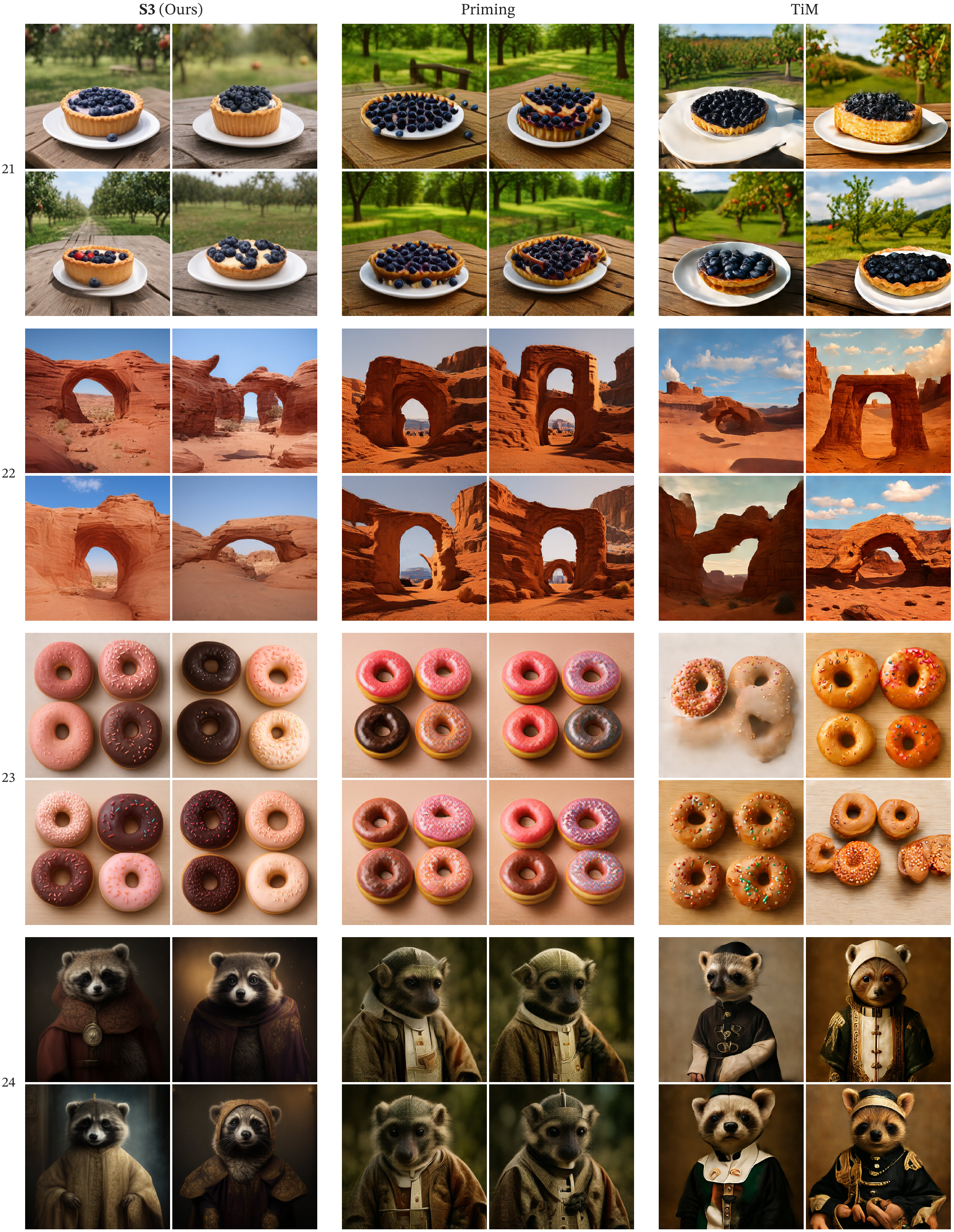}
\caption{\textbf{More uncurated one-step samples of the models trained from scratch}, continued from \cref{fig:app_more_samples_a}.}
\label{fig:app_more_samples_f}
\end{figure*}

\Crefrange{fig:app_more_samples_a}{fig:app_more_samples_f} show one-step samples of \method{}-L, Priming and TiM for 24 prompts, with seeds 0 to 3 generated in one call per prompt, each model at its native resolution and with its own sampling settings. To save space, we store these images as JPEG at quality 85, with TiM's downsampled to $512{\times}512$, and the project page shows them losslessly at \url{https://sphere-encoder.github.io/t2i\#results}.
To quantify what these samples show, we compare the one-step samples of \method{}-L, Priming and TiM with real photos on two image statistics, sharpness and patch artifacts.
For each of 1{,}000 real photos from the Pexels subset of i1~\cite{zeng2026i1}, every model generates one sample from its caption with the settings of \cref{tab:main}.

\paragraph{Sharpness.} We measure sharpness as the variance of the Laplacian of the luminance~\cite{pechpacheco2000diatom} at $512{\times}512$. TiM has a Laplacian variance of ${1{,}468 \pm 54}$, 2.4 times the ${612 \pm 18}$ of the real photos, and \method{}-L and Priming have ${341 \pm 10}$ and ${331 \pm 9}$. Each interval is the standard error of the mean over the 1{,}000 images. Relative to the real photos, TiM also has twice the share of spectral power above a quarter cycle per pixel (3.7\% against 1.8\%) and clips more often, with 1.79\% of its pixels at most 5 and 1.15\% at least 250 in every channel (against 0.65\% and 0.51\%).

\paragraph{Patch artifacts.} Let $Y$ be the luminance of an image and ${d_h(m,n) = Y(m,n{+}1) - Y(m,n)}$ its horizontal difference. For a cell size $c$, Wang et al.~\cite{wang2002noreference} define the blockiness $B_h$ as the mean of $|d_h|$ over the pixel pairs that straddle a cell boundary and the activity $A_h$ as its mean over all other pairs, with ${c = 8}$ for JPEG blocks. We report the ratio ${B_h / A_h}$, averaged with its vertical counterpart ${B_v / A_v}$. The ratio is 1 when cell boundaries do not differ from the rest of the image and grows as a grid becomes visible. We set $c$ to 16 pixels at $512{\times}512$, the patch size of both \method{}-L and Priming, and scale it with the resolution, so TiM's $1024{\times}1024$ samples use 32 pixels, the grid of its autoencoder. We measure every image at its native resolution, and the real photos on a crop shifted by 3 pixels, which moves any 8-pixel blocks from earlier JPEG compression off the grid. The ratio is 1.36 for Priming, 1.13 for \method{}-L, and 1.00 for TiM, against 1.04 for the real photos, with a standard error of the mean of at most 0.004 over the 1{,}000 images. Differences across cell boundaries are thus 36\% larger than elsewhere for Priming and 13\% larger for \method{}-L, whose grid is weaker, against 4\% for the real photos and under 1\% for TiM.

\subsection{Failure Modes}
\label{sec:failures}

\begin{figure*}[t]
\centering
\includegraphics[width=\linewidth]{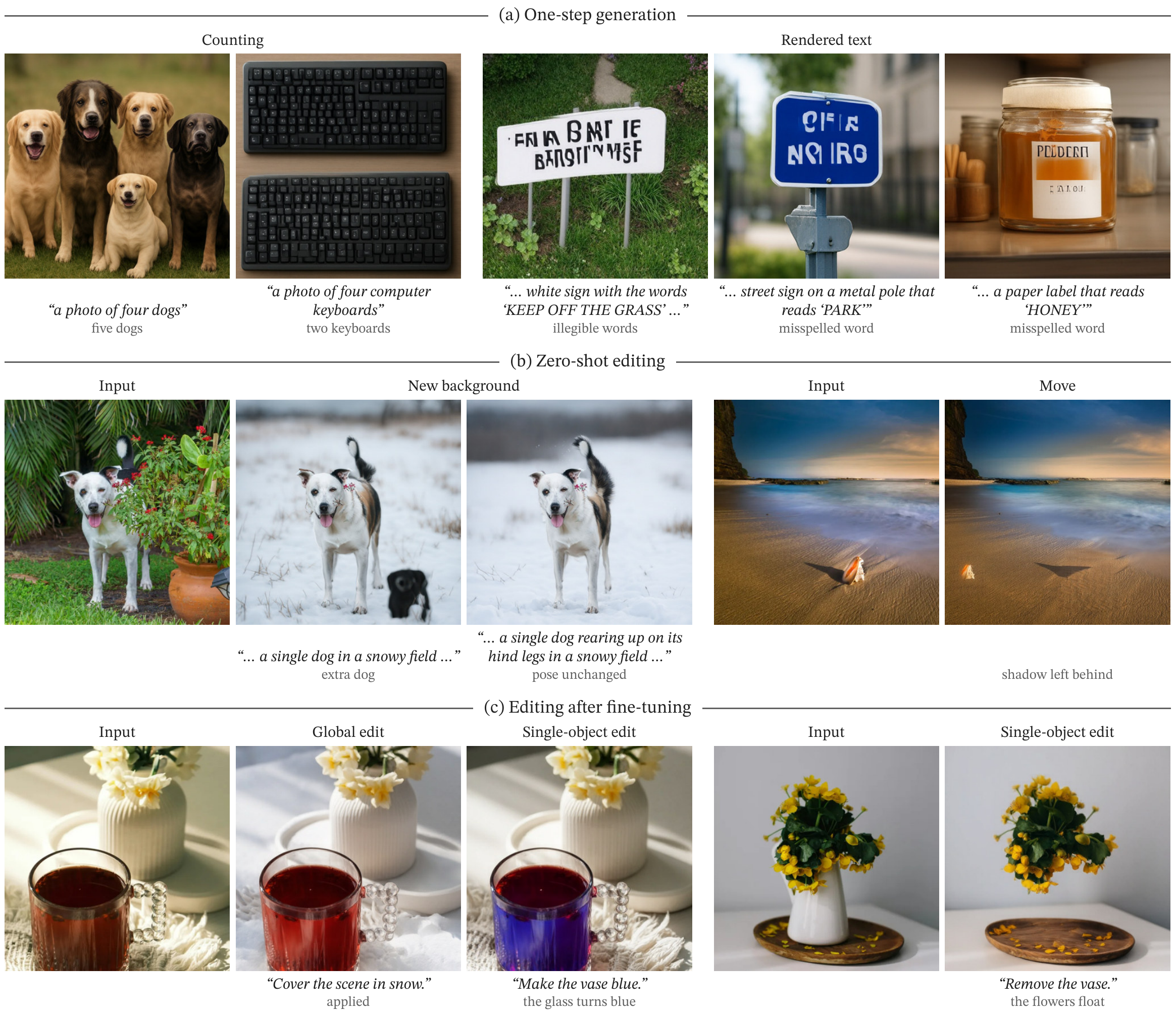}
\caption{\textbf{Failure cases of \method{}-L.} (a)~One-step samples. (b)~Zero-shot edits, where the two new backgrounds share the noise and differ only in the caption. (c)~Edits of the fine-tuned model. Quotes are excerpts of the prompts, captions and instructions in \cref{tab:prompts}, and gray text describes each result.}
\label{fig:app_failures}
\end{figure*}

\Cref{fig:app_failures} shows failure cases of \method{}-L. In one-step generation, counting and rendered text are its weakest areas. Counting is its lowest GenEval category, at 0.65 against 0.90 for Qwen-Image (\cref{tab:main}), and its rendered text is often illegible. On DPG-Bench, its lowest category is \textit{Other}, which covers both, at 71.6 against 85.6 to 90.4 for the three multi-step models with the highest DPG-Bench scores (\cref{tab:percat}). In zero-shot editing, a new background can add a second animal beside the subject, and a caption that asks for another pose leaves the subject's pose unchanged. A moved subject can leave its shadow or reflection behind. After fine-tuning, the model applies global edits, such as covering a scene in snow, more reliably than edits to a single object, such as recoloring it.

\section{Beyond Text-to-Image Generation}
\label{sec:app_editing}

This section expands on \cref{sec:beyond}. \Cref{sec:zsedit_details} describes how we use our $512{\times}512$ text-to-image model, without editing-specific fine-tuning, for zero-shot subject editing, attribute walks and layout control. \Cref{sec:omni_details} describes the fine-tuned model of \cref{sec:omni}, and \cref{sec:walks_details} the interpolation of the text-to-image model and the sliders of the fine-tuned model. Every output takes one evaluation of the generator without guidance.

\subsection{Zero-Shot Editing}
\label{sec:zsedit_details}

\begin{figure*}[t]
\centering
\includegraphics[width=\linewidth]{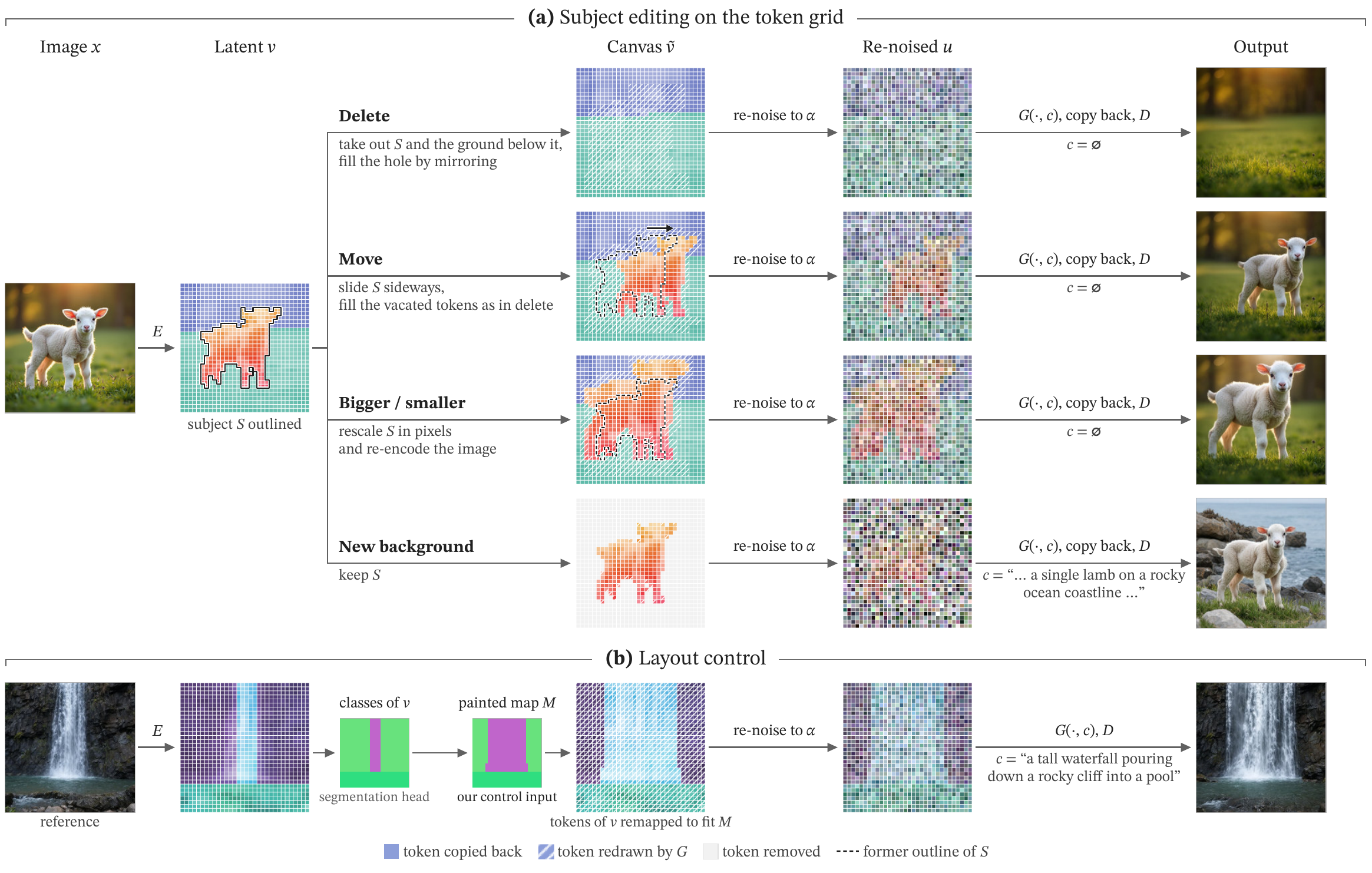}
\caption{\textbf{Token operations.} (a) Each edit builds a canvas from the tokens of the image, re-noises it and generates in one step. Hatched tokens are redrawn, and the others are copied back. (b) Layout control remaps the tokens of a sample to fit a painted class map. Token colors are illustrative.}
\label{fig:zs_ops}
\end{figure*}

\paragraph{Canvas and copy-back.} Let $v = f(E(x))$ denote the latent of an image $x$, with $N$ tokens on a $32{\times}32$ grid. Each operation assembles a token canvas $\tilde v$ and a binary mask $m \in \{0,1\}^N$ marking the tokens to keep. We re-noise the canvas to an angle $\alpha$,
\begin{equation}
u = f\big(f(\tilde v) + \tan(\alpha)\,\epsilon\big)
\eqcomma\qquad
\epsilon \sim \mathcal{N}(0, I)
\eqcomma
\label{eq:zs_noise}
\end{equation}
and the generator maps $u$ and a caption $c$ to a clean latent. We then copy the kept tokens back from the canvas,
\begin{equation}
\hat v = m \odot \tilde v + (1 - m) \odot G(u, c)
\eqcomma
\label{eq:zsedit}
\end{equation}
and decode $\hat v$ with $D$. All tokens receive the same noise angle, since our generator has no noise-level conditioning and mixing clean and noisy tokens produces broken textures. The edit is therefore specified through the canvas content rather than token-specific noise levels. At a high noise angle, the generator redraws the remaining tokens to fit the kept ones, which the copy-back step preserves exactly. Layout control uses no copy-back (${m = 0}$), and \cref{fig:zs_ops} illustrates how subject editing and layout control act on the token grid.

\subsubsection{Token Heads}

\paragraph{Segmentation and depth heads.} We train a segmentation head and a depth head on the frozen encoder tokens $f(E(x))$ of $512{\times}512$ center crops ($32{\times}32$ tokens), using about 1.5M images of our training corpus with a short side of at least 512 pixels. EoMT~\cite{kerssies2025eomt} provides $128{\times}128$ pseudo-labels for the 133 COCO-panoptic classes, and Depth-Anything-V2-B~\cite{yang2024depthanythingv2} for relative inverse depth. Each head is a few $3{\times}3$ convolutions followed by a pixel shuffle to the label grid, with 0.7--2.9M parameters depending on the latent. We train the segmentation head with a cross-entropy loss and the depth head with a scale- and shift-invariant $L_1$ loss plus a gradient-matching term (weight $0.5$). Training runs for 6{,}000 steps at batch size 384 with AdamW (learning rate $3{\times}10^{-4}$, weight decay $10^{-4}$, 500 warm-up steps, cosine decay). We train the heads in the same way on the latents of the baselines of \cref{sec:zs_baselines}, encoded with each generator's own autoencoder at $512{\times}512$. We score segmentation by its mIoU against the ground truth of the first 1{,}000 images of COCO val2017, on which EoMT itself reaches $0.69$, and depth by its ordinal accuracy against Depth-Anything-V2 on the same images.

\begin{table}[t]
\centering
\small
\setlength{\tabcolsep}{4pt}
\begin{tabular*}{\narrowtab}{@{\extracolsep{\fill}}lccc@{}}
\toprule
 & & Seg. & Depth \\
Latent (generator) & Shape & mIoU & ordinal \\
\midrule
DINOv2 (ours) & \; \; $32{\times}32{\times}768$ & \textbf{0.55} & \textbf{0.96} \\
DC-AE (TiM, SANA-Sprint) & \;  $16{\times}16{\times}32$ & 0.05 & 0.76 \\
SD VAE (SD-Turbo) & $64{\times}64{\times}4$ & 0.02 & 0.59 \\
\bottomrule
\end{tabular*}
\caption{\textbf{How readable is a generator's latent?} We train the heads with the same setup on each latent. A small head reads objects and depth from our latent, but almost no objects from the pixel-reconstruction latents.}
\label{tab:readability}
\end{table}

\subsubsection{Subject Editing}
\label{subsec:addn_zs_editing}

\paragraph{Subject.} We select the subject by one of its tokens. The segmentation head gives the object class of this token, and the subject $S$ is the connected component of that class on the token grid that contains it. The name of the class is the subject's noun in the captions. Each operation below sets the canvas $\tilde v$, the kept tokens $m$, the angle $\alpha$ and the caption $c$ of \cref{eq:zs_noise,eq:zsedit}.

\begin{figure*}[t]
\centering
\includegraphics[width=\linewidth]{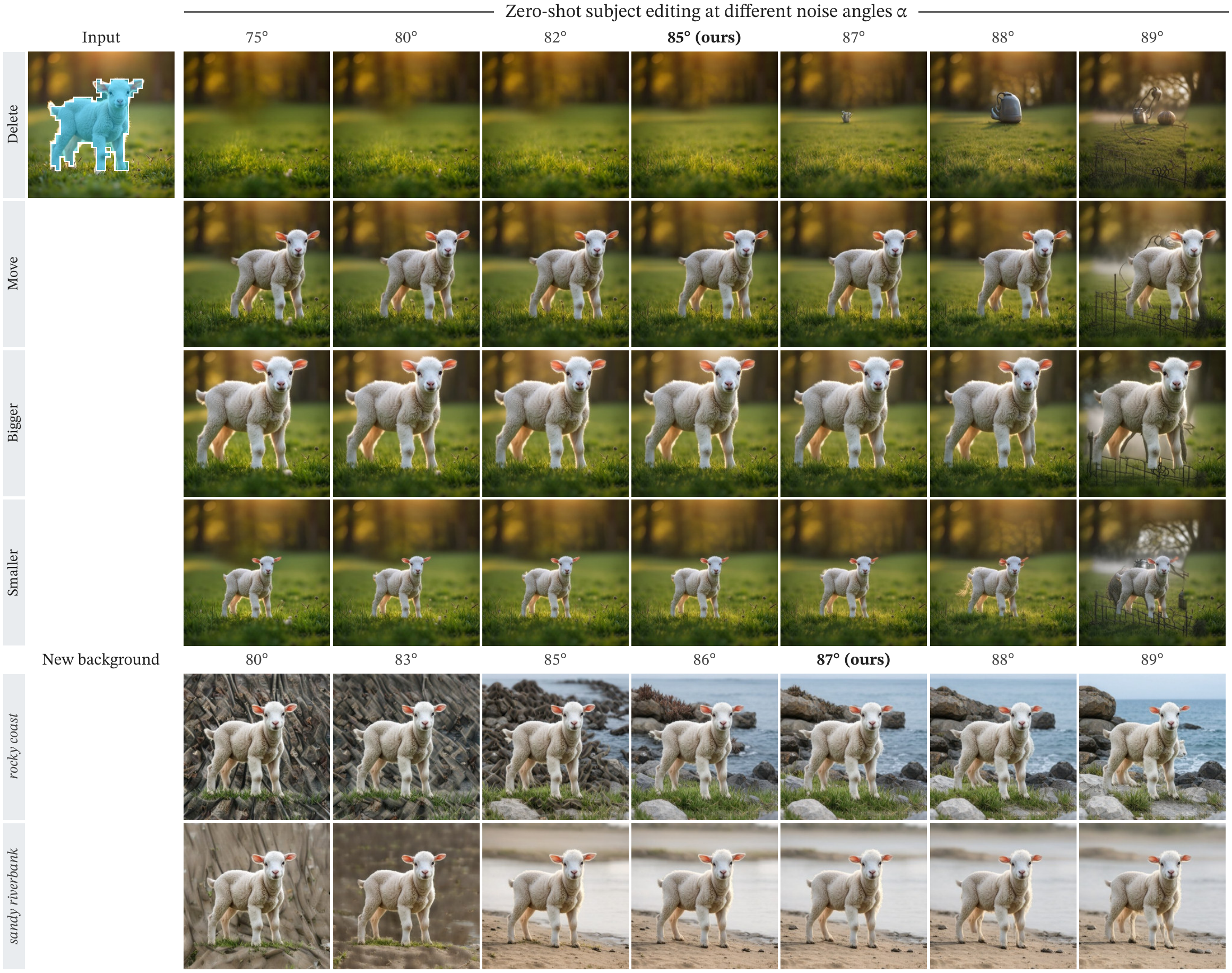}
\caption{\textbf{Zero-shot subject edits at different noise angles $\alpha$} (\cref{eq:zs_noise}) on the lamb of \cref{fig:zeroshot}a, with the angle we use in bold. Delete, move and resize look nearly the same from $75^\circ$ to $85^\circ$, and a new background forms from $85^\circ$.}
\label{fig:app_angle_sweep}
\end{figure*}

\paragraph{Delete, move and resize.} These operations use ${\alpha = 85^\circ}$ and the null caption ${c = \varnothing}$ that the model learns through caption dropout, so they need no description of the image. \emph{Delete} clears a hole ${H \supset S}$ that extends two tokens around the subject and four token rows below it, where its shadow falls, and on water also covers its reflection. We fill each row of the hole by mirroring the background beside it across the nearer edge, and hole tokens without a background token to mirror take an average of the tokens around the hole. The generator then redraws only the hole, with ${m_i = 0}$ for ${i \in H}$ and ${m_i = 1}$ elsewhere. \emph{Move} shifts the subject by $\delta$ columns, ${\tilde v_{i+\delta} = v_i}$ for ${i \in S}$, as far as the frame, the other objects and the surface it rests on allow, and fills the rest of the hole as in delete. Copy-back keeps the moved subject and the background, and the generator redraws the vacated tokens and a band around and below the moved subject, where its new shadow falls. \emph{Bigger} and \emph{smaller} rescale the subject in pixels, by up to $1.35$ and by $0.7$ about its contact with the ground, and re-encode the image. Working in pixels lets thin parts such as legs or tails follow the subject. Copy-back then keeps the core of the rescaled subject, the tokens it covers by more than 60\%, and the rest of the background, so that the generator redraws only the outline, a band of tokens around it and the part of the hole left uncovered. 
\Cref{fig:app_angle_sweep} varies the angle of these edits. From $75^\circ$ to $85^\circ$, the results look nearly the same, and above $85^\circ$ the generator starts to add objects to the redrawn tokens, such as a kettle where the lamb was at $88^\circ$.

\begin{figure*}[p]
\centering
\includegraphics[width=\linewidth]{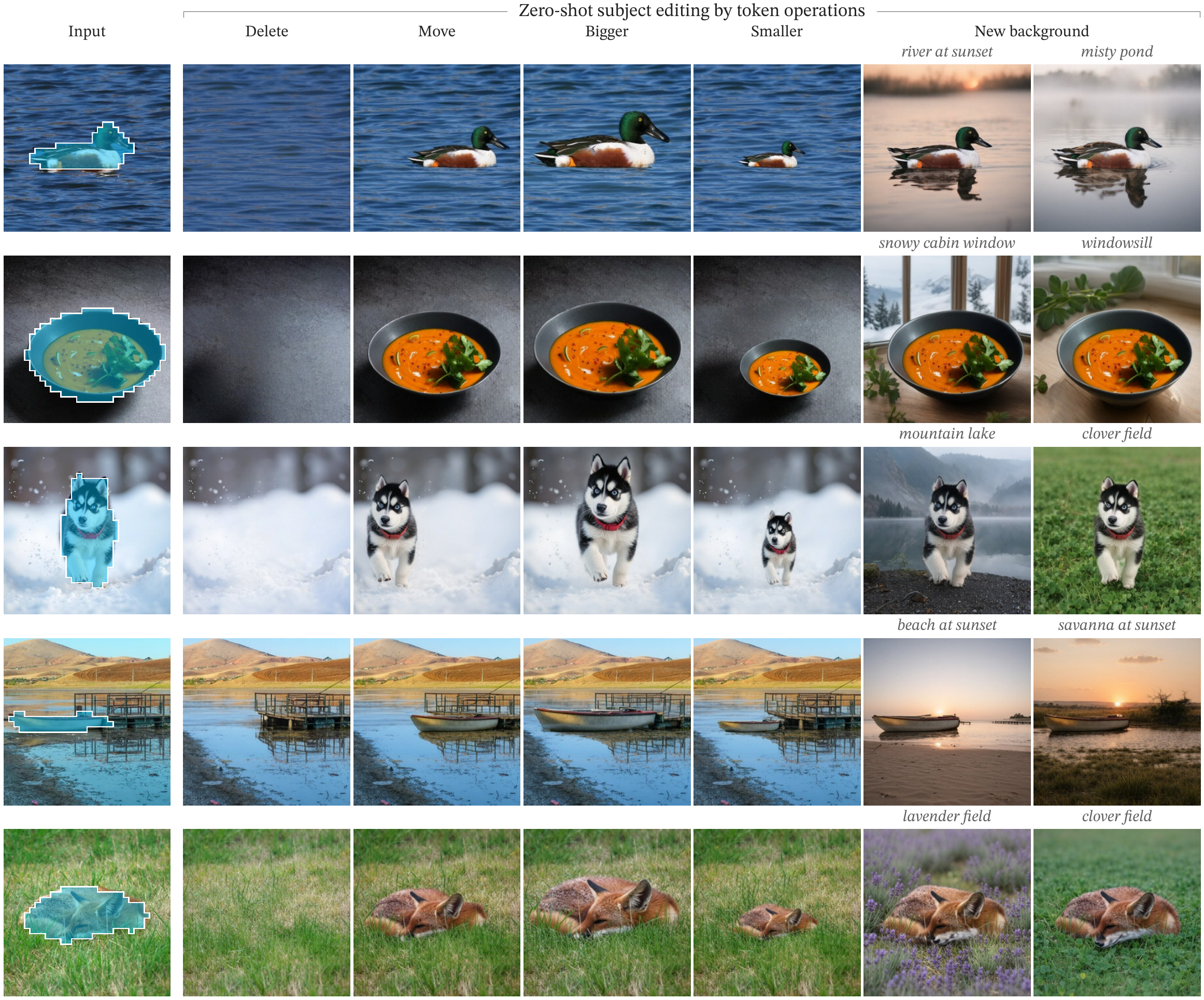}
\caption{\textbf{More zero-shot subject edits} (\cref{subsec:addn_zs_editing}), as in \cref{fig:zeroshot}a. Each row deletes, moves and rescales the subject marked in blue at $85^\circ$ and places it in two new scenes at $87^\circ$. \Cref{tab:prompts} lists the sources of the inputs.}
\label{fig:app_more_zs}
\end{figure*}

\begin{figure*}[p]
\centering
\includegraphics[width=\linewidth]{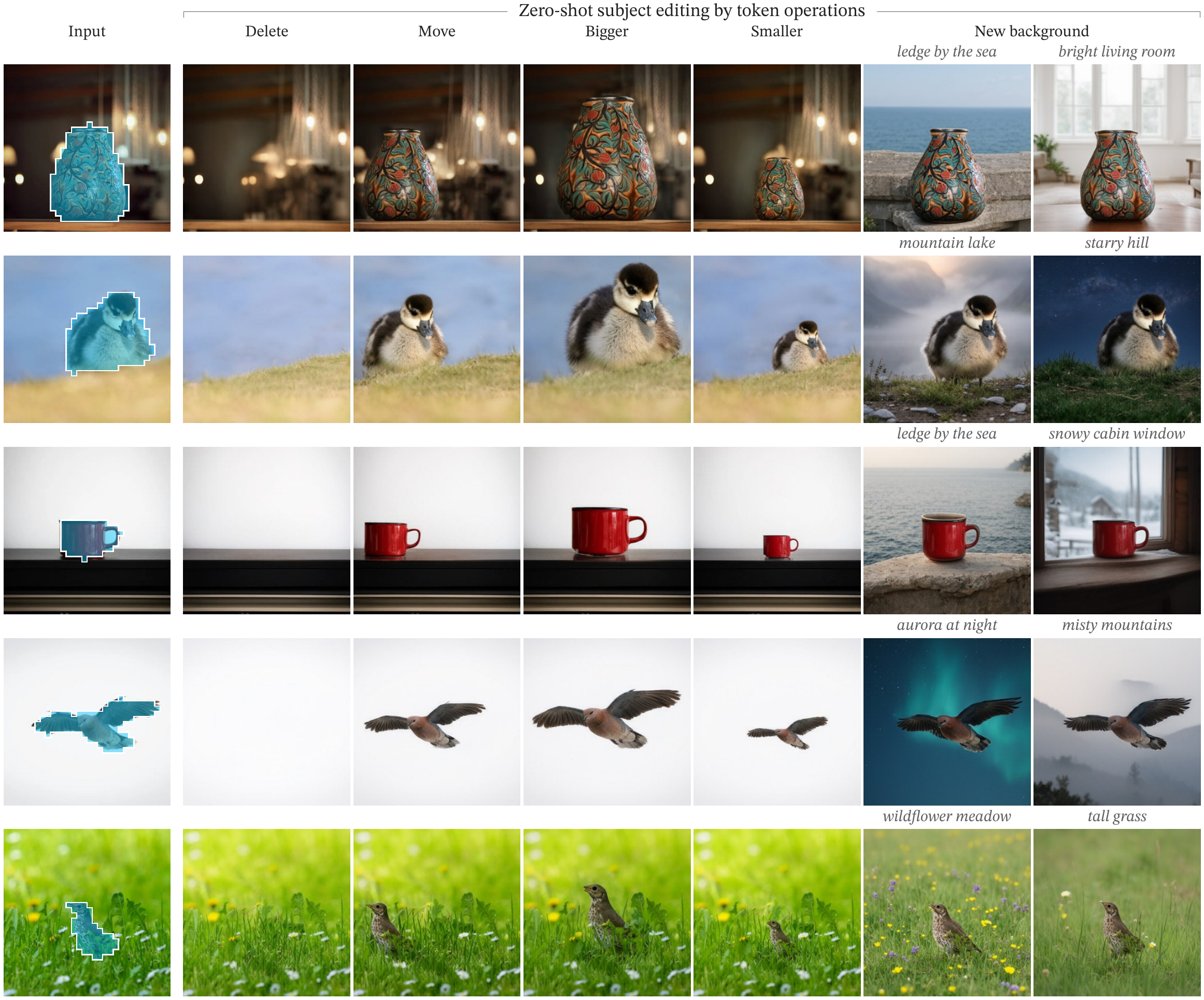}
\caption{\textbf{More zero-shot subject edits}, continued from \cref{fig:app_more_zs}.}
\label{fig:app_more_zs_b}
\end{figure*}

\paragraph{New background.} This operation keeps only the subject and the ground just below it, with ${\tilde v_i = 0}$ for all other tokens, re-noises this canvas to ${\alpha = 87^\circ}$ and copies back the core of the subject, its tokens away from its edge together with those that the head assigns to its class with probability above 0.6. The caption names only the subject and the new scene, after a framing that depends on the share of tokens the subject covers, ``Close-up photo of'' above 25\%, ``Medium shot of'' above 8\% and ``Wide shot of'' otherwise (\cref{tab:prompts}). From $85^\circ$ on, every new background of \cref{fig:app_angle_sweep} shows a full scene. \Cref{fig:app_more_zs,fig:app_more_zs_b} show these edits and new backgrounds on ten more input images. Delete fills the hole with the surrounding water, snow, grass, tabletop or backdrop, the rescaled vase keeps its painted pattern, and on the river and the pond the duck gets a new reflection.

\subsubsection{Attribute Directions}
\label{sec:latent_dirs}

\paragraph{Pairs.} For each attribute, \method{}-L generates pairs of images in one step without guidance. The two images of a pair share the starting noise, and their captions differ only in the phrase of the attribute, while the rest of the caption varies over 100 scenes. We encode both images into $32{\times}32$ tokens of 768 channels, which gives a latent $v^-$ without the attribute and $v^+$ with it.

\paragraph{Field.} We scale each latent to unit RMS over its tokens and fit two affine maps that act on single tokens, ${A^\pm(v_i) = W^\pm v_i + b^\pm}$, with a full $768{\times}768$ matrix and the same weights at every grid position. Their targets are differences of paired tokens. $A^+$ learns to predict the change ${v^+_i - v^-_i}$ from $v^-_i$ at every token position $i$ of every pair $n$, with equal weights, which gives 102,400 samples for 100 pairs,
\begin{equation}
\min_{W^+,\,b^+} \sum_{n,i} \big\lVert A^+(v^-_{n,i}) - (v^+_{n,i} - v^-_{n,i}) \big\rVert^2 + \lambda\,\lVert W^+ \rVert^2
\eqcomma
\label{eq:ridge}
\end{equation}
and $A^-$ learns the opposite change from $v^+_i$. The ridge strength ${\lambda = 0.1\,\mathrm{tr}(S)/768}$ scales with the centered second moment $S$ of the inputs, summed over the samples, and the bias is not penalized. Each map then has the closed form ${W = S_{yx}(S + \lambda I)^{-1}}$ and ${b = \bar y - W \bar x}$, where $S_{yx}$ is the centered cross moment of targets and inputs and $\bar x$ and $\bar y$ are their means. Since the two images of a pair do not line up exactly, both maps also learn a pull of every token toward the mean token. This pull has the same sign in both maps, whereas the attribute flips sign, so half their difference cancels the pull and keeps the attribute,
\begin{equation}
\phi(v)_i = \tfrac{1}{2}\big(A^+(v_i) - A^-(v_i)\big)
\eqdot
\label{eq:field}
\end{equation}
The field depends on the token, so tokens that show different content receive different shifts.

\begin{figure*}[p]
\centering
\includegraphics[width=\linewidth]{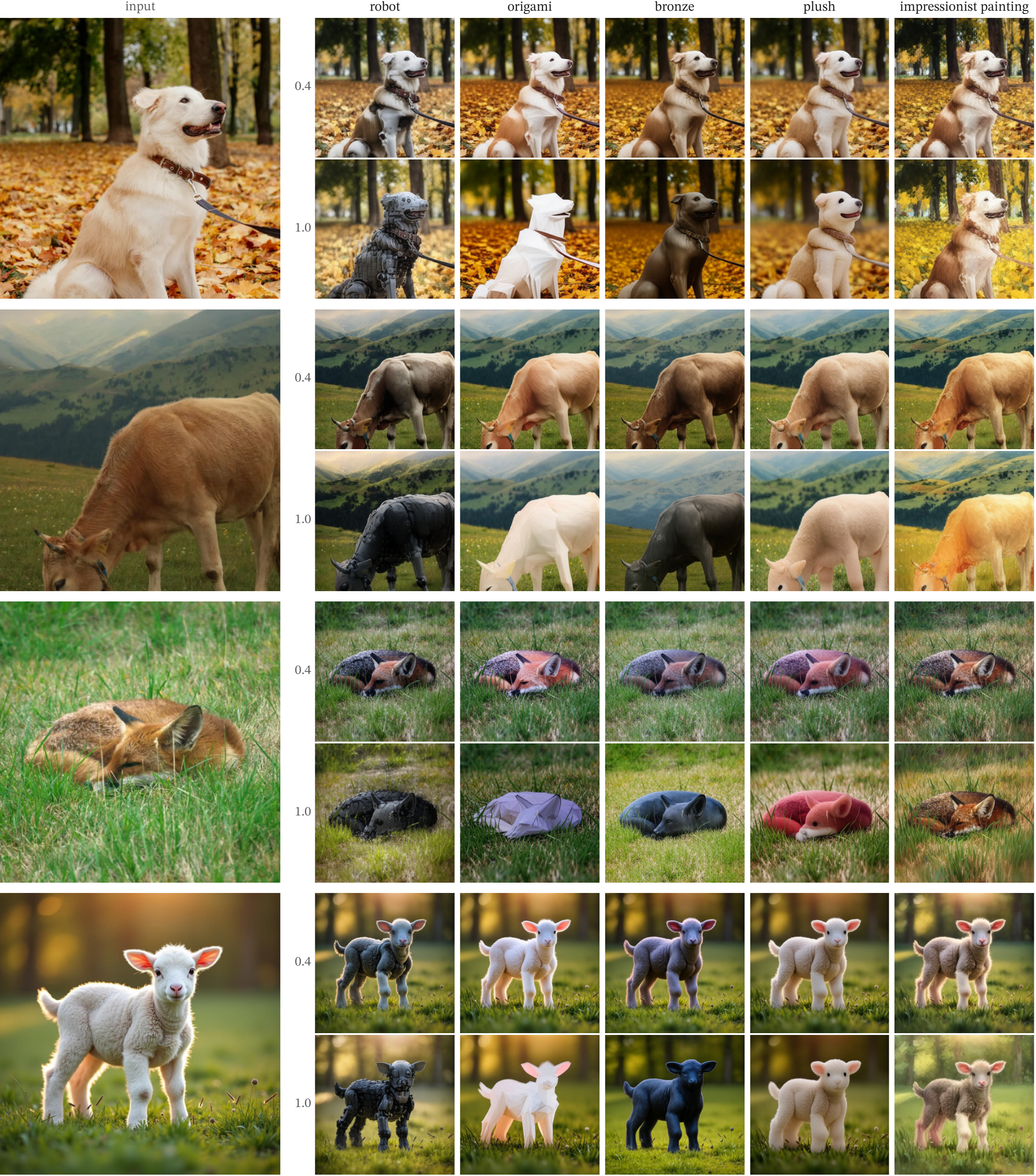}
\caption{\textbf{Attribute walks on four more images} (\cref{sec:latent_dirs}), as in the bottom row of \cref{fig:interp}a. Each of the five columns moves the latent of the input along one attribute direction, with strength 0.4 in the upper and 1.0 in the lower image of each row. Robot, origami, bronze and plush change the animal and keep the layout of the scene, whereas impressionist painting also repaints the leaves and the grass. Every output takes one forward pass without guidance, and \cref{tab:prompts} lists the sources of the inputs.}
\label{fig:app_attr_walks}
\end{figure*}

\paragraph{Attribute walks.} For an image with latent $v$, we scale $\phi(v)$ to unit RMS over its tokens, form ${\tilde v = f(v + s\,\phi(v))}$, apply $G$ once with the null caption and no noise, and decode with the null caption. Nothing is copied back from the image. \Cref{fig:interp}a shows the room at the strengths 0.2, 0.4, 0.6, 0.8, 1.0 and 1.2, and \cref{fig:app_attr_walks} applies five attributes to four more images at strengths 0.4 and 1.0.

\begin{figure*}[t]
\centering
\includegraphics[width=\linewidth]{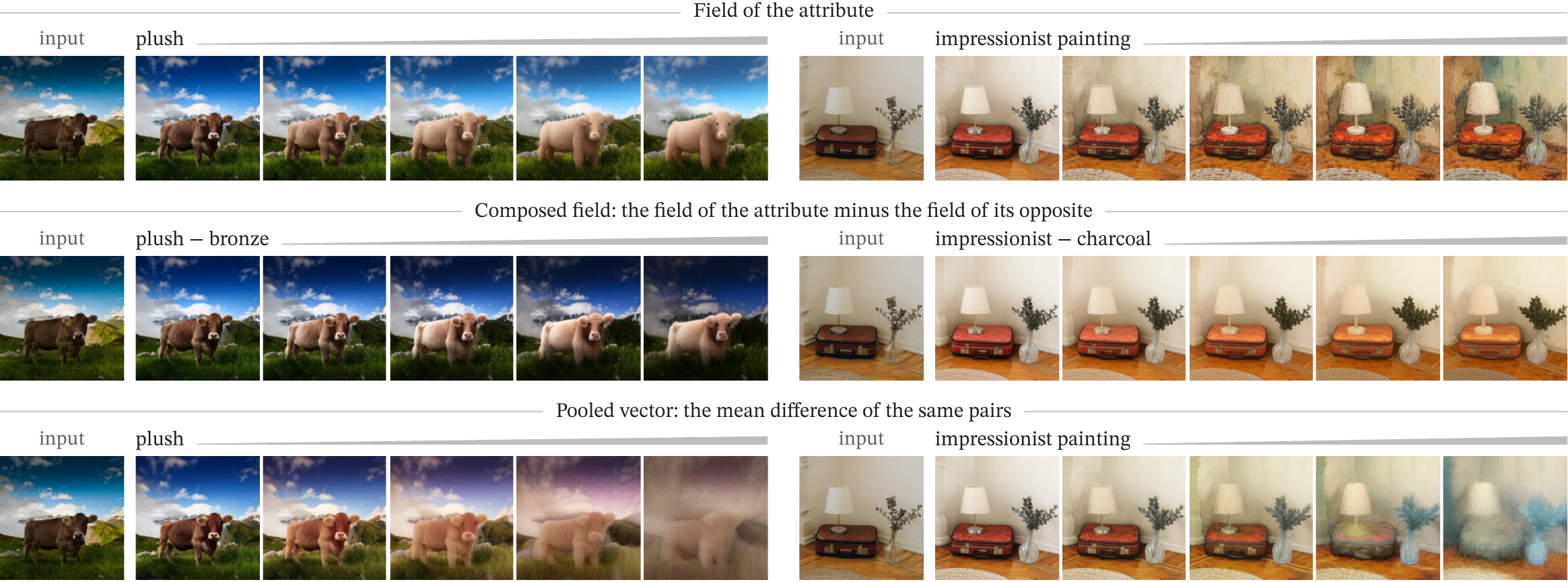}
\caption{\textbf{Three forms of an attribute direction} on a cow and on the room of \cref{fig:interp}a, with strengths from 0.3 to 1.5. The field of \cref{eq:field} turns the cow's coat into plush fabric and paints the room. The composed field, the field of plush minus that of bronze and the field of impressionist minus that of charcoal, darkens the sky and barely paints the room. The pooled vector, the mean difference of the same pairs, tints each whole image and blurs it at strength 1.5.}
\label{fig:app_walk_forms}
\end{figure*}

\paragraph{Other forms of a direction.} The simplest direction is the mean difference of the paired latents~\cite{radford2016dcgan,kingma2018glow}. It solves \cref{eq:ridge} with ${W^+ = 0}$ and adds the same vector to every token. A composed direction subtracts the field of the opposite attribute from the field of the attribute, such as bronze from plush, at their natural size. We rescale both forms to unit RMS over the image and apply them like the field. \Cref{fig:app_walk_forms} compares the three forms on a cow and on the room of \cref{fig:interp}a. The field changes the coat and the brushwork and keeps the layout of both scenes. The composed field darkens the sky above the cow and barely paints the room, and the mean difference tints each whole image and blurs it at strength 1.5.

\paragraph{Number of scenes.} We refit plush, bronze, impressionist and charcoal on fewer scenes, with three random draws for each size below 100, and average over the four attributes (\cref{tab:setsize}). The cosine between a field and the field of 100 scenes falls to $0.76$ at 50 scenes and to $0.38$ at 10. On held-out pairs, the error of the predicted token change, relative to predicting no change, rises from $0.80$ at 100 scenes to $0.87$ at 10 and $0.96$ at a single scene.

\begin{table}[t]
\centering
\small
\begin{tabular*}{\narrowtab}{@{\extracolsep{\fill}}lcc@{}}
\toprule
Scenes & Cosine to 100 scenes & Held-out error \\
\midrule
100 & 1.00 & 0.80 \\
50 & 0.76 & 0.82 \\
20 & 0.53 & 0.85 \\
10 & 0.38 & 0.87 \\
5 & 0.27 & 0.89 \\
2 & 0.17 & 0.92 \\
1 & 0.11 & 0.96 \\
\bottomrule
\end{tabular*}
\caption{\textbf{Fields from fewer scenes}, averaged over plush, bronze, impressionist and charcoal and over three draws per size. The held-out error of the predicted token change is relative to predicting no change, so $1$ means no edit.}
\label{tab:setsize}
\end{table}

\subsubsection{Layout Control}
\label{sec:zslayout_details}

\begin{figure*}[p]
\centering
\includegraphics[width=\linewidth]{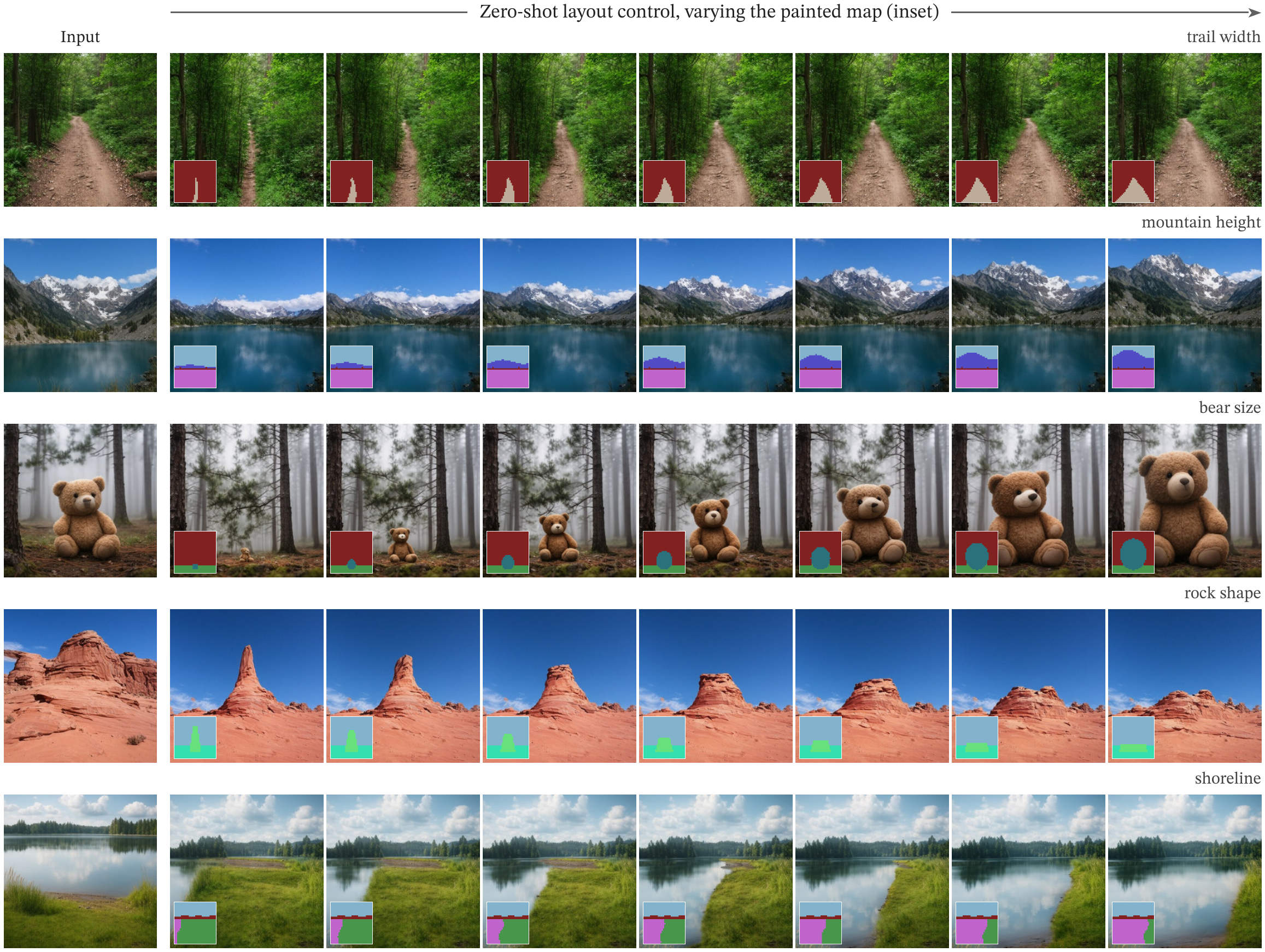}
\caption{\textbf{More layout-control sweeps} (\cref{sec:zslayout_details}), as in \cref{fig:zeroshot}b. Each row varies one property of the painted class map (inset) over seven steps, with one caption. The first column is our sample for the caption alone, which provides the tokens. A painted object grows in place without a second copy (teddy bear), and its outline selects its form (rock).}
\label{fig:zslayout_all}
\end{figure*}

\begin{figure*}[p]
\centering
\includegraphics[width=\linewidth]{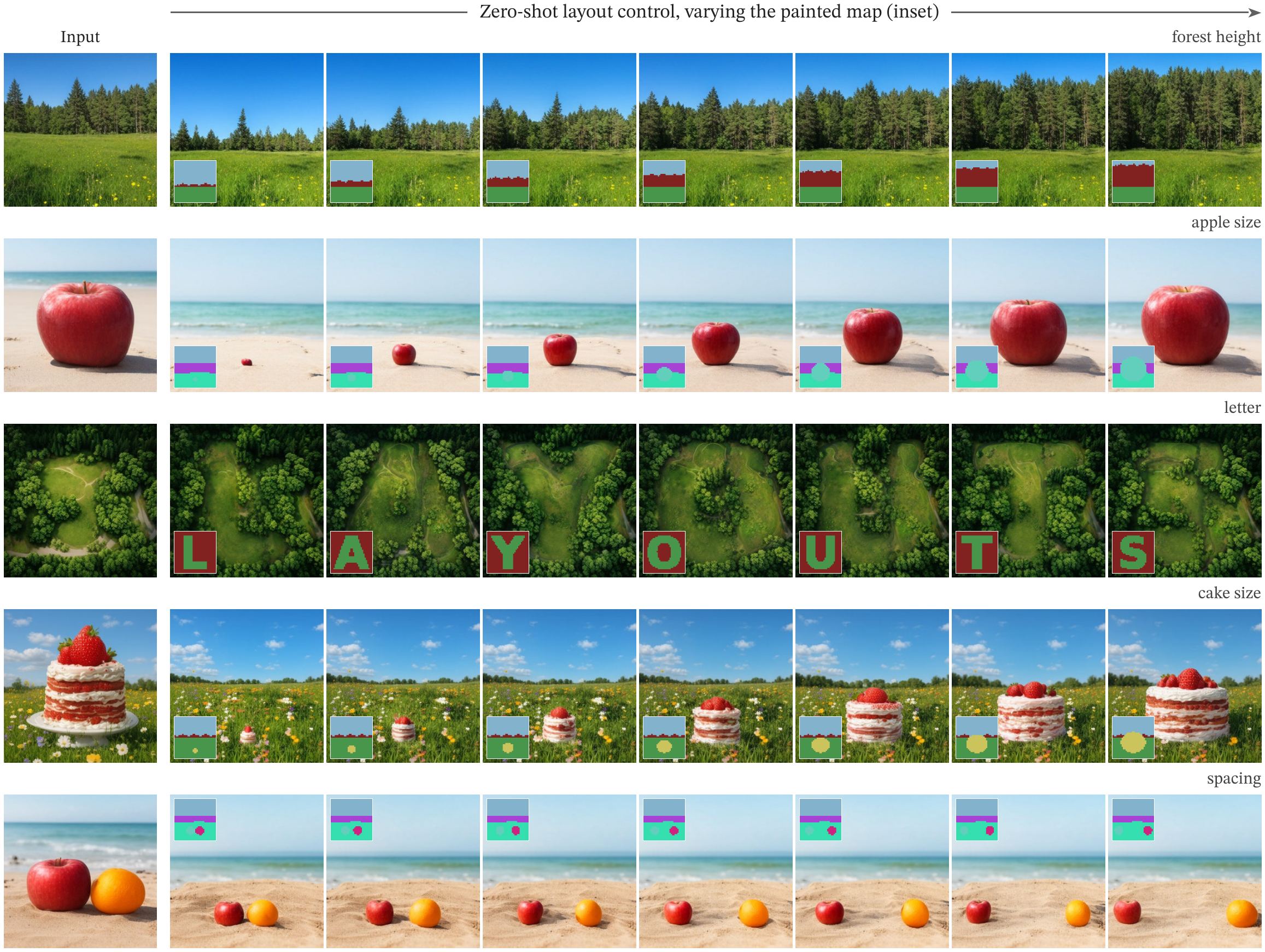}
\caption{\textbf{More layout-control sweeps}, continued from \cref{fig:zslayout_all}.}
\label{fig:zslayout_all_b}
\end{figure*}

\paragraph{Painted maps.} Each sweep changes one property of a painted class map in seven steps (\cref{fig:zslayout_all,fig:zslayout_all_b}, and six of them in \cref{fig:zeroshot}b), such as the width of a waterfall or of a trail, the height of a mountain ridge or of a forest, the size of a teddy bear, an apple or a cake, the shape of a rock, the position of a shoreline, the distance between two objects, or the letter that a lake or a clearing forms. Painted objects such as the teddy bear, the apple and the cake grow in place without a second copy, and the rest of each scene keeps its look. The maps use the classes of the segmentation head. The cliff of the waterfall map reaches the top edge, since our samples for this caption contain no sky or trees. The reference and all maps of a row share one noise.

\begin{figure*}[t]
\centering
\includegraphics[width=\linewidth]{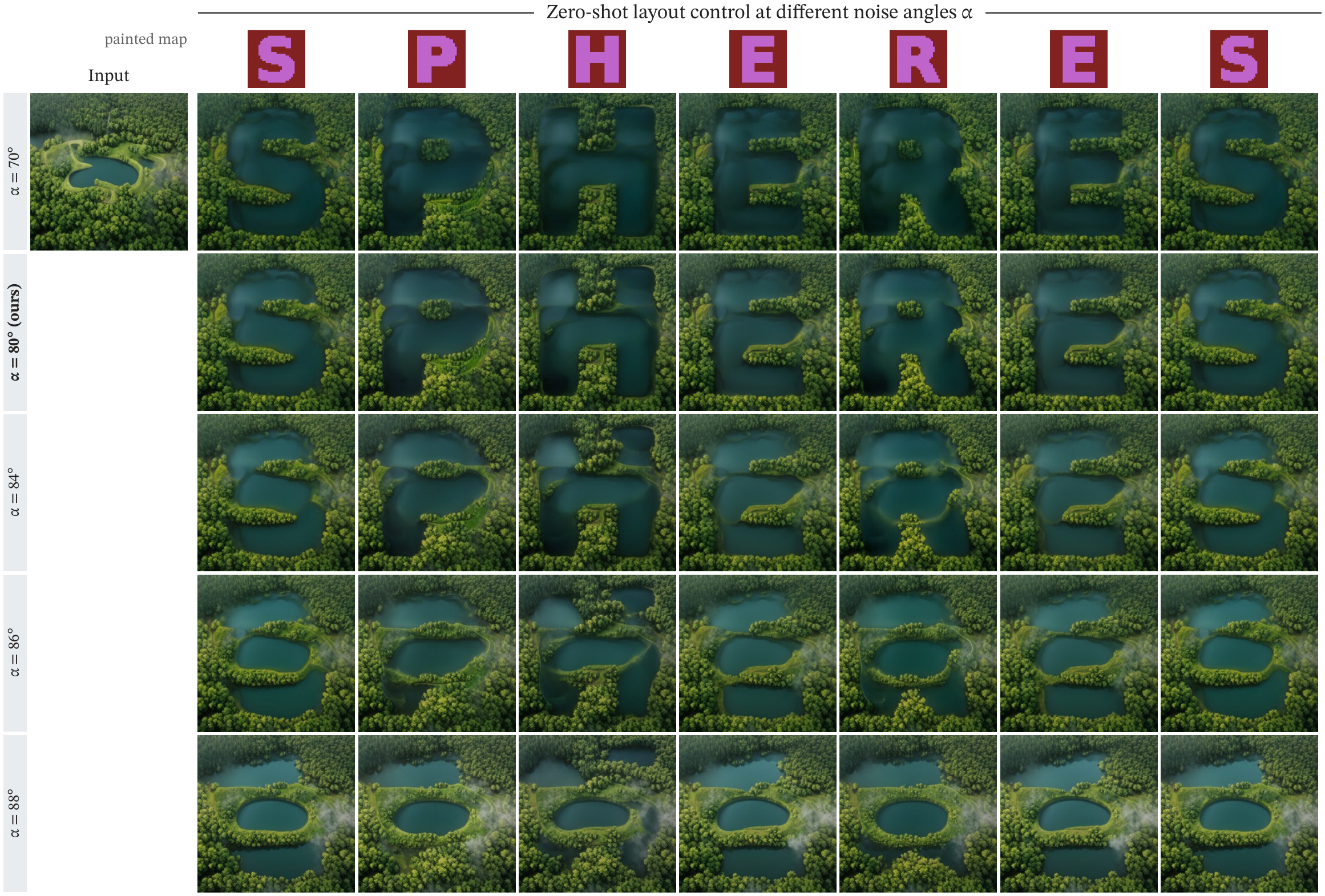}
\caption{\textbf{Zero-shot layout control at different noise angles $\alpha$}, for the letters of \cref{fig:zeroshot}b. The top row shows all seven painted maps, and the angle we use is in bold. The letters hold up to $80^\circ$ and soften at $84^\circ$, and from $86^\circ$ the lake forms rounded pools instead of the letters.}
\label{fig:app_angle_sweep_layout}
\end{figure*}

\paragraph{Canvas.} The reference is our one-step sample for the caption from the row's noise, and the segmentation head reads its class map on the token grid. Each region of a background class in the painted map, such as water, rock or sky, takes the reference's tokens of that class, resampled monotonically along each column. In columns where the reference lacks the class, the painted tokens take the reference's tokens of that class along the rows instead. Their rows map affinely onto the rows of the class in the reference, and within each row they keep the left-to-right order of those tokens. Each object takes the reference's instance of its class, moved and scaled by the transform that maps the instance's bounding box onto the bounding box of its painted region. The tokens at the edge of the instance are excluded from the background tokens, so that the object does not appear twice. We re-noise the canvas to $80^\circ$ with the row's noise and generate from it in one step with the caption, without guidance and without copy-back. \Cref{fig:app_angle_sweep_layout} varies the angle of layout control for the letters. They look blurry at $70^\circ$, take clean shapes with natural shores at $80^\circ$ and soften at $84^\circ$, and from $86^\circ$ the lake breaks into rounded pools that stop following the letters.

\subsubsection{One-Step Baselines}
\label{sec:zs_baselines}

\begin{figure*}[p]
\centering
\includegraphics[width=\linewidth,height=0.86\textheight,keepaspectratio]{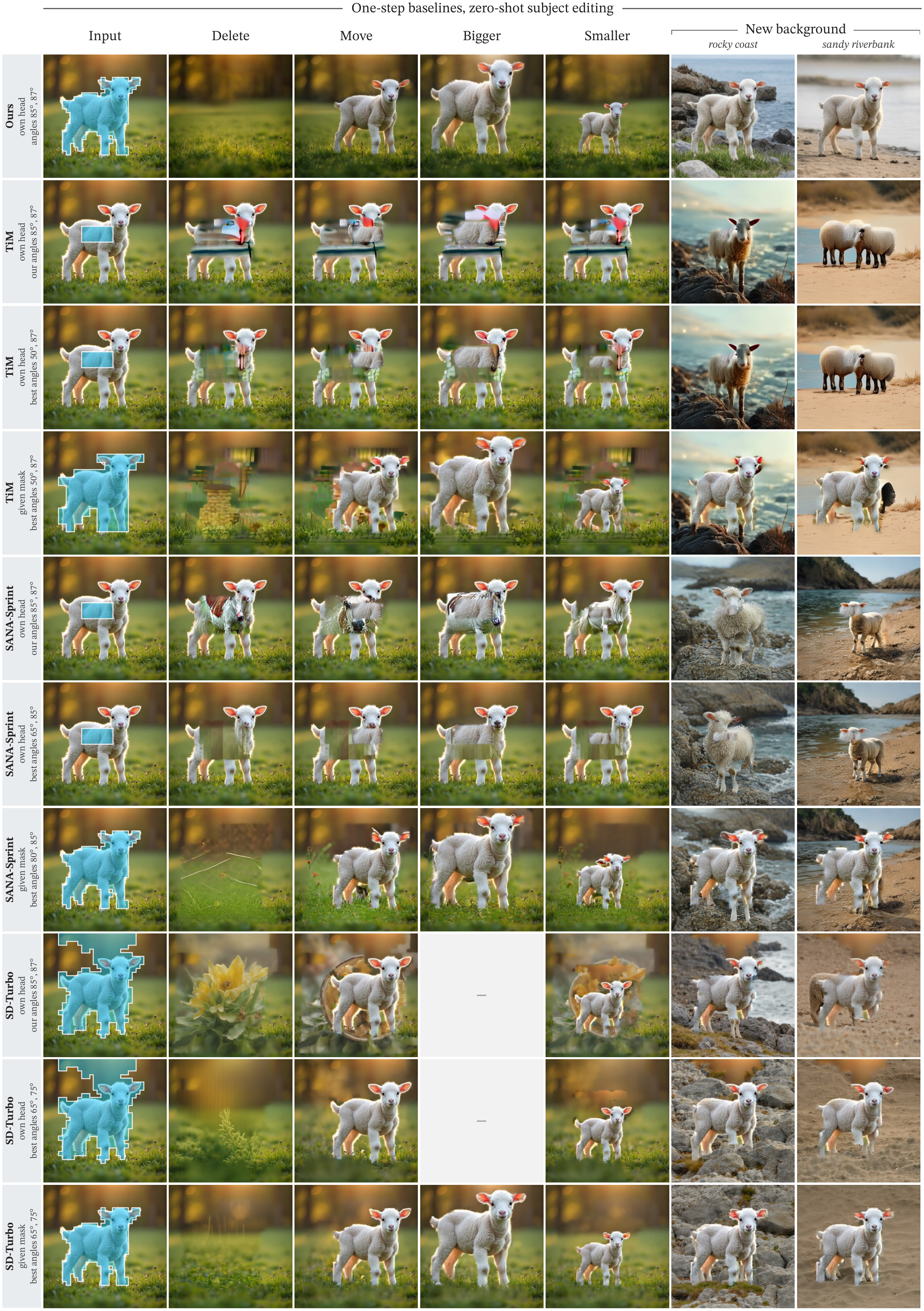}
\caption{\textbf{One-step baselines on the lamb of \cref{fig:zeroshot}a} (\cref{sec:zs_baselines}). Each baseline has three rows. The first uses the subject that the segmentation head on its own latent selects, at our noise angles. The second keeps this subject at the baseline's best angles, and the third uses our subject mask at its best angles. The first column shows the subject of each row, and each row label gives its angles. A dash marks an operation that is not defined for that row, since the subject that the head of SD-Turbo selects is too wide to enlarge.}
\label{fig:app_baselines_lamb}
\end{figure*}

\begin{figure*}[p]
\centering
\includegraphics[width=\linewidth,height=0.86\textheight,keepaspectratio]{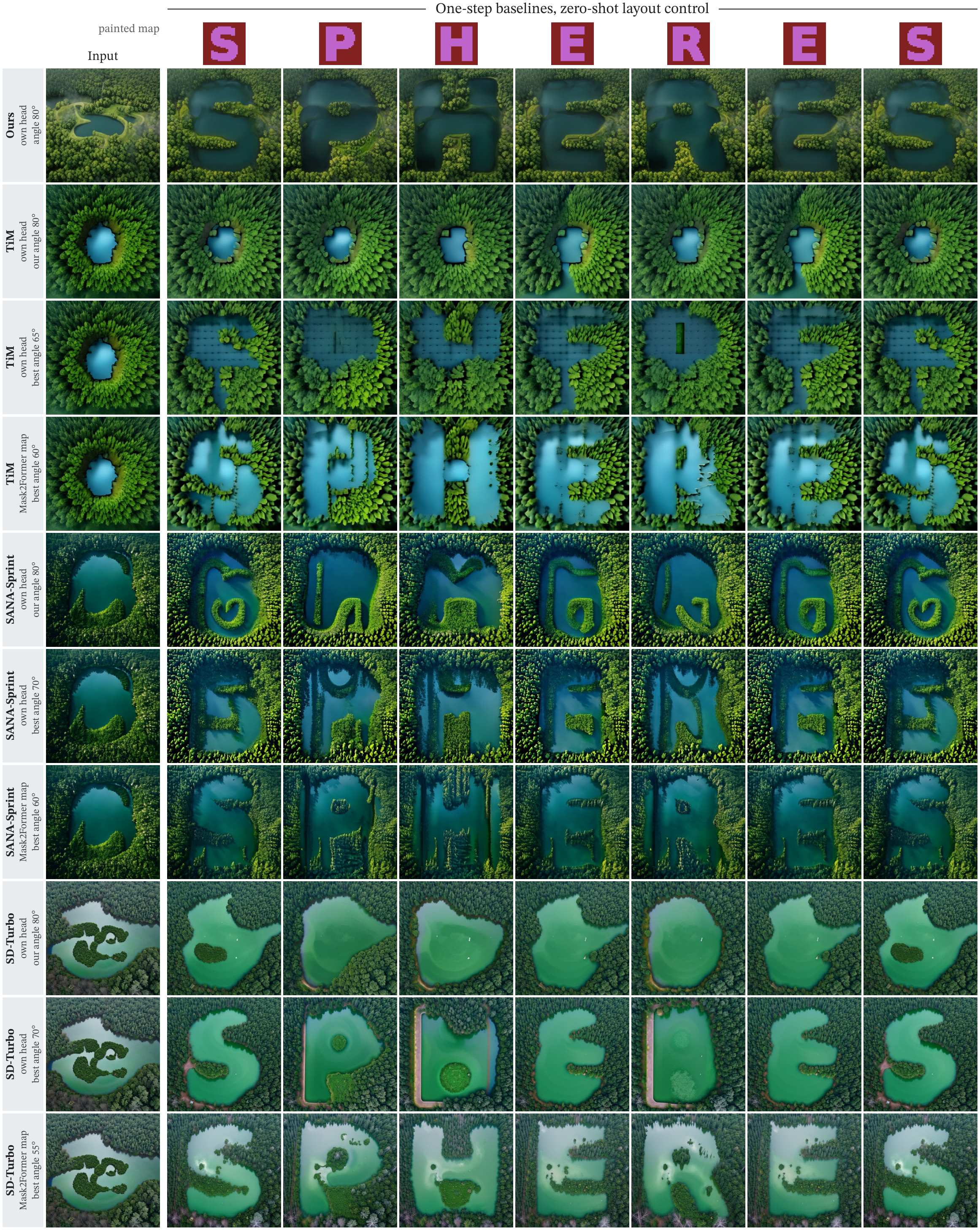}
\caption{\textbf{One-step baselines on the letters of \cref{fig:zeroshot}b} (\cref{sec:zs_baselines}). The rows are those of \cref{fig:app_baselines_lamb}, with the class map of each reference read by the head on the baseline's own latent or by Mask2Former~\cite{cheng2022mask2former}. The first column is each model's own sample for the caption, which provides its tokens, and the top row shows all seven painted maps.}
\label{fig:app_baselines_letters}
\end{figure*}

We compare with TiM~\cite{wang2025tim}, SANA-Sprint-1.6B~\cite{chen2025sanasprint} and SD-Turbo~\cite{sauer2024add}. TiM and SANA-Sprint generate in the latent of DC-AE~\cite{chen2025dcae}, and SD-Turbo in that of the Stable Diffusion VAE~\cite{rombach2022ldm}, two autoencoders trained for pixel reconstruction. SANA-Sprint runs at $1024{\times}1024$. It edits the images upsampled by two and generates its layout references at that resolution, and its results are shown at $512{\times}512$. All baselines receive the same images, subject locations, painted maps and captions as our model, on the lamb, the cardinal, the waterfall and the letters of \cref{fig:zeroshot}a and \cref{fig:zeroshot}b, and every result is one evaluation. \Cref{fig:app_baselines_lamb,fig:app_baselines_letters} show each baseline on the lamb and the letters in three settings, the same setup as ours at our angles, the same setup at the baseline's best angles, and a more charitable setup that gives it our subject mask or the class map of~Mask2Former.

\paragraph{Own heads.} Each baseline first reads everything from its own latent, as our model does. The segmentation head trained on its latent gives the subject by the same rule as ours, and the class map of the reference for layout control. The baseline then runs our operations in its own latent, with our hole filling, geometry and captions. For layout control, each baseline generates its reference with its own one-step recipe, and our canvas construction runs on its latent grid. We show these results at our angles, mapped to the noise schedule of each baseline, and at the best angles of each baseline.

\paragraph{Given masks.} To separate what the baselines can read from their latents from what they can generate, we also give them the subject and the class map. For editing, each baseline receives our subject mask, resampled to its latent grid. For layout control, it receives the class map that Mask2Former~\cite{cheng2022mask2former} predicts on its decoded reference.

\paragraph{Noise angles.} For each baseline, with its own head and with the given mask, we render every operation from $40^\circ$ to $85^\circ$ in steps of $5^\circ$ and at $87^\circ$. We then choose by eye one angle for the four edits, one for the new backgrounds and one for layout control (\cref{tab:baseline_angles}), the angle whose images look best among those at which the operation changes the image as intended. This choice is a visual judgment on the lamb, the cardinal, the waterfall and the letters, and other angles may suit other images. The noise schedule of SD-Turbo ends at $86.1^\circ$, which stands in for $87^\circ$.

\begin{table}[t]
\centering
\small
\setlength{\tabcolsep}{5pt}
\begin{tabular*}{\narrowtab}{@{\extracolsep{\fill}}llccc@{}}
\toprule
Model & Subject or class map & Edits & Backgrounds & Layout \\
\midrule
TiM & own head & $50^\circ$ & $87^\circ$ & $65^\circ$ \\
TiM & given & $50^\circ$ & $87^\circ$ & $60^\circ$ \\
SANA-Sprint & own head & $65^\circ$ & $85^\circ$ & $70^\circ$ \\
SANA-Sprint & given & $80^\circ$ & $85^\circ$ & $60^\circ$ \\
SD-Turbo & own head & $65^\circ$ & $75^\circ$ & $70^\circ$ \\
SD-Turbo & given & $65^\circ$ & $75^\circ$ & $55^\circ$ \\
\midrule
\method{}-L & own head & $85^\circ$ & $87^\circ$ & $80^\circ$ \\
\bottomrule
\end{tabular*}
\caption{\textbf{Best noise angle of each baseline}, chosen by eye from $40^\circ$ to $87^\circ$, with ours for reference.}
\label{tab:baseline_angles}
\end{table}

\noindent In the edits of the lamb (\cref{fig:app_baselines_lamb}), the heads on the latents of the baselines (\cref{tab:readability}) select part of the subject or extend it into the background. On our $32{\times}32$ token grid, the head on the DC-AE latent of TiM and SANA-Sprint marks a patch of 32 tokens on the body of the lamb, against the 239 tokens of our subject, and the head on the latent of SD-Turbo marks the lamb and part of the background. On the same grid, the intersection over union with our subject is $0.13$ on the DC-AE latent and $0.62$ on the latent of SD-Turbo, and $0.65$ and $0.20$ for the cardinal of \cref{fig:zeroshot}a. At our angles, the baselines replace the marked region with new content, such as striped blocks on the lamb, and a new background shows a different sheep. At their best angles, the edits of TiM and SANA-Sprint still change only the marked patch of the lamb. With our subject mask, SD-Turbo at $65^\circ$ and SANA-Sprint at $80^\circ$ delete, move and rescale the lamb with results close to ours, and TiM fills the deleted region with blocks of its latent grid.

In layout control at our angle (\cref{fig:app_baselines_letters}), no baseline forms the letters, and SD-Turbo draws a new lake that ignores the map. At their best angles and with their own heads, SANA-Sprint and SD-Turbo form most of the letters. With the maps of Mask2Former, the baselines follow the painted maps more closely, SD-Turbo at $55^\circ$ most of all. For the waterfall caption of \cref{fig:zeroshot}b, the class maps that the heads read from the references of the baselines agree with those of Mask2Former on at most $0.29$ of the pixels. Token operations thus rely on a latent from which the subject and the layout can be read. The baselines run our operations with only the noise angle tuned, so this comparison measures how well their latents support these operations, not the best zero-shot editing each model can reach. On their pixel-reconstruction latents, the operations need a separate segmenter, and for the edits and layout control a lower noise level than ours.

\subsection{Versatile Editing with Fine-Tuning}
\label{sec:omni_details}

\paragraph{Source tokens.} We encode a source image $x_s$ as $v_s=f(E(x_s))$ and append its $N$ tokens to the generator's image stream. Each source token carries one of three inputs. A \emph{known} token holds the encoder token of the given pixels, an \emph{unknown} token is a learned mask token, and a \emph{layout} token holds learned embeddings of its segment's class and instance. Inpainting and outpainting mark the region to fill as unknown. Segmentation-based control supplies layout tokens and can keep known tokens for some segments. Depth-based control renders the depth map as a gray image and encodes it with $E$ like any image, so all its tokens are known and it needs no new parameters. Instruction-based editing supplies the full source image and uses the instruction as the caption. The model generates the target in one pass from a random point on the sphere, $\hat z=G(u,c,v_s)$, and $D$ decodes the prediction.

\paragraph{Architecture.} Each source token enters at the input of the first block, with the position of the target token at the same place and a learned source-type embedding. A known token adds both to the generator's input embedding of its source latent token. An unknown token adds them to a learned mask embedding, and a layout token adds them to the sum of a learned layout embedding, the embedding of its COCO-panoptic class and one of 64 instance embeddings. The source tokens follow the image tokens in the same sequence with the same rotary positions and pass through every block with the same weights, and the model drops their outputs. When a row has no known or layout token, as in text-to-image rows or when the source is dropped, we mask all source keys in every attention layer, and the model computes exactly the original text-to-image map.

\paragraph{Training data.} Fine-tuning draws instruction editing, depth control, layout control, and inpainting or outpainting with equal probability for each row. The editing pairs come from ConceptEdit~\cite{cui2026conceptedit} and NHR-Edit~\cite{kuprashevich2026nohumansrequired}. We build the other tasks on the fly from images of our training corpus, with the image as the target and its caption, after a short task prefix such as ``Fill in the masked region.'', as the condition. Inpainting masks combine boxes and free-form brush strokes in equal parts and cover a fraction of the image drawn from $\mathcal{U}(0.1, 0.6)$. Outpainting either removes a band of 15--50\% at each border with probability $0.5$, at least one border and at most 70\% of each axis in total, or keeps only a square window of relative side ${s \sim \mathcal{U}(0.5, 0.8)}$ at a random position, each with probability $0.5$. Layout maps are 133-class COCO-panoptic labels from EoMT~\cite{kerssies2025eomt} with a DINOv3-L backbone~\cite{simeoni2025dinov3}, precomputed for 2M images of the corpus. A layout row gives every segment as layout, a random 30--80\% of the segments as layout and the rest as unknown, or each segment as real pixels with probability ${q \sim \mathcal{U}(0.2, 0.5)}$ and about 70\% of the others as layout, with equal probability. Depth maps come from the depth head of \cref{sec:zsedit_details}, which reaches an ordinal accuracy of $0.96$ (\cref{tab:readability}), applied to the latent of the target image. We stretch each map so that its 2nd and 98th percentiles become black and white, with near points bright, and upsample it from $128{\times}128$ to $512{\times}512$ as a three-channel image.

\paragraph{Fine-tuning.} We initialize the model from \method{}-L and fine-tune it for 20k steps at $512{\times}512$ with the batch size and learning rate of its mixed-resolution stage (\cref{tab:hparams}). The new embeddings learn with a ten times larger effective learning rate. The objective is that of \method{}-L, with self-compression active from the first step, since the initial model already uses it. On tokens that the source determines, we supervise the prediction with the ground truth alone and drop the consistency loss. These are the given pixels in inpainting, outpainting and layout control, and in editing the tokens whose target lies within $12^\circ$ of the source token, fading linearly to free tokens at $24^\circ$. Self-compression supervises the free tokens of every row.

\begin{figure*}[p]
\centering
\includegraphics[width=\linewidth]{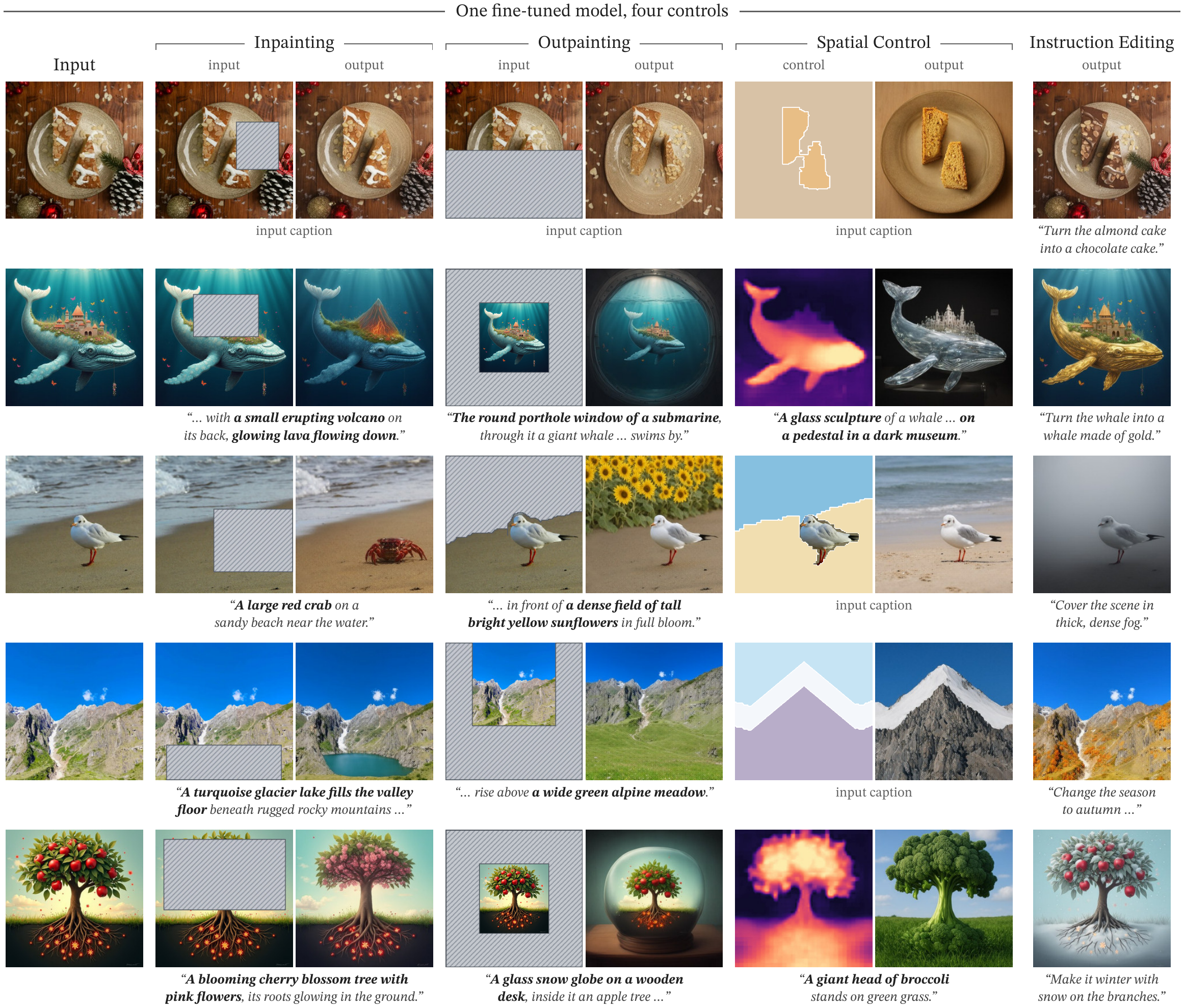}
\caption{\textbf{Additional samples of the fine-tuned model} for inpainting, outpainting, spatial control and instruction-based editing, on five images. Each pair shows the input and then the output (\cref{tab:prompts}).}
\label{fig:omni_all}
\end{figure*}

\begin{figure*}[p]
\centering
\includegraphics[width=\linewidth]{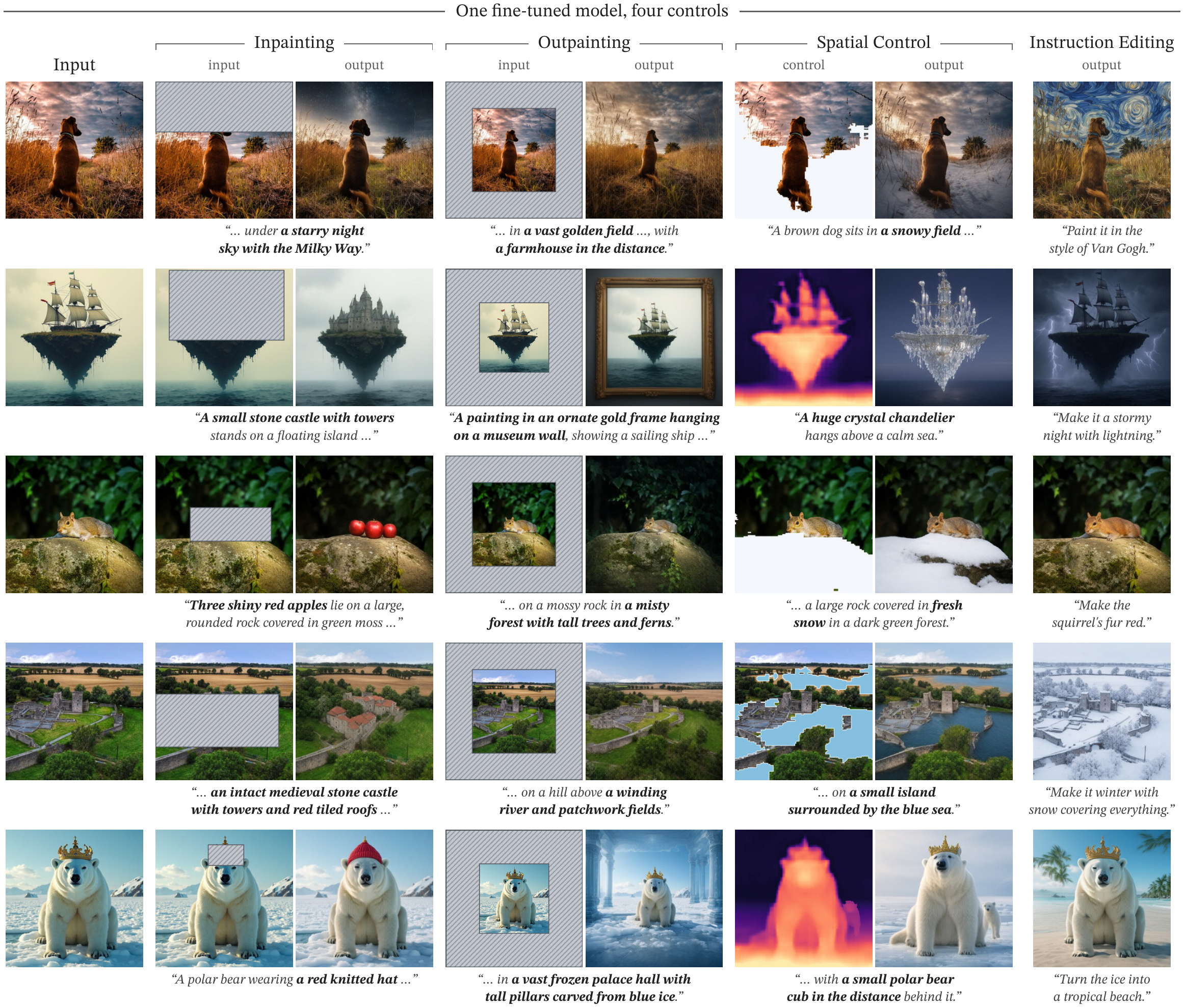}
\caption{\textbf{More edits of the fine-tuned model}, as in \cref{fig:omni_all}, on five more images (\cref{sec:omni_details}).}
\label{fig:app_more_edits}
\end{figure*}

\paragraph{Examples.} \Cref{fig:zeroshot}c shows the four tasks on two images. Inpainting replaces a strawberry with a blue one and adds snowy mountains behind the village street. Outpainting extends the strawberries' table far behind them and a crop of the street into the surrounding village. An edited segmentation map turns the table into grass and the street into a canal between the same houses. Instructions turn the strawberries into gold and cover the village in snow. \Cref{fig:omni_all} shows the four controls on five images, and \cref{fig:app_more_edits} on five more. Inpainting fits new objects into the scene, such as a crab on the beach or three apples on the squirrel's rock, and rebuilds the ruined castle with towers and red roofs. Outpainting widens the view, or places the image inside a frame that the caption names, such as a porthole, a painting or a snow globe. A layout map that relabels one region changes only that region, so the dog sits in a snowy field and the castle stands on an island while their given pixels stay. With a depth map, the caption can replace the content while the layout stays, turning the apple tree into a head of broccoli and the ship on its island into a chandelier, and a second shape in the map becomes a polar bear cub. Instructions change the style, the material or the weather, as in the painting in the style of Van Gogh, the whale made of gold and the stormy night. \Cref{sec:failures} shows where these edits fail.

\subsection{Walks on the Sphere}
\label{sec:walks_details}

\subsubsection{Interpolation}
\label{sec:interp_details}

\paragraph{Walks.} A walk moves the text condition, the starting latent or both between two endpoints, and \method{}-L generates every frame in one step without guidance. A walk in the text condition interpolates the caption embeddings linearly at a fixed starting latent, position by position after padding both captions to one length. Their attention masks are interpolated in the same way, so that a token present in only one caption fades in or out, and the decoder receives the same interpolated caption. A walk in the latent interpolates two starting latents spherically under one caption. A joint walk moves both at once between two samples of \cref{fig:teaser}, each with its own caption and noise. Since the image does not change at a constant rate, we follow perceptually uniform image morphing~\cite{yang2024impus,zhang2024diffmorpher} and render each walk densely, with neighboring frames at equal LPIPS distance~\cite{zhang2018lpips}. The attribute walks instead use equal steps in strength (\cref{sec:latent_dirs}).

\begin{figure*}[p]
\centering
\includegraphics[width=\linewidth]{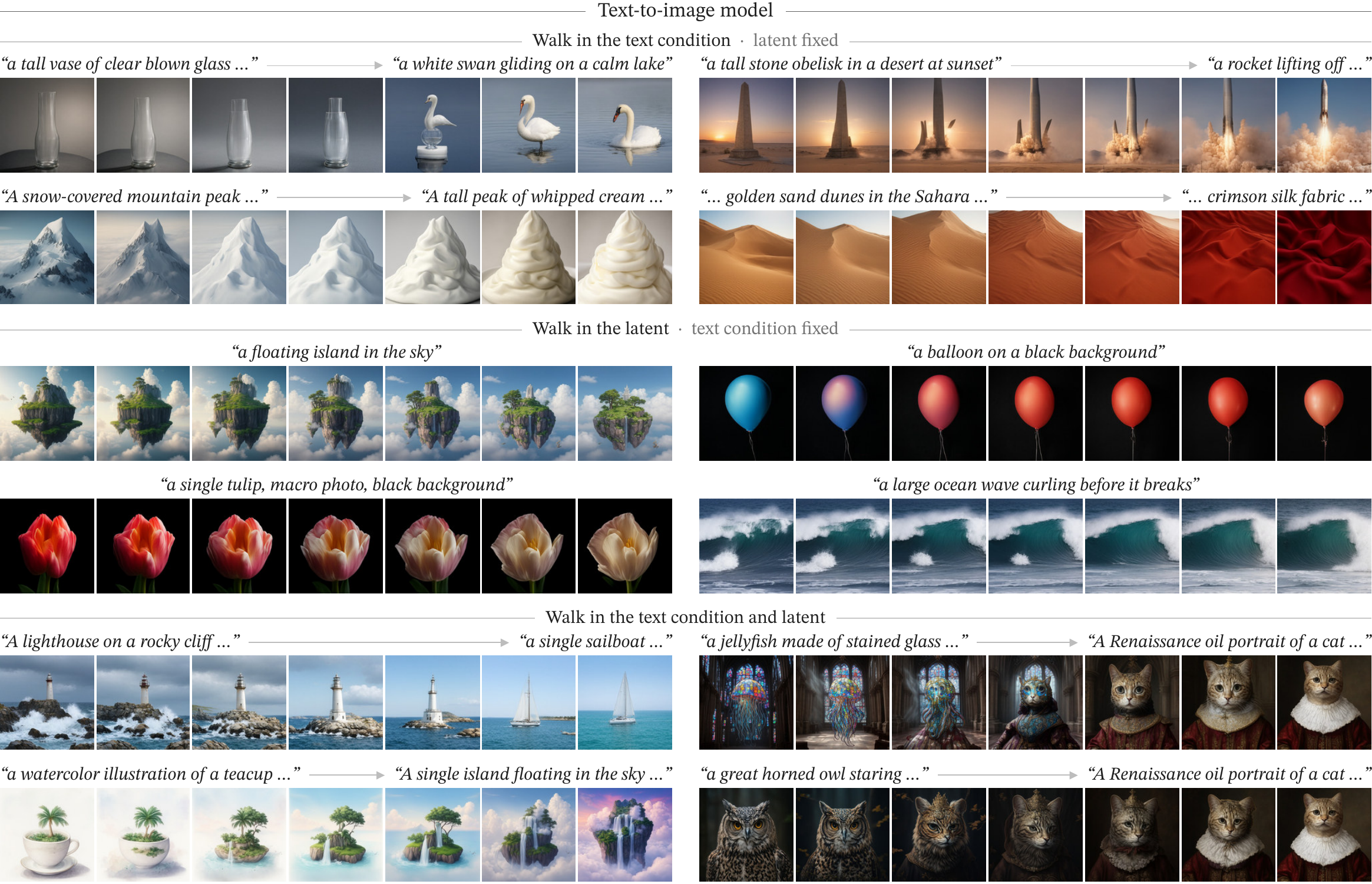}
\caption{\textbf{More walks of \method{}-L} (\cref{sec:interp_details}), as in \cref{fig:interp}a. Each walk shows seven frames, with one step per frame and no guidance. Quotes are excerpts of the captions in \cref{tab:prompts}.}
\label{fig:app_more_walks}
\end{figure*}

\paragraph{Examples.} \Cref{fig:app_more_walks} shows twelve more walks. Walks in the text condition keep the composition and pass through mixtures of both captions, such as a swan figure on a pedestal between the glass vase and the swan. Walks in the latent keep the caption and change the shape, the layout or the color, turning a blue balloon red and a red tulip white. Joint walks pass through scenes of their own, such as a cat in stained glass between the jellyfish and the portrait.

\subsubsection{Sliders}
\label{sec:sliders_details}

\begin{figure*}[p]
\centering
\includegraphics[width=\linewidth]{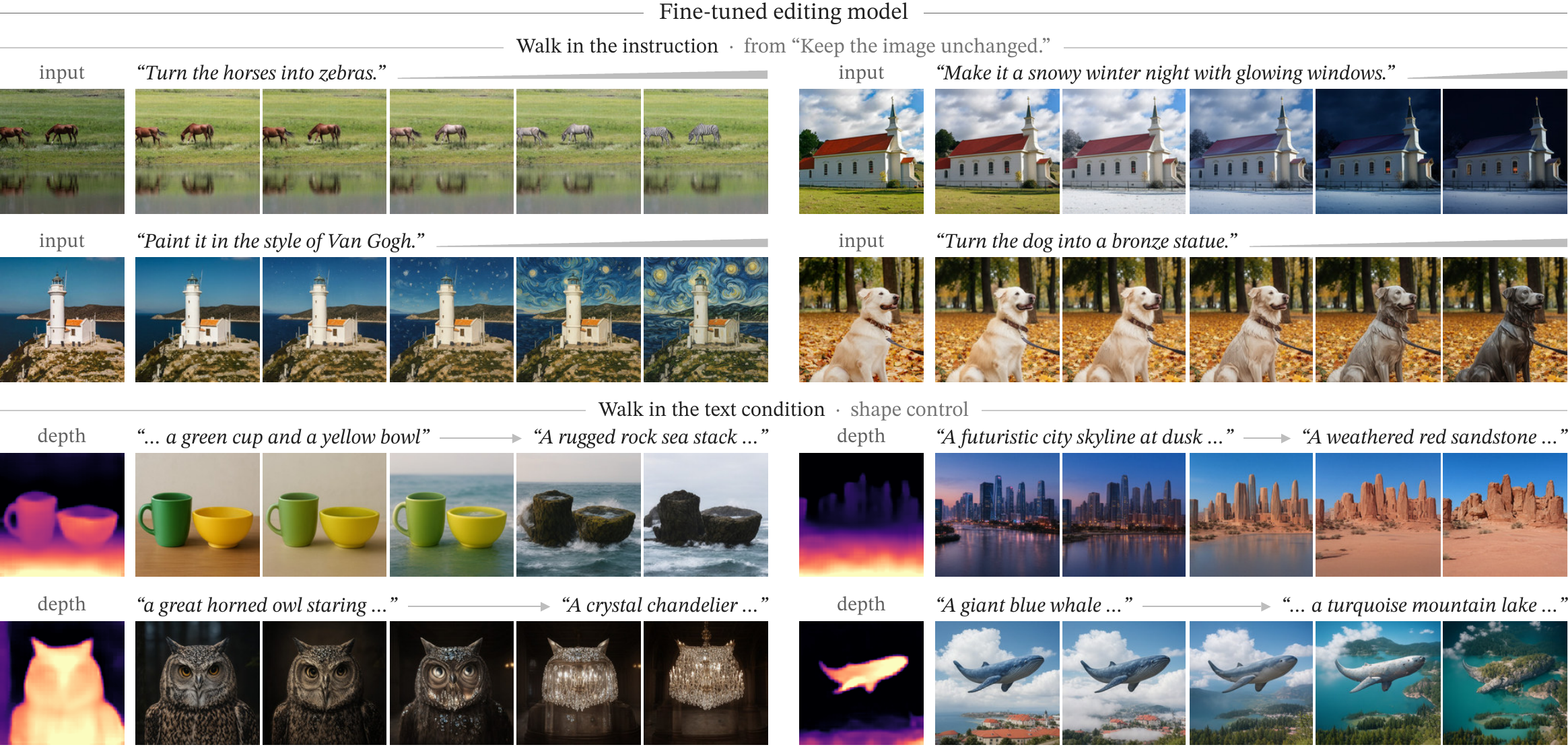}
\caption{\textbf{More sliders of the fine-tuned model} (\cref{sec:sliders_details}), as in \cref{fig:interp}b. Each slider shows the input photo or depth map and five frames, with one step per frame and no guidance. Quotes are excerpts of the instructions and captions in \cref{tab:prompts}.}
\label{fig:app_more_sliders}
\end{figure*}

\paragraph{Instruction and depth sliders.} The fine-tuned model of \cref{sec:omni_details} walks with a fixed source and a fixed noise. An instruction slider interpolates the instruction embedding from ``Keep the image unchanged.'' to the edit, so its first frame is the model's redraw of the photo and its last frame the full edit. A depth slider keeps the depth map of a sample, down-weighted by adding $\log 0.5$ to the attention logits of its source tokens so that it fixes the coarse shape rather than fine detail, and interpolates the caption from the caption of that sample to a new one. Every frame is one step without guidance, and the frames lie at equal LPIPS distance as in the walks. \Cref{fig:app_more_sliders} shows eight more sliders. The edits grow gradually, as stripes appear on the horses and the church turns into a snowy night. The depth sliders keep the outline of the sample while the caption changes the scene, turning the cup and the bowl into two sea stacks and the owl into a chandelier.

\section{Training Details and Hyperparameters}
\label{sec:addn_training_details}

\paragraph{Architecture.}
Existing sphere encoders inject the class label as a single embedding through adaptive layer normalization~\cite{yue2026sphere,yue2026sphere2}. Since the content of a caption is distributed over many tokens, we in addition condition the generator on the full token sequence of the caption, encoded by a frozen Qwen3-VL-2B~\cite{bai2025qwen3vl}. The generator $G$ is an MMDiT~\cite{esser2024scaling}, which processes the latent and caption tokens with separate weights and lets them interact through joint attention in every block. We drop the caption for $10\%$ of its training samples, which retains the option of CFG at inference. The frozen encoder $E$ is DINOv2-B with registers~\cite{oquab2024dinov2,darcet2024registers}, applied at $224{\times}224$ for $256{\times}256$ images and at $448{\times}448$ for $512{\times}512$ images, which yields $16{\times}16$ or $32{\times}32$ tokens with ${C=768}$ channels. 
The decoder $D$ is a PixArt-$\alpha$-style transformer~\cite{chen2024pixart} with 28 blocks of width 1152 that attends to the caption and maps each latent token to a $16{\times}16$ patch of pixels. We train it from scratch at $256{\times}256$ following the decoder recipe of RAE~\cite{zheng2025rae}, and adapt it to each larger resolution with a shorter fine-tuning, here at $512{\times}512$. Unlike RAE, we train $D$ at higher noise, on noisy views ${f(v + \sigma\epsilon)}$, most at angles up to $85^\circ$, with the pixel reconstruction and consistency losses of \cref{eq:pix_rec,eq:pix_con}. The predictions of $G$, especially in one step, deviate from the latents of real images. Since $D$ learns to reconstruct the clean image from a noisy view, it also decodes such predictions into coherent images, so $G$ need not match the latents of the encoder exactly. \Cref{sec:abl_decoder} tests how much \method{}-L depends on this decoder, by decoding with the public RAE decoder or without the caption, before and after a short fine-tuning.

\paragraph{Noise levels.}
We draw the two views as in the sphere latent encoder (\cref{eq:sigmas}), with the location $\mu_r$ and scale $\sigma_r$ of the logit-normal distribution, the cap $\alpha_{\max}$, the top angle $\alpha_{\mathrm{top}}$, and the fraction $p$ of \cref{tab:hparams}. For the views above the cap, the low-noise view is drawn as in \cref{eq:sigmas}. Since the remap above the cap is linear in $\tan$ and ${\tan\alpha_{\mathrm{top}} \gg \tan\alpha_{\max}}$, most of these high-noise views lie close to $\alpha_{\mathrm{top}}$, just short of the $90^\circ$ at which one-step generation starts. All high-noise views receive the same losses (\cref{eq:total}).

\paragraph{Schedule and resolutions.}
Training starts at $256{\times}256$ and runs for 80k steps there. Since the early $k$-step predictions of a model trained from scratch are poor targets, the weight of \tself{self-compression} is warmed up over the first 20k steps (\cref{tab:hparams}). Training then continues for 40k steps in a mixed-resolution stage, in which every optimizer step uses a batch of a single resolution, $256$ or $512$, chosen by a fixed per-step pattern with 80\% of the steps at $512$. This stage warms up the weight of self-compression again over its first 500 steps. A batch holds 480 images at $256{\times}256$ and 240 at $512{\times}512$, and each resolution keeps its own settings (\cref{tab:hparams}).

\clearpage
\begin{table}[!ht]
\centering
\small
\setlength{\tabcolsep}{8.5pt}
\begin{tabular}{@{}>{\raggedright\arraybackslash}p{0.30\linewidth}>{\raggedright\arraybackslash}p{0.30\linewidth}>{\raggedright\arraybackslash}p{0.33\linewidth}@{}}
\toprule
Hyperparameter & $256{\times}256$ stage & Mixed-resolution stage \\
\midrule
\rowcolor{gray1}[0pt][\tabcolsep]
\multicolumn{3}{@{}l}{\textit{Data and optimization}} \\
Image size & $256{\times}256$ & $512{\times}512$ in 80\% of the steps, else $256{\times}256$ \\
Batch size & 480 & 240 at $512{\times}512$, 480 at $256{\times}256$ \\
Training steps & 80k & 40k \\
Optimizer & AdamW, ${\beta = (0.9, 0.95)}$ & AdamW, ${\beta = (0.9, 0.95)}$ \\
Weight decay & 0 & 0 \\
Gradient clipping (norm) & 1.0 & 1.0 \\
Peak learning rate & $1{\times}10^{-4}$ & $2{\times}10^{-5}$ \\
Minimum learning rate & $2{\times}10^{-5}$ & $5{\times}10^{-6}$ \\
Warm-up steps & 1.5k & 500 \\
Learning-rate decay & cosine, with restarts & cosine, with restarts \\
\midrule
\rowcolor{gray1}[0pt][\tabcolsep]
\multicolumn{3}{@{}l}{\textit{Model}} \\
Generator & MMDiT, 24 blocks, width 1024, 16 heads, 918M parameters & same \\
Text encoder & Qwen3-VL-2B, frozen, up to 256 tokens & same \\
Caption dropout & 10\% & 10\% \\
Image encoder & DINOv2-B/14 with registers, frozen, input $224{\times}224$ & input $448{\times}448$ \\
Latent & $16{\times}16{\times}768$ & $32{\times}32{\times}768$ \\
\midrule
\rowcolor{gray1}[0pt][\tabcolsep]
\multicolumn{3}{@{}l}{\textit{Noise views}} \\
Logit-normal draws, $\mu_r$, $\sigma_r$ & $0.4$, $1$ & $0.4$, $1$ \\
Cap, $\alpha_{\max}$ & $85^\circ$ & $87.5^\circ$ \\
Top angle, $\alpha_{\mathrm{top}}$ & $89.9^\circ$ & $89.9^\circ$ \\
Fraction above the cap, $p$ & $0.2$ & $0.5$ \\
\midrule
\rowcolor{gray1}[0pt][\tabcolsep]
\multicolumn{3}{@{}l}{\textit{Self-compression}} \\
Steps of the rollout, $k$ & 4 & 4 \\
Re-noise magnitude, $s$ & 6 ($80.5^\circ$) & 12 ($85.2^\circ$) \\
Re-noise direction & starting point & starting point \\
Weights of the target & current & current \\
Weight of $\Lself$ at step $t$ & $\min\big(1, \mathrm{ReLU}((t - 15\mathrm{k})/5\mathrm{k})\big)$ & $\min(1, t/500)$ \\
\midrule
\rowcolor{gray1}[0pt][\tabcolsep]
\multicolumn{3}{@{}l}{\textit{Loss weights}} \\
$\Lrec$: $\ell_1$, cosine & 50, 1 & 50, 1 \\
$\Lcon$: $\ell_1$, cosine & 25, 1 & 25, 1 \\
$\Lpixrec$: LPIPS, encoder features & 1, 2 & 1, 2 \\
Adaptive weight of $\Lpixrec$ & clipped to $[0.5, 20]$ & clipped to $[0.5, 20]$ \\
$\Lself$, latent: $\ell_1$, cosine & 10, 1 & 10, 1 \\
$\Lself$, pixel: LPIPS, encoder features & 2, 1 & 2, 1 \\
\bottomrule
\end{tabular}
\caption{\textbf{Training hyperparameters of \method{}-L.} For settings that depend on the resolution, the mixed-resolution column lists the values of its $512{\times}512$ steps, and its $256{\times}256$ steps keep those of the first stage. The LPIPS term adds a distance between ConvNeXt-S logits with weight $0.1$, and the encoder-feature term compares features of the frozen encoder $E$. The adaptive weight multiplies $\Lpixrec$ at every step by the ratio of the gradient norms of $\Lrec$ and $\Lpixrec$ at the last layer of $G$~\cite{esser2021taming}.}
\label{tab:hparams}
\end{table}

\clearpage
\section{Prompts and Image Sources}
\label{sec:prompts}

\Cref{tab:prompts} lists the prompts, captions and instructions of every figure, verbatim, with one block per figure in the order of the figures. When a figure reuses the inputs and prompts of another figure, its block points there instead of repeating them. Unless a block says otherwise, each image is one forward pass of \method{}-L at $512{\times}512$ without guidance. The inputs of the editing figures come from Pexels or FLUX-Reason-6M~\cite{fang2025fluxreason}, and the table names the source of each input.

{\small
\begin{longtable}{@{}>{\raggedright\arraybackslash}p{0.235\linewidth}>{\raggedright\arraybackslash}p{\dimexpr0.765\linewidth-2\tabcolsep\relax}@{}}
\caption{\textbf{Prompts of all figures}, verbatim, one block per figure.}\label{tab:prompts}\\
\toprule
Image & Prompt or instruction \\
\midrule
\endfirsthead
\toprule
Image & Prompt or instruction \\
\midrule
\endhead
\midrule
\multicolumn{2}{r@{}}{\emph{continued on the next page}} \\
\endfoot
\bottomrule
\endlastfoot
\multicolumn{2}{@{}p{0.98\linewidth}@{}}{\textbf{\Cref{fig:teaser}}, gallery and editing. Top: column and row of the tile's top-left cell in the grid of eight columns and four rows, and large tiles span two of each. Bottom: edits of the lamb, the waterfall and the street of \cref{fig:zeroshot}, listed there.} \\*[2pt]
1, 1 (large) & a great horned owl staring straight at the camera, feather detail, dark forest background \\*
3, 1 & A lighthouse on a rocky cliff during a storm, huge waves crashing against the rocks below. \\
4, 1 & a portrait of a man with a silver undercut hairstyle and aviator sunglasses, golden hour, blurred city street behind him \\
5, 1 & A single island floating in the sky with a waterfall pouring off its edge into the clouds below, nothing but clouds beneath it, vivid saturated colors. \\
6, 1 & a jellyfish made of stained glass floating inside a cathedral \\
7, 1 (large) & a watercolor illustration of a teacup with a tiny island and a palm tree growing out of it \\
3, 2 & concept art of a stone staircase rising from a meadow up through the clouds to a glowing doorway in the sky \\
4, 2 (large) & A goldfish swimming inside a soap bubble that floats above a busy city street. \\
6, 2 & a single sailboat on a calm turquoise sea \\
1, 3 (large) & a charcoal sketch of an old lighthouse keeper's face, front view, symmetrical, rough strokes, smudged shading, textured paper \\
3, 3 & A small hedgehog peeking out of a pile of orange maple leaves. \\
6, 3 & a giant moon hanging low over a field of lavender, a lone figure walking toward it \\
7, 3 (large) & A Renaissance oil portrait of a cat dressed as a nobleman in a velvet doublet with a lace collar. \\
3, 4 & a grand piano made entirely of ice in an empty concert hall \\
4, 4 & A giant blue whale swimming through the sky among fluffy white clouds, high above a small seaside town with red roofs. \\
5, 4 & a Baroque still life painting of a cut-crystal bowl holding a miniature snowy mountain range, on a dark stone ledge, dramatic chiaroscuro \\
6, 4 & A giant mushroom with a white stem and a cap carved from faceted red crystal standing in a sunny alpine meadow, snowy mountains behind, clear blue sky. \\
\midrule
\multicolumn{2}{@{}p{0.98\linewidth}@{}}{\textbf{\Cref{fig:method}}, training objective. The losses of panel (a) are listed in the figure.} \\*[2pt]
(a), top row & a red apple \\*
(a), bottom row & a portrait of a corgi \\
(b) & a blue teddy bear sitting on a bed, seen from the side \\
\midrule
\multicolumn{2}{@{}p{0.98\linewidth}@{}}{\textbf{\Cref{fig:qual_onestep}}, models trained from scratch, each at its native resolution and with its own sampling settings. The large image and the three small ones from left to right use prompts 19, 11, 5 and 16 of \crefrange{fig:app_more_samples_a}{fig:app_more_samples_f}.} \\[2pt]
\midrule
\multicolumn{2}{@{}p{0.98\linewidth}@{}}{\textbf{\Cref{fig:zeroshot}}, editing and control. (c) uses the fine-tuned model, and each of its rows lists the captions of inpainting, outpainting and spatial control, and the instruction of the edit column.} \\*[2pt]
(a) delete, move, bigger, smaller & the learned null caption \\*
(a) lamb (FLUX-Reason-6M), new background & Medium shot of a single lamb on a rocky ocean coastline, only one lamb \newline Medium shot of a single lamb on a sandy riverbank, only one lamb \\
(a) cardinal (Pexels), new background & Wide shot of a single bird in a park with blooming cherry blossom trees, only one bird \newline Wide shot of a single bird in a golden savanna at sunset, only one bird \\
(b) waterfall width & a tall waterfall pouring down a rocky cliff into a pool \\
(b) letters & an aerial view of a lake shaped like a giant letter in a dense green forest \\
(c) strawberries (Pexels) & Inpainting: A bright blue strawberry lies in front of red strawberries on a weathered grey wooden table in the sunlight. \newline Outpainting: Ripe strawberries on a long weathered wooden table in a sunny garden, the table stretching far behind them. \newline Spatial control: Ripe red strawberries lying on fresh green grass in the sunlight. \newline Instruction: Turn the strawberries into gold. \\
(c) street (Pexels) & Inpainting: A quaint village of half-timbered houses along a narrow cobblestone street in front of tall snowy mountains. \newline Outpainting: A narrow cobblestone street between quaint half-timbered houses in a village, with forested mountains behind. \newline Spatial control: A narrow canal of calm water winds between quaint half-timbered houses in a village. \newline Instruction: Make it winter with snow covering everything. \\
\midrule
\multicolumn{2}{@{}p{0.98\linewidth}@{}}{\textbf{\Cref{fig:interp}a}, paths of \method{}-L. The captions of each path, or the photo and the attribute of a direction.} \\*[2pt]
row 1 & a lion with a big golden mane, front view $\;\to\;$ a dandelion flower, macro photo \\*
row 2 & a charcoal sketch of a lighthouse on a cliff above the sea \\
row 3 & a great horned owl staring straight at the camera, feather detail, dark forest background $\;\to\;$ a grand piano made entirely of ice in an empty concert hall \\
row 4, lamp and suitcase (Pexels) & Attribute: an impressionist painting, against the plain scene. \\
\midrule
\multicolumn{2}{@{}p{0.98\linewidth}@{}}{\textbf{\Cref{fig:interp}b}, sliders of the fine-tuned model. The input image and the two instructions of each path, or the two captions of a path with a depth map. Each depth map is that of the sample of \method{}-L for the first caption.} \\*[2pt]
row 1, bicycle (Pexels) & Keep the image unchanged. $\;\to\;$ Remove the plants from the bicycle. \\*
row 2 & A Renaissance oil portrait of a cat dressed as a nobleman in a velvet doublet with a lace collar. $\;\to\;$ A weathered red sandstone rock formation in the desert under a blue sky. \\
\midrule
\multicolumn{2}{@{}p{0.98\linewidth}@{}}{\textbf{\Cref{fig:app_ablation_samples}}, one-step and four-step samples of the ablations, for the island (5, 1) and the whale (4, 4) of \cref{fig:teaser}, from top to bottom.} \\[2pt]
\midrule
\multicolumn{2}{@{}p{0.98\linewidth}@{}}{\textbf{\Cref{fig:app_training_progress}}, samples over training, for the island and the whale of \cref{fig:teaser}.} \\[2pt]
\midrule
\multicolumn{2}{@{}p{0.98\linewidth}@{}}{\textbf{\Cref{fig:app_failures}}, failure cases, from left to right in each row. (c) uses the fine-tuned model.} \\*[2pt]
(a) four dogs & a photo of four dogs \\*
(a) four keyboards & a photo of four computer keyboards \\
(a) sign & A bold, white sign with the words `KEEP OFF THE GRASS' stands prominently next to a lush, green lawn. The sign, with its stark black lettering, is mounted on a metal pole and positioned at the edge of the neatly trimmed grass. Surrounding the lawn are small flowering plants, adding a touch of color to the scene. \\
(a) street sign & A blue street sign on a metal pole that reads ``PARK''. \\
(a) honey jar & A glass jar of honey on a kitchen shelf with a paper label that reads ``HONEY''. \\
(b) dog (Pexels), new background & Medium shot of a single dog in a snowy field, only one dog \newline Medium shot of a single dog rearing up on its hind legs in a snowy field, only one dog \\
(b) shell (Pexels), move & the learned null caption \\
(c) vase and mug (Pexels) & Cover the scene in snow. \newline Make the vase blue. \\
(c) pitcher (Pexels) & Remove the vase. \\
\midrule
\multicolumn{2}{@{}p{0.98\linewidth}@{}}{\textbf{\Cref{fig:zs_ops}}, token operations on the lamb of \cref{fig:zeroshot}a and the waterfall of \cref{fig:zeroshot}b, with their captions there.} \\[2pt]
\midrule
\multicolumn{2}{@{}p{0.98\linewidth}@{}}{\textbf{\Cref{fig:app_angle_sweep}}, zero-shot subject edits at different noise angles, on the lamb of \cref{fig:zeroshot}a with its captions there.} \\[2pt]
\midrule
\multicolumn{2}{@{}p{0.98\linewidth}@{}}{\textbf{\Cref{fig:app_walk_forms}}, three forms of an attribute direction, on a cow and on the room of \cref{fig:interp}a. The composed fields subtract bronze from plush and charcoal from impressionist.} \\*[2pt]
left, cow (Pexels) & Attribute: a plush toy of soft fabric, against the plain scene. \\*
\midrule
\multicolumn{2}{@{}p{0.98\linewidth}@{}}{\textbf{\Cref{fig:app_angle_sweep_layout}}, zero-shot layout control at different noise angles, on the letters of \cref{fig:zeroshot}b with its caption there.} \\[2pt]
\midrule
\multicolumn{2}{@{}p{0.98\linewidth}@{}}{\textbf{\Cref{fig:app_baselines_lamb}}, one-step baselines on the lamb of \cref{fig:zeroshot}a, each given our captions.} \\[2pt]
\midrule
\multicolumn{2}{@{}p{0.98\linewidth}@{}}{\textbf{\Cref{fig:app_baselines_letters}}, one-step baselines on the letters of \cref{fig:zeroshot}b, each given our caption.} \\[2pt]
\midrule
\multicolumn{2}{@{}p{0.98\linewidth}@{}}{\textbf{\Crefrange{fig:app_more_samples_a}{fig:app_more_samples_f}}, more one-step samples of the models trained from scratch, each at its native resolution with its own sampling settings.} \\*[2pt]
1 & a yellow cat wearing a blue bow tie sitting on a purple armchair, a green lamp on the right \\*
2 & A hamster sitting inside a teacup on a garden table on a spring afternoon. \\
3 & A photo of a purple frog and a blue ball \\
4 & A futuristic city skyline at dusk with glass towers and neon lights reflecting in a wide river. \\
5 & a large glass sphere filling the frame, inside it a miniature autumn aspen forest with golden leaves and a winding path, plain soft backdrop, warm studio light \\
6 & A wooden lookout tower on a green hilltop overlooking a lake on a cloudless afternoon. \\
7 & A glass jar of lemonade with lemon slices on a white garden table at noon, a striped deck chair behind it. \\
8 & A seashell house with a round blue door on a white sand beach, turquoise sea behind it. \\
9 & A small orange tent pitched beside a glacier lake with snowy peaks behind it on a cloudless day. \\
10 & A paper airplane flying over a sunlit wheat field toward a single white windmill. \\
11 & A white ceramic teapot and two lemon slices on a sunlit white marble kitchen counter. \\
12 & Three surfboards, blue, yellow and red, standing upright in white sand with the turquoise sea behind them. \\
13 & A llama wearing a red woolen scarf standing in a green field. \\
14 & A narrow canal lined with houses with green shutters and flower boxes, a small wooden boat moored by the steps. \\
15 & A tall glass of strawberry milkshake with whipped cream on a seaside cafe table at noon. \\
16 & a photo of a couch below a vase \\
17 & A miniature lighthouse inside a glass jar on a pile of seashells. \\
18 & A glass of milk next to a plate of four chocolate chip cookies. \\
19 & A wooden rowboat tied to a dock on a bright alpine lake, snowy peaks behind it. \\
20 & A white ceramic pitcher of daisies on a blue-painted windowsill, the sea and a cloudless sky outside. \\
21 & A blueberry tart on a white plate on a wooden picnic table in a summer orchard. \\
22 & A small sandstone arch in a red desert canyon at noon, cloudless sky. \\
23 & a photo of four donuts \\
24 & A cinematic shot of a baby racoon wearing an intricate italian priest robe. \\
\midrule
\multicolumn{2}{@{}p{0.98\linewidth}@{}}{\textbf{\Cref{fig:app_more_zs}}, more zero-shot subject edits, inputs from top to bottom. Delete, move, bigger and smaller use the learned null caption.} \\*[2pt]
duck (Pexels), new background & Medium shot of a single duck on a river at sunset, only one duck \newline Medium shot of a single duck on a misty pond at dawn, only one duck \\*
soup bowl (Pexels), new background & Close-up photo of a single bowl by a frosted window of a snowy mountain cabin, only one bowl \newline Close-up photo of a single bowl on a sunny windowsill, only one bowl \\
husky puppy (FLUX-Reason-6M), new background & Medium shot of a single dog by a misty mountain lake at dawn, only one dog \newline Medium shot of a single dog in a green field of clover, only one dog \\
rowboat (Pexels), new background & Wide shot of a single boat on a sandy beach at sunset, only one boat \newline Wide shot of a single boat in a golden savanna at sunset, only one boat \\
fox (Pexels), new background & Medium shot of a single fox in a lavender field in summer, only one fox \newline Medium shot of a single fox in a green field of clover, only one fox \\
\midrule
\multicolumn{2}{@{}p{0.98\linewidth}@{}}{\textbf{\Cref{fig:app_more_zs_b}}, more zero-shot subject edits, inputs from top to bottom. Delete, move, bigger and smaller use the learned null caption.} \\*[2pt]
vase (Pexels), new background & Medium shot of a single vase on a stone ledge above the sea, only one vase \newline Medium shot of a single vase in a bright minimalist living room with large windows, only one vase \\*
gosling (Pexels), new background & Medium shot of a single gosling by a misty mountain lake at dawn, only one gosling \newline Medium shot of a single gosling on a grassy hill under a starry night sky, only one gosling \\
mug (Pexels), new background & Wide shot of a single mug on a stone ledge above the sea, only one mug \newline Wide shot of a single mug by a frosted window of a snowy mountain cabin, only one mug \\
dove (Pexels), new background & Medium shot of a single bird in a starry night sky with an aurora, only one bird \newline Medium shot of a single bird flying over misty mountains at dawn, only one bird \\
thrush (Pexels), new background & Wide shot of a single bird in a green meadow full of wildflowers, only one bird \newline Wide shot of a single bird in tall green grass with wildflowers, only one bird \\
\midrule
\multicolumn{2}{@{}p{0.98\linewidth}@{}}{\textbf{\Cref{fig:app_attr_walks}}, attribute walks of \method{}-L. The input of each row.} \\*[2pt]
row 1 & dog (Pexels) \\*
row 2 & cow (Pexels) \\
row 3 & fox (Pexels) \\
row 4 & lamb (FLUX-Reason-6M) \\
\midrule
\multicolumn{2}{@{}p{0.98\linewidth}@{}}{\textbf{\Cref{fig:zslayout_all}}, zero-shot layout control, one caption per row.} \\*[2pt]
trail width & a dirt trail through a dense green forest \\*
mountain height & mountains above a calm alpine lake under a blue sky \\
teddy bear size & a teddy bear sitting in a misty pine forest \\
rock shape & a red sandstone rock formation in the desert under a blue sky \\
shoreline & a lake with a grassy shore \\
\midrule
\multicolumn{2}{@{}p{0.98\linewidth}@{}}{\textbf{\Cref{fig:zslayout_all_b}}, zero-shot layout control, one caption per row.} \\*[2pt]
forest height & a green meadow and a forest under a clear blue sky \\*
apple size & a giant red apple lying on a sandy beach \\
letters LAYOUTS & an aerial view of a grassy clearing shaped like a giant letter in a dense green forest \\
cake size & a giant strawberry cake standing in a flower meadow under a blue sky \\
distance of apple and orange & a red apple and an orange lying on a sandy beach by the sea \\
\midrule
\multicolumn{2}{@{}p{0.98\linewidth}@{}}{\textbf{\Cref{fig:omni_all}}, fine-tuned editing, with each row as for \cref{fig:zeroshot}c.} \\*[2pt]
cake (Pexels) & Inpainting, outpainting and spatial control: This overhead photograph captures a warm and festive still life centered on a textured, gold-colored plate holding two slices of a golden-brown almond cake. \newline Instruction: Turn the almond cake into a chocolate cake. \\*
whale (FLUX-Reason-6M) & Inpainting: A giant blue whale swims through the deep sea with a small erupting volcano on its back, glowing lava flowing down. \newline Outpainting: The round porthole window of a submarine, through it a giant whale carrying a castle on its back swims by. \newline Spatial control: A glass sculpture of a whale with a tiny castle on its back glows on a pedestal in a dark museum. \newline Instruction: Turn the whale into a whale made of gold. \\
seagull (Pexels) & Inpainting: A large red crab on a sandy beach near the water. \newline Outpainting: A seagull stands on a sandy beach in front of a dense field of tall bright yellow sunflowers in full bloom. \newline Spatial control: A white seagull with orange legs stands on sandy beach near ocean waves. \newline Instruction: Cover the scene in thick, dense fog. \\
mountain (Pexels) & Inpainting: A turquoise glacier lake fills the valley floor beneath rugged rocky mountains under a deep blue sky. \newline Outpainting: Rugged rocky mountains under a deep blue sky rise above a wide green alpine meadow. \newline Spatial control: Set against a vast, cloudless expanse of deep blue sky, this striking mountain landscape showcases a range of rugged, rocky peaks. \newline Instruction: Change the season to autumn with orange and yellow foliage on the slopes. \\
apple tree (FLUX-Reason-6M) & Inpainting: A blooming cherry blossom tree with pink flowers, its roots glowing in the ground. \newline Outpainting: A glass snow globe on a wooden desk, inside it an apple tree with red apples and glowing roots. \newline Spatial control: A giant head of broccoli stands on green grass. \newline Instruction: Make it winter with snow on the branches. \\
\midrule
\multicolumn{2}{@{}p{0.98\linewidth}@{}}{\textbf{\Cref{fig:app_more_edits}}, more edits of the fine-tuned model, with each row as for \cref{fig:zeroshot}c.} \\*[2pt]
field dog (Pexels) & Inpainting: A brown dog sits in a field of tall dry grass, seen from behind, under a starry night sky with the Milky Way. \newline Outpainting: A brown dog sits alone in a vast golden field under a dramatic sunset sky, with a farmhouse in the distance. \newline Spatial control: A brown dog sits in a snowy field, seen from behind, under a dramatic sky. \newline Instruction: Paint it in the style of Van Gogh. \\*
ship (FLUX-Reason-6M) & Inpainting: A small stone castle with towers stands on a floating island hovering above a calm sea. \newline Outpainting: A painting in an ornate gold frame hanging on a museum wall, showing a sailing ship on a floating island above the sea. \newline Spatial control: A huge crystal chandelier hangs above a calm sea. \newline Instruction: Make it a stormy night with lightning. \\
squirrel (Pexels) & Inpainting: Three shiny red apples lie on a large, rounded rock covered in green moss, lit by warm sunlight, in front of soft-focus dark green leaves. \newline Outpainting: A grey squirrel lies on a mossy rock in a misty forest with tall trees and ferns. \newline Spatial control: A grey squirrel lies on a large rock covered in fresh snow in a dark green forest. \newline Instruction: Make the squirrel's fur red. \\
castle (Pexels) & Inpainting: Aerial view of an intact medieval stone castle with towers and red tiled roofs in a vibrant green landscape. \newline Outpainting: Aerial view of medieval castle ruins on a hill above a winding river and patchwork fields. \newline Spatial control: Aerial view of medieval castle ruins on a small island surrounded by the blue sea. \newline Instruction: Make it winter with snow covering everything. \\
polar bear (FLUX-Reason-6M) & Inpainting: A polar bear wearing a red knitted hat sits on the ice under a blue sky. \newline Outpainting: A polar bear wearing a golden crown sits in a vast frozen palace hall with tall pillars carved from blue ice. \newline Spatial control: A large polar bear wearing a golden crown sits on the ice with a small polar bear cub in the distance behind it. \newline Instruction: Turn the ice into a tropical beach. \\
\midrule
\multicolumn{2}{@{}p{0.98\linewidth}@{}}{\textbf{\Cref{fig:app_more_walks}}, walks of \method{}-L. The two captions of a walk in the text condition or of a joint walk, or the one caption of a walk in the latent.} \\*[2pt]
row 1, left & a tall vase of clear blown glass on a black table, softly backlit $\;\to\;$ a white swan gliding on a calm lake \\*
row 1, right & a tall stone obelisk in a desert at sunset $\;\to\;$ a rocket lifting off in a huge plume of smoke \\
row 2, left & A snow-covered mountain peak above the clouds with sharp white ridges. $\;\to\;$ A tall peak of whipped cream on a dessert, glossy and swirled, in close-up. \\
row 2, right & Endless, sweeping golden sand dunes in the Sahara desert casting deep, curved shadows under a blazing midday sun. $\;\to\;$ An extreme close-up of luxurious, rippling crimson silk fabric gently blowing and folding in a soft breeze. \\
row 3, left & a floating island in the sky \\
row 3, right & a balloon on a black background \\
row 4, left & a single tulip, macro photo, black background \\
row 4, right & a large ocean wave curling before it breaks \\
row 5, left & A lighthouse on a rocky cliff during a storm, huge waves crashing against the rocks below. $\;\to\;$ a single sailboat on a calm turquoise sea \\
row 5, right & a jellyfish made of stained glass floating inside a cathedral $\;\to\;$ A Renaissance oil portrait of a cat dressed as a nobleman in a velvet doublet with a lace collar. \\
row 6, left & a watercolor illustration of a teacup with a tiny island and a palm tree growing out of it $\;\to\;$ A single island floating in the sky with a waterfall pouring off its edge into the clouds below, nothing but clouds beneath it, vivid saturated colors. \\
row 6, right & a great horned owl staring straight at the camera, feather detail, dark forest background $\;\to\;$ A Renaissance oil portrait of a cat dressed as a nobleman in a velvet doublet with a lace collar. \\
\midrule
\multicolumn{2}{@{}p{0.98\linewidth}@{}}{\textbf{\Cref{fig:app_more_sliders}}, sliders of the fine-tuned model. The input image and the two instructions of an instruction slider, or the two captions of a depth slider. Each depth map is that of the sample of \method{}-L for the first caption.} \\*[2pt]
row 1, left, horses (Pexels) & Keep the image unchanged. $\;\to\;$ Turn the horses into zebras. \\*
row 1, right, church (Pexels) & Keep the image unchanged. $\;\to\;$ Make it a snowy winter night with glowing windows. \\
row 2, left, lighthouse (Pexels) & Keep the image unchanged. $\;\to\;$ Paint it in the style of Van Gogh. \\
row 2, right, dog (Pexels) & Keep the image unchanged. $\;\to\;$ Turn the dog into a bronze statue. \\
row 3, left & a photo of a green cup and a yellow bowl $\;\to\;$ A rugged rock sea stack rising out of crashing ocean waves under an overcast sky. \\
row 3, right & A futuristic city skyline at dusk with glass towers and neon lights reflecting in a wide river. $\;\to\;$ A weathered red sandstone rock formation in the desert under a blue sky. \\
row 4, left & a great horned owl staring straight at the camera, feather detail, dark forest background $\;\to\;$ A crystal chandelier glowing in a dark grand hall. \\
row 4, right & A giant blue whale swimming through the sky among fluffy white clouds, high above a small seaside town with red roofs. $\;\to\;$ An aerial view of a turquoise mountain lake surrounded by dense pine forest. \\
\end{longtable}
}

\end{document}